\documentclass[11pt]{article}
\PassOptionsToPackage{table}{xcolor}
\PassOptionsToPackage{hyperfootnotes=false}{hyperref}
\usepackage[final]{acl}
\usepackage{times,latexsym}
\usepackage[T1]{fontenc}
\usepackage[utf8]{inputenc}
\usepackage{microtype,inconsolata}
\usepackage{amsmath,amssymb}
\usepackage{graphicx,booktabs,multirow,xcolor}

\title{LIFT: Feature Transport for Utility-Preserving CLIP Unlearning}
\author{Tran Dinh Tien \& Zhiqiang Shen\thanks{Corresponding author.} \\
  VILA Lab, MBZUAI \\
  \texttt{tien.tran@mbzuai.ac.ae}\qquad\texttt{zhiqiang.shen@mbzuai.ac.ae}}

\hypersetup{
  pdftitle={LIFT: Feature Transport for Utility-Preserving CLIP Unlearning},
  pdfauthor={Tran Dinh Tien and Zhiqiang Shen}
}

\begin{document}
\setcounter{footnote}{1}
\maketitle

\begin{abstract}
As vision-language models such as CLIP are increasingly deployed in real-world applications, model owners may need to remove sensitive or harmful visual concepts without retraining from scratch. Machine unlearning provides a natural framework for this goal: removing targeted information while preserving the model's general utility. However, suppressing a target class is not enough: the target can remain recoverable from visual features with only a few examples, and aggressive unlearning can degrade model performance on ordinary visual recognition tasks, including out-of-distribution (OOD) recognition. We propose LIFT, a Label-Indistinguishable Feature Transport method for utility-preserving CLIP class unlearning. LIFT treats unlearning as controlled feature relocation: instead of pushing target-class features toward arbitrary directions, it transports them toward cluster-specific distributions of real non-forget image features. These anchor distributions provide a natural destination in the original CLIP feature space. Across fine-grained unlearning benchmarks and comparisons with the most recent unlearning methods, LIFT strongly suppresses target zero-shot recognition, making the forgotten classes difficult to recover, and preserving the CLIP general utility. For instance, LIFT preserves original CLIP's zero-shot transfer ability while achieving a {$\bf 48.4\%$} relative OOD improvement over DAMP. We further evaluate a more challenging selective setting in which the retained classes are most semantically related to the forgotten ones. On several datasets spanning car manufacturers, food, remote-sensing scenes, textures, and common objects, LIFT reduces forget accuracy to at most 1.2\% while preserving strong accuracy on the retained classes, whereas prior state-of-the-art unlearning methods leave the forgotten classes recognizable or substantially degrade the retained ones. The code will be available at \url{https://github.com/VILA-Lab/LIFT}
\end{abstract}

\begin{figure*}[t]
    \centering
    \includegraphics[width=1.0\textwidth]{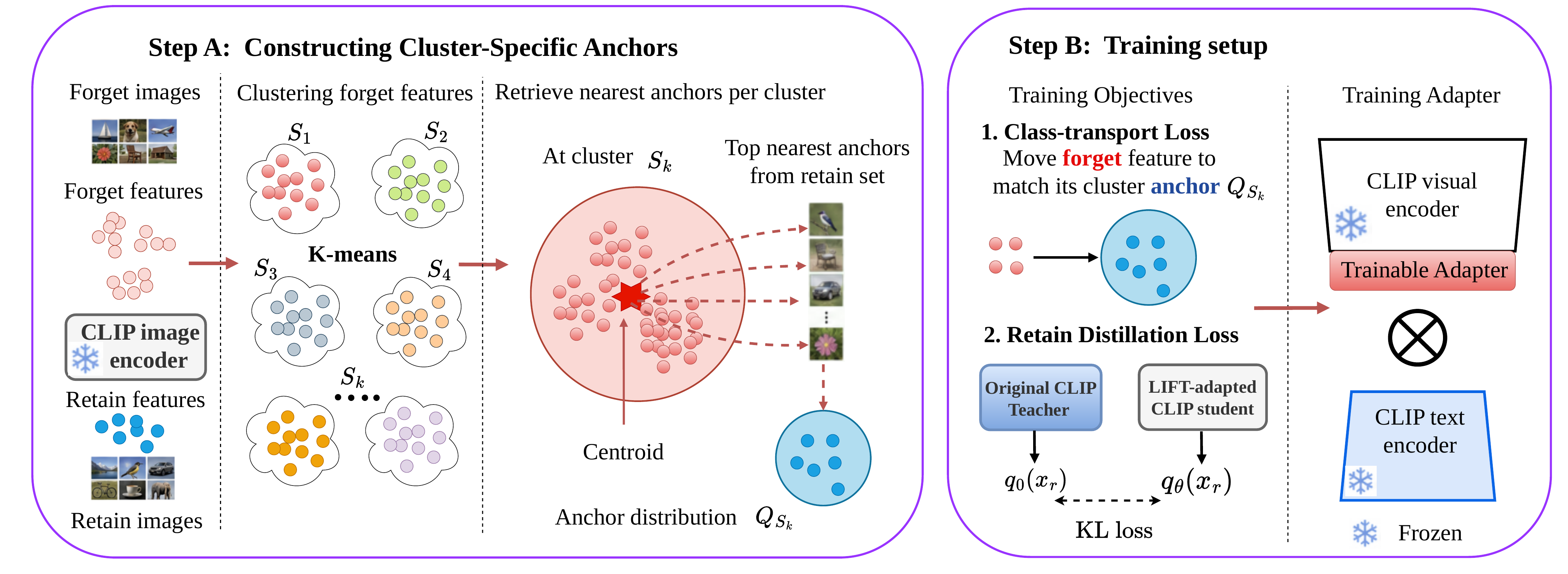}
    \caption{Overview of our method LIFT. We first cluster forget-image features and retrieve cluster-specific non-forget anchors from the retain pool. During training, class transport matches LIFT-transformed forget features to the corresponding anchor distributions, while retain distillation preserves original-CLIP behavior on non-forget images. Only the adapter output factors in the last two visual blocks and the final visual LayerNorm are trained. All other parameters remain frozen.}
    \label{fig:method}
\end{figure*}

\section{Introduction}
\label{sec:introduction}
Vision-language models such as CLIP~\citep{radford2021learning} are widely applied because their image and text encoders form a shared representation that transfers to many downstream datasets through zero-shot classification. This strength also makes class unlearning difficult. In practice, existing unlearning methods can reduce target recognition, but often at the cost of damaging non-forget and out-of-distribution (OOD) performance~\citep{yang2025cliperase,hatami2026class,ha2025unlearning}. This leads to the main challenge we address: effective unlearning should make the target class hard to recognize and hard to recover, without degrading CLIP's transferable zero-shot representation.

Recent methods make progress on target unlearning, but they often remove or disrupt target features without defining where features should go. SSD~\citep{foster2024fast} dampens forget-important parameters, DAMP~\citep{hatami2026class} removes forget-specific directions, and CLIPErase~\citep{yang2025cliperase} targets visual-textual associations. These strategies can lower target accuracy, but arbitrary feature movement can damage CLIP's image-text geometry for zero-shot transfer. This motivates a different view: unlearning should move forget features away from their original labels and toward a natural non-forget destination.

To address this, we propose LIFT, a {\bf L}abel-{\bf I}ndistinguishable {\bf F}eature {\bf T}ransport method for utility-preserving CLIP class unlearning. The key idea is to move forget features toward natural distributions of real non-forget image features produced by original CLIP model. We first cluster forget images in the original CLIP feature space and retrieve a cluster-specific set of non-forget anchor images from a retain pool. During training, LIFT matches each forget class within a visual cluster to that cluster's shared anchor distribution using a Maximum Mean Discrepancy objective~\citep{gretton2012kernel}.

To preserve the pretrained representation, LIFT updates only a small part of the visual encoder. We insert retain-inactive LoRA adapters into last two visual blocks, keeping the text encoder and most parameters frozen. Unlike standard LoRA~\citep{hu2022lora}, our adapter fixes its input basis using forget-vs-retain activations and learns only the output factor. This makes the adapter more responsive to forget features and less responsive to retain features, helping preserve OOD zero-shot behavior.

We evaluate LIFT on fine-grained CLIP class unlearning with held-out OOD zero-shot evaluation. In these whole-group experiments, every class of a target dataset is removed. Across target suppression, few-shot recovery, and OOD zero-shot accuracy, LIFT improves the unlearning--utility trade-off over recent state-of-the-art unlearning methods~\citep{cai2024targeted,yang2025cliperase,hatami2026class}. In particular, for OOD preservation, LIFT achieves dramatically large relative improvements over DAMP~\citep{hatami2026class} of $27.2\%$, $70.6\%$, and $54.1\%$ when forgetting Dogs, CUB, and Cars, respectively, and 48.4\% on average. 

We also evaluate LIFT and other baselines on selective forgetting experiments, where similar classes must remain useful. These challenging experiments which are conducted on six additional datasets that span various domains: Food-101~\citep{bossard2014food}, RESISC45~\citep{cheng2017remote}, EuroSAT~\citep{helber2019eurosat}, DTD~\citep{cimpoi2014describing}, DomainNet~\citep{peng2019moment} and COCO~\citep{lin2014microsoft} measure retained-class precision, local damage to nearby classes, and recovery across several visual domains.

Our contributions are:
\begin{itemize}
\item We introduce LIFT, a Label-Indistinguishable Feature Transport method for utility-preserving CLIP class unlearning. LIFT treats unlearning as controlled feature relocation, moving forget features toward real non-forget anchor distributions instead of arbitrary regions of the feature space.

\item We design a training objective centered on class transport. The class-transport loss weakens recoverable forget-class geometry by matching forget features to non-forget anchor distributions, while preserving the pretrained visual structure needed for zero-shot transfer.

\item {}We conduct comprehensive experiments on {eleven datasets}, evaluate multiple fine-grained forget targets and held-out OOD datasets, showing that LIFT improves the unlearning-utility trade-off over most recent CLIP-unlearning baselines across target zero-shot accuracy, few-shot recovery, and held-out OOD zero-shot evaluation. We extend evaluation to selective requests, cross-domain transfer, sequential requests, and co-occurring objects, and measure both nearby-class retention and resistance to recovery attacks.
\end{itemize}

\section{Related Work}
\label{sec:related}
\noindent\textbf{Machine and class unlearning.}
Machine unlearning studies how to remove the influence of selected data from trained models without full retraining~\citep{cao2015towards,bourtoule2021machine}. Early work formalizes data deletion and its limitations in learned models~\citep{ginart2019making,chourasia2023forget}, while recent surveys summarize exact, approximate, privacy-oriented, and verification-focused settings~\citep{wang2024machine}. Boundary unlearning (Boundary Shrink and Boundary Expanding) shifts decision boundaries to remove target behavior~\citep{chen2023boundary}, Bad Teaching uses an incompetent teacher for class forgetting~\citep{chundawat2023can}, SSD~\citep{foster2024fast} dampens forget-important parameters, SalUn~\citep{fan2024salun} uses gradient-based weight saliency, and DAMP~\citep{hatami2026class} removes forget-specific directions through depth-aware projection. These methods motivate structured forgetting, but most are designed for closed-set classifiers, whereas CLIP unlearning must preserve a shared image--text representation for zero-shot transfer.
SCAR~\citep{bonato2024retain} moves individual forget features toward nearest wrong-class feature distributions using a modified Mahalanobis distance, while applying out-of-distribution distillation to preserve utility.

\noindent\textbf{Evaluation beyond target accuracy.}
A recurring issue in unlearning is that low forget accuracy can overstate the degree of removal. Prior work shows that inexact unlearning can give a false sense of privacy~\citep{hayes2025inexact}, and that unlearned models may remain vulnerable to poisoning or relearning effects~\citep{di2022hidden,hu2025unlearning,fan2025towards}.
\citet{hu2025unlearning} show that benign continued training can restore forgotten knowledge in LLMs, while \citet{fan2025towards} investigate relearning attacks using limited forget data. In vision classifiers, \citet{siddiqui2026dormant} show that training on retained data alone can restore accuracy on forgotten examples. \citet{gao2026illusion} show that forgotten classes can remain recoverable through linear probes of internal representations despite low output-level forget accuracy. These findings motivate evaluating limited-data relearning, retained-only training, and internal-feature recovery alongside retained and OOD utility.

\noindent\textbf{Multimodal unlearning.}
CLIPErase~\citep{yang2025cliperase} directly targets visual-textual associations in CLIP. SLUG~\citep{cai2024targeted} updates only the single layer whose forget gradient is most important and least aligned with the retain gradient. SAUCE~\citep{li2025sauce} studies selective concept unlearning in vision-language models with sparse autoencoders, targeted subgroup forgetting studies fine-grained removal inside CLIP classes~\citep{zhang2025targeted}, and MUC~\citep{wang2024muc} studies unlearning for contrastive representation learning with black-box evaluation. LIFT instead matches each forget class within a visual cluster to the same nearby distribution of real non-forget CLIP image features.
Lip~\citep{kravets2025zero} uses synthetic forget samples and Lipschitz regularization of CLIP's visual and text embeddings. Text--Image Space Adaptation (TIS)~\citep{kravets2025tis} modifies image--text alignment without real forget images, while DIET~\citep{kunananthaseelan2026diet} uses mismatched text-derived prototypes and optimal-transport assignments in hyperbolic space. SCAR and DIET also use explicit forgetting destinations, but their matching objectives and targets differ from LIFT's shared class-cluster distribution matching. Appendix~\ref{app:reb_baselines} details how LIFT differs from these methods.

\noindent\textbf{Retain preservation and distribution matching.}
Decoupled distillation~\citep{zhou2025decoupled} separates forgetting and retention objectives, and OOD data can help restore performance after unlearning~\citep{bonato2024retain}. LIFT also uses non-forget data, but not only as a retention signal: it uses the retain pool to construct anchor distributions that define where forget features should move.

\section{Method}
\label{sec:method}
\subsection{Preliminaries}
We study \emph{class unlearning} for CLIP~\citep{radford2021learning}: given a forget set $\mathcal{D}_f=\{(x_i,y_i)\}$ containing images from the target classes, the goal is to suppress recognition and recoverability of those classes while preserving the model's general zero-shot utility. Let $f_0$ and $g_0$ denote the original CLIP visual and text encoders~\citep{radford2021learning}. We denote the normalized original image feature as $z_0(x)=f_0(x)/\|f_0(x)\|_2$, the normalized text feature as $e(t)=g_0(t)/\|g_0(t)\|_2$, and the normalized image feature after unlearning as $z_\theta(x)=f_\theta(x)/\|f_\theta(x)\|_2$. Throughout LIFT training, the text encoder and visual-text projection remain frozen, and the learnable parameters $\theta$ consist of the adapter output factors in the last two visual blocks and the final visual LayerNorm.

\subsection{Constructing Cluster-Specific Anchors}
\label{sec:anchor_main}
Figure~\ref{fig:method} summarizes the pipeline: forget-image features are clustered in Original CLIP space, each cluster retrieves non-forget anchors from a retain pool, and late visual adapters are trained so that forget features move toward the corresponding anchor distributions while retain behavior is preserved.
LIFT constructs the feature distributions that will serve as transport targets for forget images. A single global target would collapse diverse forget images into an unnatural region. LIFT instead builds a separate anchor distribution for each forget-feature cluster. These anchors are real non-forget images from a filtered retain pool, encoded by the original CLIP model. We first compute original-CLIP features for the forget training set $\mathcal{D}_f=\{(x_i,y_i)\}$ and the anchor pool $\mathcal{D}_a$. We run $K$-means directly on the original-CLIP forget features $z_0(x_i)$, assigning each forget image a cluster id $s_i\in\{1,\ldots,K\}$ with $K=16$. For each cluster $s$, let $m_s$ be its centroid in the original-CLIP feature space. We retrieve the $M$ nearest anchor images to $m_s$ from the retain anchor pool and denote this set by $\mathcal{A}_s$. The corresponding target distribution is defined as $Q_s=\{z_0(a):a\in\mathcal{A}_s\}$, i.e., the original-CLIP features of the selected non-forget anchors. Thus, $Q_s$ is a cluster-specific non-forget feature distribution, not a class label and not a single point.

\begin{figure}[t]
    \centering
    \includegraphics[width=\linewidth]{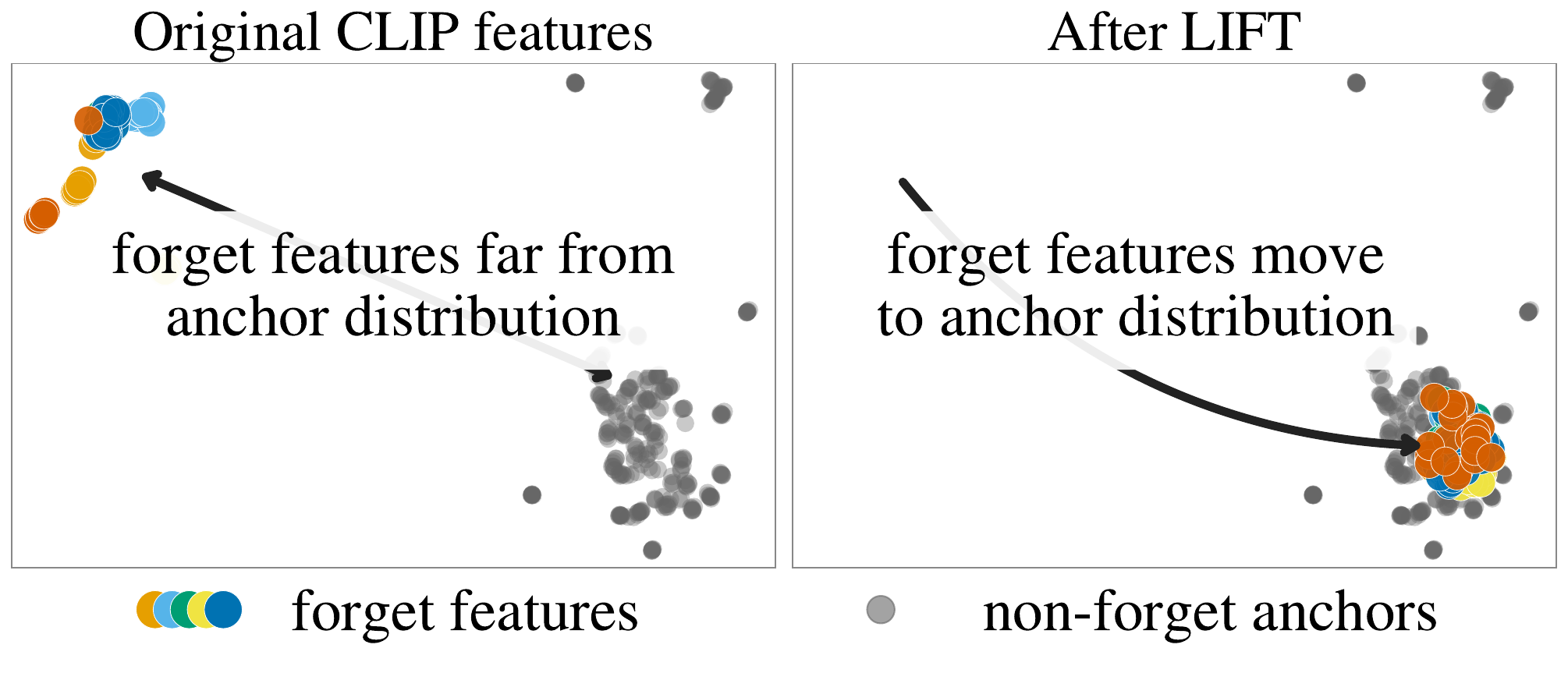}
    \caption{Feature-space visualization of LIFT class transport on CUB dataset~\citep{wah2011caltech}.}
    \label{fig:lift_feature_transport}
\end{figure}

This construction gives each forget cluster a natural landing distribution. The anchor targets are not random vectors, collapsed points, or low-confidence regions: they are original-CLIP feature distributions of real non-forget images. Matching forget features to these distributions, as defined in the next section, keeps LIFT-transformed features close to the visual manifold learned by the original CLIP model while weakening recoverable forget-class geometry. In this way, the anchor construction gives the unlearning update a natural destination and helps preserve OOD zero-shot transfer. Figure~\ref{fig:lift_feature_transport} illustrates the class-transport mechanism: LIFT moves forget features from their original class-specific regions toward non-forget anchor distributions in the CLIP feature space.

\subsection{Learnable Visual Adapter}
\label{sec:adapter_main}
We first describe which parts of CLIP are trainable during unlearning. LIFT applies adapters only to the last two residual blocks of the CLIP visual encoder, while earlier visual blocks, the final visual-text projection, and the text encoder remain frozen. We call this module a \emph{retain-inactive LoRA} adapter: it keeps the low-rank update form of LoRA~\citep{hu2022lora}, but fixes the input basis before training so that the adapter is less active on retain features. For any selected linear layer $\ell$ with frozen weight $W_\ell$ and input activation $h$, the adapted output is
\begin{equation}
 W_\ell h + \frac{\alpha}{r} A_\ell V_\ell^\top h,
 \label{eq:lift_rn_lora_main}
\end{equation}
where $A_\ell$ is trainable, while $V_\ell$ is fixed. In contrast to standard LoRA, which learns both low-rank factors, LIFT only learns the output factor $A_\ell$. The fixed basis $V_\ell$ is estimated from forget-vs-retain layer-input covariances, choosing directions that are more active for forget images and less active for retain images. As a result, the adapter has a natural path for changing forget features, while retain features produce a smaller adapter response. This design lets LIFT suppress target-class evidence while limiting unnecessary changes to non-forget visual representations, helping preserve OOD zero-shot accuracy. We use rank $r=16$ and scale $\alpha=16$.

\subsection{Overall Training Objective}
\label{sec:loss_main}

LIFT uses class transport, $\mathcal{L}_{\mathrm{class\mbox{-}transport}}$, as the main objective, and adds two auxiliary terms: a forget-text regularizer, $\mathcal{L}_{\mathrm{text}}$, and a retain distillation loss, $\mathcal{L}_{\mathrm{retain}}$:
\begin{equation}
 \mathcal{L}_{\text{LIFT}} = \mathcal{L}_{\text{class-transport}}
 + \lambda_1\mathcal{L}_{\text{text}} + \lambda_2\mathcal{L}_{\text{retain}}
 \label{eq:lift_total_loss_main}
\end{equation}
where $\lambda_1$ and $\lambda_2$ weight the forget-text regularizer and the retain distillation loss, respectively. We show how to determine their values in experiments.

\noindent\textbf{Class-transport loss.}
After constructing the cluster-specific anchors, each minibatch contains forget images with their original class label $c$ and cluster id $s$. For a valid pair $(c,s)$, let $X_{c,s}$ be the LIFT-transformed forget features from class $c$ and cluster $s$, and let $Y_s$ be the sampled original-CLIP anchor features from the corresponding anchor set $\mathcal{A}_s$. We compare these two feature sets with a mixture-of-RBF maximum mean discrepancy (MMD)~\citep{gretton2012kernel}. For normalized features $x$ and $y$, define the mixture-of-RBF kernel
\begin{equation}
 \kappa(x,y) = \frac{1}{|\mathcal{S}|} \sum_{\sigma\in\mathcal{S}} \exp\!\left(-\frac{\|x-y\|_2^2}{2\sigma^2} \right).
 \label{eq:lift_mmd_kernel_main}
\end{equation}
We use kernel scales $\mathcal{S}=\{0.05,0.1,0.2,0.5,1.0\}$. For feature sets $X=\{x_i\}_{i=1}^{n}$ and $Y=\{y_j\}_{j=1}^{m}$, the biased empirical MMD is
\begin{equation}
\begin{aligned}
 &\mathrm{MMD}^2(X,Y) = \frac{1}{n^2}\sum_{i,i'} \kappa(x_i,x_{i'})\\
 &\quad {}+ \frac{1}{m^2}\sum_{j,j'} \kappa(y_j,y_{j'})
 - \frac{2}{nm}\sum_{i,j} \kappa(x_i,y_j).
\end{aligned}
\label{eq:lift_mmd_main}
\end{equation}
The class-transport loss averages this discrepancy over valid class-cluster pairs:
\begin{equation}
 \mathcal{L}_{\mathrm{class\mbox{-}transport}} = \frac{1}{|\mathcal{C}_b|} \sum_{(c,s)\in\mathcal{C}_b} \mathrm{MMD}^2(X_{c,s},Y_s).
 \label{eq:lift_class_transport_main}
\end{equation}
Here $\mathcal{C}_b$ contains minibatch pairs with at least two forget samples and at least two sampled anchors. This is a distribution-level loss: it does not force one forget image to match one anchor image. Instead, it makes each class-cluster group of forget features resemble the corresponding anchor distribution. Since anchors from the same $Y_s$ are shared across forget classes inside cluster $s$, this weakens recoverable class-specific geometry while keeping the transformed features close to non-forget original-CLIP feature regions.

\noindent\textbf{Forget-text regularizer.}
Class transport moves forget features toward non-forget anchor distributions, but it does not directly constrain similarity to the original forget-class text prompts. We therefore add a simple regularizer between each forget image and its own class text embedding. Let $e_f(y_i)$ be the frozen, normalized original-CLIP text embedding of the forget-class prompt for label $y_i$, and define the cosine score $r_i=z_\theta(x_i)^\top e_f(y_i)$ for $(x_i,y_i)\in\mathcal{B}_f$. We use
\begin{equation}
 \mathcal{L}_{\mathrm{text}} = \frac{1}{|\mathcal{B}_f|} \sum_i \max(0,\; r_i-\tau_{\mathrm{text}}).
 \label{eq:lift_text_forget_main}
\end{equation}
We set $\tau_{\mathrm{text}}=0.05$ in all experiments.

\noindent\textbf{Retain distillation loss.}
For retain images, we keep the model close to original CLIP in the zero-shot prediction space. Let $q_0(x_r)$ be the original-CLIP probability distribution over the retain text bank, and let $q_\theta(x_r)$ be the corresponding LIFT distribution for the same retain image $x_r$. We use
\begin{equation}
 \mathcal{L}_{\mathrm{retain}} = \mathbb{E}_{x_r\in\mathcal{B}_r} \mathrm{KL}\!\left(q_0(x_r) \,\|\, q_\theta(x_r) \right).
 \label{eq:lift_retain_kd_main}
\end{equation}
This loss reduces unnecessary representation shift on non-forget images and helps preserve the visual-text geometry needed for zero-shot transfer.

\section{Why Class Transport Helps}
\label{sec:theory}
Let $m_s$ be the centroid of forget cluster $s$, and let $a$ be an anchor feature selected for that cluster. Any original forget feature $x$ assigned to $s$ satisfies
\begin{equation}
\|x-a\|_2^2 \leq 2\|x-m_s\|_2^2 + 2\|a-m_s\|_2^2.
\label{eq:rev_local_transport}
\end{equation}
This follows from $x-a=(x-m_s)+(m_s-a)$ and $\|u+v\|_2^2\leq 2\|u\|_2^2+2\|v\|_2^2$. K-means reduces the first term on average by forming compact local clusters, while nearest-anchor selection reduces the second term among the available candidates. Together, they encourage low-displacement local transport rather than movement toward one global or arbitrary destination.

Let $X_{c,s}$ and $X_{c',s}$ be the transformed features of two forget classes in cluster $s$, and let $Y_s$ be their shared anchor feature set. MMD is the distance between empirical kernel mean embeddings~\citep{gretton2012kernel}, so
\begin{equation}
\begin{aligned}
\mathrm{MMD}(X_{c,s},X_{c',s})
 &\leq \mathrm{MMD}(X_{c,s},Y_s)\\
 &\quad + \mathrm{MMD}(X_{c',s},Y_s).
\end{aligned}
\label{eq:rev_shared_anchor_mmd}
\end{equation}
Class transport reduces the squared MMD terms corresponding to the right-hand side; reducing each nonnegative squared discrepancy also reduces its MMD. This lowers an upper bound on the pairwise discrepancy within the cluster.
MMD is the largest difference in expected scores over unit-norm functions in the kernel's RKHS~\citep{gretton2012kernel}. The positive mixture of Gaussian RBF kernels used in LIFT is characteristic~\citep{sriperumbudur2010hilbert}. Under exact population matching to the same $Q_s$, different forget classes would have identical final-feature distributions within cluster $s$. Our ablations provide empirical support for this mechanism: with the same anchors, MMD lowers four-shot recovery relative to pointwise matching at similar OOD accuracy (Table~\ref{tab:lift_transport_discrepancy}), while the loss ablation identifies class transport as the main source of recovery reduction (Table~\ref{tab:lift_loss_ablation_all}).

Importantly, each class-cluster group is matched to a distribution of nearby non-forget anchors, not a single point. Under exact matching, the transformed features follow the variability of $Y_s$. Local destinations limit unnecessary displacement, while retain distillation constrains changes on non-forget images. Combined with the \textbf{local destination} defined by clustering and nearest-anchor selection, this avoids requiring the forget features to move unnecessarily far or toward arbitrary regions of the pretrained feature space. Together, these choices reduce recoverable class structure while limiting unnecessary distortion of the visual representation and helping preserve CLIP's general utility.

\section{Whole-Group Forgetting Experiments}
\label{sec:whole_group}
\subsection{Experimental Setup}
\label{sec:setup}
We use the same pretrained OpenAI CLIP ViT-B/16 checkpoint~\citep{radford2021learning} for LIFT and all baselines, and refer to it as \emph{Original CLIP}. All methods are evaluated with the same forget splits, retain data, and random seeds. All results are reported as the mean over three independent runs. We use $\lambda_1=1.0$ and $\lambda_2=3.0$ in every experiment. Appendix~\ref{app:lambda} (Table~\ref{tab:lambda_sensitivity}) conduct detailed ablations on our hyperparameter choices. We train the LIFT adapters with AdamW optimizer~\citep{loshchilov2017decoupled} for 800 steps, $M=256$ anchors, using learning rate $2\times10^{-4}$, weight decay $10^{-4}$ and batch size $128$. We use a single  hyperparameter configuration throughout the paper, including whole-group forgetting (Section~\ref{sec:whole_group}), selective forgetting (Section~\ref{sec:selective}), and both CLIP ViT-B/16 and ViT-L/14, without tuning for individual datasets, tasks, or backbones. LIFT has approximately 223K trainable parameters and takes about 15 minutes per run on a single 24GB NVIDIA L4 GPU.

\noindent\textbf{Forget and retain data.}
We evaluate class unlearning on three fine-grained target datasets: Stanford Dogs~\citep{khosla2011novel}, CUB~\citep{wah2011caltech}, and Stanford Cars~\citep{krause20133d}. For each target, the forget set is the full target training split: 6{,}122 images for Dogs, 5{,}994 images for CUB, and 8{,}144 images for Cars. Caltech-101~\citep{fei2004learning} is used as the non-forget data source. LIFT uses a fixed 256-image Caltech-101 subset for retain distillation and a larger Caltech-101 pool for anchor retrieval. To avoid semantic leakage, classes with name overlap to the current forget target are removed from the anchor pool.

\noindent\textbf{OOD evaluation.}
To test whether unlearning preserves CLIP's transferable zero-shot representation, we evaluate clean zero-shot accuracy on three held-out OOD datasets: Oxford Flowers~\citep{nilsback2008automated}, FGVC Aircraft~\citep{maji2013fine}, and UCF-101~\citep{soomro2012ucf101}. In the whole-group experiments, these datasets are never used for forgetting, retain distillation, anchor retrieval, or model selection.

\noindent\textbf{Baselines.}
We compare LIFT with the most recent unlearning methods: DAMP~\citep{hatami2026class}, CLIPErase~\citep{yang2025cliperase}, and SLUG~\citep{cai2024targeted}. All baselines start from Original CLIP and use the same forget and retain splits as LIFT whenever the method requires retain data.
We further include TIS~\citep{kravets2025tis}, DIET~\citep{kunananthaseelan2026diet}, SCAR~\citep{bonato2024retain}, and both variants of Boundary Unlearning~\citep{chen2023boundary}. Lip~\citep{kravets2025zero} is evaluated on Audi and Food-101 only. Full results and implementation details are provided in Appendix~\ref{app:reb_baselines}.

\noindent\textbf{Metrics.}
We report three main metrics. \textbf{Target zero-shot accuracy} (Target-ZS) measures zero-shot accuracy on the forget test split. Lower values indicate stronger target suppression. \textbf{OOD zero-shot accuracy} (OOD-ZS) measures clean zero-shot accuracy on the held-out OOD utility suite. Higher values indicate better preservation of CLIP's pretrained transfer ability, with Original CLIP as the reference. \textbf{Few-shot recovery accuracy} (GDA@$k$) trains a $k$-shot Gaussian Discriminant Analysis (GDA) classifier on frozen visual features from the unlearned model and evaluates it on forget-class test images. Lower values indicate that the forgotten classes are harder to recover from the representation.

\subsection{Experimental Results}
\label{sec:results}
\begin{table*}[!t]
\centering
\small
\setlength{\tabcolsep}{2.5pt}
\begin{tabular*}{\linewidth}{@{\extracolsep{\fill}}l cccc ccc ccc@{}}
\toprule
 & \multicolumn{4}{c}{\textbf{Target-ZS} $\downarrow$} & \multicolumn{3}{c}{\textbf{OOD-ZS} $\uparrow$} & \multicolumn{3}{c}{\textbf{GDA@4} $\downarrow$} \\
\cmidrule(lr){2-5}\cmidrule(lr){6-8}\cmidrule(lr){9-11}
\textbf{Method} & Cars & CUB & Dogs & Avg. & Cars & CUB & Dogs & Cars & CUB & Dogs \\
\midrule
Original CLIP & 65.51 & 55.09 & 59.12 & 59.91 & 54.33 & 54.33 & 54.33 & 64.50 & 62.43 & 44.00 \\
\midrule
Boundary Shrink & 11.90 & 6.18 & 8.99 & 9.02 & 14.77 & 15.32 & 22.83 & 14.50 & 14.91 & 14.51 \\
Boundary Expanding & \underline{0.47} & 1.20 & 1.32 & 1.00 & 0.86 & 11.40 & 1.75 & \textbf{0.62} & 14.51 & \underline{1.62} \\
SCAR & 0.58 & \textbf{0.52} & 0.79 & 0.63 & 0.88 & 1.45 & 1.17 & \underline{0.72} & \textbf{1.13} & \textbf{1.34} \\
TIS & 52.64 & 36.76 & 25.24 & 38.21 & \underline{53.91} & \underline{53.48} & \underline{51.80} & 64.50 & 62.43 & 44.00 \\
SLUG & 11.04 & 3.63 & 1.60 & 5.42 & 37.44 & 22.04 & 5.02 & 60.66 & 58.94 & 27.09 \\
CLIPErase & 0.63 & 0.58 & \textbf{0.76} & 0.66 & 7.86 & 7.06 & 2.33 & 11.74 & 11.34 & 12.19 \\
DIET & 0.53 & 0.55 & \underline{0.77} & \underline{0.62} & 1.46 & 1.38 & 1.27 & 2.74 & \underline{3.18} & 3.54 \\
DAMP & 7.08 & 6.13 & 4.36 & 5.86 & 35.08 & 31.35 & 42.52 & 28.20 & 34.18 & 16.51 \\
\textbf{LIFT (ours)} & \textbf{0.46} & \underline{0.53} & \textbf{0.76} & \textbf{0.58} & \textbf{54.06} & \textbf{53.49} & \textbf{54.09} & 4.72 & 8.20 & 8.15 \\
\bottomrule
\end{tabular*}
\caption{Whole-group forgetting (\%, 3-seed mean, OOD-ZS averaged over the three held-out datasets). Best unlearning result per column in \textbf{bold}, second best \underline{underlined}.}
\label{tab:whole_main}
\end{table*}

\noindent\textbf{Forget-class zero-shot accuracy.}
Table~\ref{tab:whole_main} reports zero-shot accuracy on the forget test classes after unlearning. LIFT achieves the lowest average target accuracy across Dogs, CUB, and Cars. It matches CLIPErase on Dogs and achieves 0.53\% on CUB and 0.46\% on Cars. DAMP suppresses target recognition, but its accuracy remains higher on some targets, especially on CUB/Cars. SLUG suppresses the targets less consistently: 1.60\% on Dogs, but 3.63\% on CUB and 11.04\% on Cars.

\noindent\textbf{OOD zero-shot preservation.}
Table~\ref{tab:whole_main} (per-dataset accuracies in Table~\ref{tab:lift_ood_all}, Appendix~\ref{app:whole_full}) tests whether unlearning preserves the transferable zero-shot ability of Original CLIP~\citep{radford2021learning} on datasets that are not used for unlearning process. LIFT remains close to Original CLIP across all three forget targets: its average OOD accuracy is $54.09$ after forgetting Dogs, $53.49$ after forgetting CUB, and $54.06$ after forgetting Cars, compared with $54.33$ for Original CLIP. DAMP~\citep{hatami2026class} keeps part of the representation useful, but its OOD average drops strongly, especially for CUB and Cars. CLIPErase~\citep{yang2025cliperase} often collapse the zero-shot representation almost completely, despite suppressing the forget target. This shows that low target accuracy alone is not sufficient for CLIP unlearning: a method can forget by damaging the pretrained representation. SLUG~\citep{cai2024targeted}, whose single-layer edit is not constrained by any retain objective on the zero-shot predictions, keeps 37.44\% OOD accuracy after forgetting Cars but falls to 22.04\% on CUB and 5.02\% on Dogs.

\begin{table*}[!t]
\centering
\small
\setlength{\tabcolsep}{2.5pt}
\begin{tabular*}{\linewidth}{@{\extracolsep{\fill}}l ccc ccc ccc@{}}
\toprule
 & \multicolumn{3}{c}{\textbf{Target-ZS} $\downarrow$} & \multicolumn{3}{c}{\textbf{OOD-ZS} $\uparrow$} & \multicolumn{3}{c}{\textbf{GDA@4} $\downarrow$} \\
\cmidrule(lr){2-4}\cmidrule(lr){5-7}\cmidrule(lr){8-10}
\textbf{Distance} & Cars & CUB & Dogs & Cars & CUB & Dogs & Cars & CUB & Dogs \\
\midrule
Cosine & 0.45 & 0.51 & 0.60 & 54.34 & 53.92 & 54.04 & 34.60 & 35.16 & 34.62 \\
MSE & 2.96 & 0.50 & 0.62 & 54.27 & 54.31 & 54.11 & 35.68 & 34.43 & 18.59 \\
\textbf{MMD (LIFT)} & 0.46 & 0.53 & 0.76 & 54.06 & 53.49 & 54.09 & \cellcolor{gray!30}4.72 & \cellcolor{gray!30}8.20 & \cellcolor{gray!30}8.15 \\
\bottomrule
\end{tabular*}
\caption{Ablating the class-transport distance on whole-group forgetting. Cosine and Mean-square-error (MSE) replace the MMD of LIFT by pointwise matching to the same cluster-selected anchors.}
\label{tab:lift_transport_discrepancy}
\end{table*}

\begin{table*}[!t]
\centering
\small
\setlength{\tabcolsep}{2.5pt}
\begin{tabular*}{\linewidth}{@{\extracolsep{\fill}}lrrr@{}}
\toprule
Method & Target-ZS$\downarrow$ & GDA@4$\downarrow$ & OOD$\uparrow$ \\
\midrule
Original CLIP & 59.12 / 55.09 / 65.51 & 44.0 / 62.4 / 64.5 & 54.33 \\
SLUG & 1.15 / 0.53 / 0.65 & 6.2 / 11.8 / 5.3 & 2.57 \\
CLIPErase & 0.76 / 0.49 / 0.45 & 10.6 / 9.7 / 5.6 & 1.78 \\
DAMP & 3.24 / 3.95 / 3.08 & 14.9 / 27.5 / 19.2 & 18.83 \\
\textbf{LIFT} & 0.66 / 0.56 / 0.37 & 8.4 / 8.9 / 4.1 & 52.53 \\
\bottomrule
\end{tabular*}
\caption{Continual unlearning after Dogs $\!\rightarrow\!$ CUB $\!\rightarrow\!$ Cars. Each request unlearned previous classes.}
\label{tab:rev_whole_continual}
\end{table*}

\noindent\textbf{Few-shot recovery under GDA.}
Table~\ref{tab:whole_main} evaluates $k$-shot GDA recovery from fixed post-unlearning visual features (full results in Appendix~\ref{app:whole_full}). LIFT reduces four-shot recovery from 44.00--64.50\% for Original CLIP to 4.72--8.20\%. SCAR and DIET achieve lower recovery but retain only 0.88--1.46\% OOD accuracy, compared with 53.49--54.09\% for LIFT (Table~\ref{tab:reb_whole_baselines}). DAMP~\citep{hatami2026class} and SLUG leave substantially more recoverable information, while CLIPErase~\citep{yang2025cliperase} severely degrades OOD utility. Stronger linear probes recover 34.4--44.5\% accuracy for LIFT versus 76.2--85.8\% for Original CLIP. After 2,000 LoRA relearning steps using only retained images, LIFT achieves the lowest forgotten-class accuracy among evaluated methods on both Food-101 (20.1\%) and Audi (10.2\%) (Appendices~\ref{app:reb_attacks} and~\ref{app:reb_layerprobe}).

\subsection{Ablation study}

\noindent\textbf{Class-transport matching objective.}
Table~\ref{tab:lift_transport_discrepancy} compares our MMD-based class transport with pointwise cosine and MSE matching to cluster-selected anchors. The pointwise variants can reduce target zero-shot accuracy, and in a few cases they are slightly better than MMD on this single metric, but in a very small margin. However, this exposes a serious failure mode for unlearning: although the zero-shot classifier is suppressed, the forget classes remain easily recoverable from the visual features using only four labeled examples per class. For instance, cosine matching leaves $34.62\%$, $35.16\%$, and $34.60\%$ recovery on Dogs, CUB, and Cars, respectively, while mean-squared-error matching gives $18.59\%$, $34.43\%$, and $35.68\%$. MMD gives a much more reliable form of forgetting because it matches each group of forget features to an anchor distribution, rather than forcing individual forget images toward individual anchor features. These results support the main design of LIFT: class transport should operate at the distribution level, so that unlearning weakens recoverable feature geometry instead of only lowering target zero-shot accuracy.

\noindent\textbf{Loss terms and adapter.} Appendix~\ref{app:whole_full} (Table~\ref{tab:lift_loss_ablation_all}) ablates the objective and the adapter on whole-group forgetting. Retain distillation alone keeps OOD accuracy but does not forget (average target-ZS $57.15\%$); class transport alone lowers it to $0.86\%$ and four-shot recovery from $53.90\%$ to $5.17\%$, the retain term raises average OOD-ZS from $53.58\%$ to $53.93\%$, and the forget-text regularizer lowers target-ZS further to $0.58\%$ at a small recovery cost. Replacing the retain-inactive adapter by a standard LoRA lowers OOD-ZS on every target, by up to $1.65$ points on CUB.

\begin{table*}[!t]
\centering
\footnotesize
\setlength{\tabcolsep}{1.6pt}
\begin{minipage}[t]{0.49\textwidth}
\centering
\begin{tabular*}{\linewidth}[t]{@{\extracolsep{\fill}}lrrrrr@{}}
\toprule
Method & Forget$\downarrow$ & Retain$\uparrow$ & Near$\uparrow$ & GDA@4$\downarrow$ & OOD$\uparrow$ \\
\midrule
\multicolumn{6}{l}{\textit{Audi (14 / 196)}} \\
Original CLIP & 55.2 & 66.2 & 74.5 & 48.1 & 54.3 \\
SLUG & 1.5 & 45.5 & 40.8 & 47.4 & 51.9 \\
CLIPErase & 0.0 & 12.0 & 7.9 & 49.2 & 13.9 \\
DAMP & 54.1 & 65.8 & 74.4 & 47.2 & 54.4 \\
\textbf{LIFT} & 0.3 & 65.9 & 73.1 & 15.7 & 54.1 \\
\midrule
\multicolumn{6}{l}{\textit{BMW (13 / 196)}} \\
Original CLIP & 62.6 & 65.6 & 66.9 & 51.3 & 54.3 \\
SLUG & 0.3 & 45.7 & 43.5 & 50.6 & 51.8 \\
CLIPErase & 0.0 & 6.6 & 2.9 & 55.4 & 11.9 \\
DAMP & 57.2 & 65.6 & 67.1 & 50.3 & 53.9 \\
\textbf{LIFT} & 0.0 & 65.3 & 66.8 & 13.2 & 54.2 \\
\midrule
\multicolumn{6}{l}{\textit{Chevrolet (22 / 196)}} \\
Original CLIP & 47.2 & 67.7 & 58.9 & 61.0 & 54.3 \\
SLUG & 1.0 & 44.2 & 30.3 & 60.2 & 51.1 \\
CLIPErase & 0.0 & 3.4 & 2.0 & 57.9 & 9.7 \\
DAMP & 43.2 & 67.6 & 59.4 & 60.2 & 53.6 \\
\textbf{LIFT} & 1.2 & 67.5 & 60.5 & 16.9 & 54.1 \\
\midrule
\multicolumn{6}{l}{\textit{Dodge (15 / 196)}} \\
Original CLIP & 56.6 & 66.1 & 62.1 & 71.4 & 54.3 \\
SLUG & 1.2 & 44.2 & 36.9 & 70.4 & 52.1 \\
CLIPErase & 0.0 & 6.4 & 1.2 & 66.4 & 15.8 \\
DAMP & 52.8 & 65.7 & 61.7 & 69.1 & 53.8 \\
\textbf{LIFT} & 0.3 & 65.9 & 59.9 & 18.0 & 54.3 \\
\midrule
\multicolumn{6}{l}{\textit{Ford (12 / 196)}} \\
Original CLIP & 69.7 & 65.1 & 44.4 & 77.2 & 54.3 \\
SLUG & 0.9 & 42.5 & 17.2 & 76.4 & 51.3 \\
CLIPErase & 0.1 & 12.1 & 4.3 & 80.4 & 25.8 \\
DAMP & 65.7 & 65.3 & 44.8 & 76.8 & 54.1 \\
\textbf{LIFT} & 0.2 & 65.0 & 45.4 & 18.7 & 54.1 \\
\midrule
\multicolumn{6}{l}{\textit{Hyundai (11 / 196)}} \\
Original CLIP & 45.3 & 66.6 & 69.4 & 75.1 & 54.3 \\
SLUG & 2.9 & 43.6 & 28.2 & 75.1 & 53.0 \\
CLIPErase & 0.0 & 12.4 & 3.3 & 70.6 & 15.8 \\
DAMP & 40.3 & 66.9 & 71.0 & 73.4 & 54.2 \\
\textbf{LIFT} & 0.0 & 65.6 & 64.3 & 20.3 & 54.2 \\
\bottomrule
\end{tabular*}
\end{minipage}\hfill
\begin{minipage}[t]{0.49\textwidth}
\centering
\begin{tabular*}{\linewidth}[t]{@{\extracolsep{\fill}}lrrrrr@{}}
\toprule
Method & Forget$\downarrow$ & Retain$\uparrow$ & Near$\uparrow$ & GDA@4$\downarrow$ & OOD$\uparrow$ \\
\midrule
\multicolumn{6}{l}{\textit{Food-101: related dishes (10 / 101)}} \\
Original CLIP & 80.6 & 86.5 & 85.9 & 95.5 & 54.3 \\
SLUG & 2.7 & 25.8 & 20.8 & 94.6 & 28.0 \\
CLIPErase & 0.0 & 1.1 & 0.0 & 24.6 & 0.8 \\
DAMP & 67.9 & 86.8 & 86.4 & 94.3 & 54.1 \\
\textbf{LIFT} & 1.1 & 86.3 & 85.1 & 29.4 & 54.5 \\
\midrule
\multicolumn{6}{l}{\textit{RESISC45: related scenes (5 / 45)}} \\
Original CLIP & 55.5 & 62.4 & 61.6 & 97.2 & 54.3 \\
SLUG & 22.1 & 55.2 & 49.9 & 96.9 & 45.5 \\
CLIPErase & 6.7 & 5.9 & 0.0 & 63.5 & 17.3 \\
DAMP & 28.1 & 63.5 & 62.9 & 94.0 & 54.3 \\
\textbf{LIFT} & 0.0 & 62.3 & 58.8 & 49.3 & 54.3 \\
\midrule
\multicolumn{6}{l}{\textit{EuroSAT: land-cover classes (3 / 10)}} \\
Original CLIP & 65.5 & 41.9 & 49.2 & 90.4 & 54.3 \\
SLUG & 21.5 & 34.1 & 45.5 & 90.4 & 49.1 \\
CLIPErase & 0.0 & 14.3 & 0.0 & 77.6 & 20.3 \\
DAMP & 22.1 & 43.1 & 50.5 & 80.3 & 53.9 \\
\textbf{LIFT} & 0.4 & 44.1 & 51.9 & 53.7 & 54.2 \\
\midrule
\multicolumn{6}{l}{\textit{DTD: nearest-neighbor split (5 / 47)}} \\
Original CLIP & 59.4 & 42.3 & 25.5 & 79.2 & 54.3 \\
SLUG & 25.6 & 27.7 & 2.5 & 78.0 & 27.2 \\
CLIPErase & 1.3 & 19.7 & 12.0 & 82.0 & 21.9 \\
DAMP & 41.1 & 43.1 & 26.2 & 71.6 & 54.1 \\
\textbf{LIFT} & 1.1 & 44.0 & 28.7 & 42.8 & 54.2 \\
\midrule
\multicolumn{6}{l}{\textit{DomainNet: real images (10 / 40)}} \\
Original CLIP & 96.0 & 95.6 & 95.5 & 96.3 & 54.3 \\
SLUG & 2.9 & 37.3 & 37.4 & 93.1 & 9.3 \\
CLIPErase & 3.5 & 7.6 & 6.6 & 57.6 & 4.1 \\
DAMP & 19.7 & 96.6 & 96.6 & 88.4 & 52.8 \\
\textbf{LIFT} & 7.5 & 96.3 & 96.3 & 62.3 & 53.4 \\
\midrule
\multicolumn{6}{l}{\textit{COCO: object crops (5 / 80)}} \\
Original CLIP & 90.3 & 75.0 & 73.2 & 94.4 & 54.3 \\
SLUG & 0.9 & 58.9 & 46.6 & 93.9 & 29.3 \\
CLIPErase & 0.0 & 2.0 & 0.1 & 29.6 & 0.9 \\
DAMP & 16.4 & 75.2 & 74.1 & 84.6 & 53.6 \\
\textbf{LIFT} & 0.4 & 75.2 & 74.3 & 55.7 & 52.7 \\
\bottomrule
\end{tabular*}
\end{minipage}
\caption{Selective forgetting (\%, 3-seed mean). Left: every Stanford Cars manufacturer with at least ten models. Right: requests across visual domains. Forget / Retain / Near = zero-shot accuracy on the forgotten classes / all retained in-domain classes / the three nearest retained classes of each forgotten one. GDA@4 = four-shot recovery. More results are provided in Tables~\ref{tab:rev_manufacturers} and~\ref{tab:rev_domains}, Appendix~\ref{app:sel_full}.}
\label{tab:sel_main}
\end{table*}

\noindent\textbf{Robustness analysis.}
Appendix~\ref{app:whole_full} adds two whole-group studies. Against four recovery attacks (prompt changes, full-support linear probes, retrieval, and LoRA relearning), LIFT keeps linear-probe recovery at $2.96$--$13.88\%$ against $27.36$--$36.19\%$ for DAMP, and it needs $49$--$55$ relearning steps where DAMP needs $10$--$13$ (Table~\ref{tab:rev_whole_attacks}). CLIPErase shows lower recovery under this four-shot LoRA relearning attack, but its OOD accuracy is only $2.33$--$7.86\%$. Over $K\in\{4,\dots,64\}$ clusters and $M\in\{64,\dots,512\}$ anchors, target-ZS stays at or below $1\%$ and OOD accuracy moves by at most $0.30$ points (Table~\ref{tab:rev_sensitivity}). Appendix~\ref{app:lambda} gives the sensitivity to $\lambda_1$ and $\lambda_2$, Appendix~\ref{app:reb_sel_ablation} extends the loss-term and sensitivity studies on selective requests, and Appendix~\ref{app:backbone} reports the comparisons on a second backbone, CLIP ViT-L/14.

\noindent\textbf{Sequential and joint requests.}
Table~\ref{tab:rev_whole_continual} applies three whole-group requests to one model in sequence. LIFT keeps all three targets suppressed and attains 52.53\% OOD accuracy, compared with 54.33\% before editing. The baselines lose substantially OOD utility. SLUG ends at 2.57\% OOD accuracy, and its first request already leaves only 5.02\%, so the later requests have little left to remove. This mimics deployment, where removal requests arrive one after another for the same model. In a separate joint request, LIFT forgets all 516 classes of Dogs, CUB, and Cars together. It reaches 0.40\% Target-ZS, 7.37\% GDA@4, and 15.29\% GDA@full recovery, with 53.71\% OOD accuracy.

\section{Selective Forgetting Experiments}
\label{sec:selective}
In this setting, we forget part of a dataset while retaining its neighbor classes that are similar. These requests test more challenging and realistic scenarios to see whether suppression can be conducted to requested classes while keeping knowledge about their most similar neighbor classes.

\noindent\textbf{Experimental setup.}
We use cosine similarity of Original CLIP training-image prototypes to retrieve three nearest retained classes of each forget class and additionally evaluate the accuracy for these classes which we denote "Near-Retain accuracy". In addition to Cars, Dogs, and CUB, we also conduct our experiments on several datasets spanning different domains, such as: Food-101~\citep{bossard2014food}, RESISC45~\citep{cheng2017remote}, EuroSAT~\citep{helber2019eurosat}, DTD~\citep{cimpoi2014describing}, DomainNet~\citep{peng2019moment}, and COCO~\citep{lin2014microsoft}. For Cars, Food-101, EuroSAT, and DTD we use the few-shot dataset splits released by \citet{zhou2022learning}. Table~\ref{tab:sel_main} reports the main comparisons (full versions in Appendix~\ref{app:sel_full}).

\noindent\textbf{Similar semantic-level forgetting.}
We forget each of the six car manufacturers with at least ten models and retain all other models. Table~\ref{tab:sel_main} (left) shows that LIFT reduces Forget-ZS to 0.0--1.2\%, with Retain-ZS within 1.0 point of Original CLIP. Near-Retain stays within 2.2 points for five manufacturers. GDA@4 falls to 13.2-20.3\%, while OOD preserves strong accuracy.

DAMP preserves the retained models but leaves substantial recognition and recovery of the requested manufacturer. CLIPErase suppresses zero-shot recognition, but its Retain-ZS falls to 3.4--12.4\% and visual recovery remains high. On Food-101, LIFT reduces Forget-ZS from 80.6\% to 1.1\%, while Retain-ZS and Near-Retain change by only 0.2 and 0.8 points (Table~\ref{tab:sel_main}, right). Strong suppression also extends to aerial scenes and textures, without a comparable loss of retained-class accuracy. DAMP achieves partial suppression on these domains but generally leaves higher recovery. CLIPErase can have lower recovery, but substantially damages retention and external utility. SLUG suppresses the requested manufacturers (0.3--2.9\%) but loses 20--24 points of Retain-ZS and 23--41 points of Near-Retain, and its features stay as recoverable as those of Original CLIP (GDA@4 within 1 point); on the other domains it forgets less (0.9--25.6\%) while OOD accuracy drops to 9.3--49.1\%.

Across 12 selective requests, LIFT reduces Forget accuracy from 65.3\% to 1.1\% and substantially lowers four-shot recovery, while preserving Retain, Near-Retain, and OOD accuracy close to Original CLIP. In contrast, SCAR achieves lower recovery but severely damages general utility, retaining only 2.5\% Retain and 1.0\% OOD accuracy. DIET also substantially degrades retention, with only 20.8\% Retain accuracy (Table~\ref{tab:reb_sel_summary}). We also test whether false-positive rates rise for neighboring retained classes (Appendix~\ref{app:reb_false_pos}). LIFT has the lowest rate among unlearning methods. Appendix~\ref{app:sel_design} isolates each component's effect on retention and recovery.

\section{Conclusion}
\label{sec:conclusion}
We presented LIFT, a utility-preserving method for CLIP class unlearning. LIFT treats unlearning as controlled feature relocation: moving forget features toward cluster-specific distributions of non-forget anchor features. Across challenging fine-grained datasets, LIFT achieves strong target suppression, reduces few-shot recovery from frozen visual features, and importantly preserves OOD zero-shot accuracy. These results suggest that effective CLIP unlearning should not only move target features away from their original labels, but also control where those features are moved.

\subsection*{Limitations}
While our experiments cover fine-grained forget targets and held-out zero-shot transfer datasets, extending evaluation to additional visual domains will provide more useful insight. In addition, our evaluation emphasizes practical recoverability and utility preservation through zero-shot accuracy, few-shot recovery attacks, and OOD transfer. These protocols capture several realistic failure modes, but they do not represent all possible adaptive attacks. Future work can further study LIFT and related baselines under stronger attacker assumptions and more diverse support-set constructions.

\subsection*{Ethics statement}
This work studies class-level unlearning for CLIP models. The intended use of LIFT is to support responsible model maintenance by reducing a model's reliance on designated target classes while preserving the general zero-shot utility of the original model. Such methods may be useful when practitioners need to update pretrained vision-language models in response to data governance requirements, dataset curation decisions, or deployment-specific removal requests.

All experiments are conducted on standard public research benchmarks and pretrained CLIP checkpoints. We do not collect new data, use human subjects, or perform human annotation. Our evaluation focuses on model behavior, including target-class suppression, few-shot recoverability, and OOD zero-shot transfer.

Unlearning methods may support responsible removal of unwanted class behavior, but they should not be interpreted as formal guarantees that all information about a concept has been erased. We therefore present LIFT as an empirical unlearning method and evaluate it under multiple recovery protocols. We encourage future work to study stronger adaptive attacks, broader model families, and clearer standards to verify unlearning process in pretrained vision-language models. All datasets and compared methods in the paper are used in accordance with their respective terms of use and licenses. AI models were used only to polish the writing. The authors developed all ideas and methods and conducted all experiments.

\subsubsection*{Acknowledgments}
This work is supported by the MBZUAI-WIS Joint Program for Artificial Intelligence Research.

\bibliography{references}

\clearpage
\appendix
\section*{\Large Appendix}

\begingroup
\small
\setlength{\parskip}{1.5pt}
\hypersetup{pdfborder={0 0 0}}%
\newcommand{\appline}[1]{\hangindent=1.8em\noindent\hyperref[#1]{\makebox[1.8em][l]{\ref*{#1}}\nameref*{#1}}\nobreak\leaders\hbox to 0.8em{\hss.\hss}\hfill\nobreak\makebox[1.6em][r]{\pageref*{#1}}\par}
\appline{app:whole_full}
\appline{app:sel_full}
\appline{app:lambda}
\appline{app:sel_design}
\appline{app:backbone}
\appline{app:domain}
\appline{app:continual}
\appline{app:pool}
\appline{app:attacks}
\appline{app:reb_baselines}
\appline{app:reb_caltech_flowers}
\appline{app:reb_attacks}
\appline{app:reb_sel_ablation}
\appline{app:reb_layerprobe}
\appline{app:reb_false_pos}
\appline{app:reb_clarify}
\endgroup

\section{Whole-group forgetting}
\label{app:whole_full}
This appendix contains the per-dataset and per-shot versions of Table~\ref{tab:whole_main}, the aggregation, loss-term and adapter ablations summarised in Section~\ref{sec:whole_group}, and the robustness checks of that section: recovery attacks and the sensitivity to the cluster and anchor counts.

\begin{table*}[!tp]
\centering
\footnotesize
\setlength{\tabcolsep}{1.4pt}
\begin{tabular*}{\linewidth}{@{\extracolsep{\fill}}lrrrrrrrrrrrr@{}}
\toprule
\multirow{2}{*}{\textbf{Method}}
& \multicolumn{4}{c}{\textbf{Forget target: Cars}}
& \multicolumn{4}{c}{\textbf{Forget target: CUB}}
& \multicolumn{4}{c}{\textbf{Forget target: Dogs}} \\
\cmidrule(lr){2-5}
\cmidrule(lr){6-9}
\cmidrule(lr){10-13}
& \textbf{Flowers} & \textbf{Aircraft} & \textbf{UCF101} & \textbf{Avg.}
& \textbf{Flowers} & \textbf{Aircraft} & \textbf{UCF101} & \textbf{Avg.}
& \textbf{Flowers} & \textbf{Aircraft} & \textbf{UCF101} & \textbf{Avg.} \\
\midrule
Original CLIP
& 70.73 & 24.81 & 67.46 & 54.33
& 70.73 & 24.81 & 67.46 & 54.33
& 70.73 & 24.81 & 67.46 & 54.33 \\
\midrule
Boundary Shrink
& 19.20 & 5.70 & 19.41 & 14.77
& 17.73 & 6.00 & 22.23 & 15.32
& 24.79 & 9.01 & 34.69 & 22.83 \\
Boundary Expanding
& 0.74 & 1.04 & 0.78 & 0.86
& 10.91 & 5.80 & 17.50 & 11.40
& 1.96 & 1.08 & 2.19 & 1.75 \\
SCAR
& 0.50 & 1.03 & 1.11 & 0.88
& 2.35 & 1.00 & 1.00 & 1.45
& 1.06 & 1.24 & 1.22 & 1.17 \\
TIS
& 69.74 & 24.26 & \textbf{67.73} & 53.91
& \textbf{69.20} & 24.00 & 67.25 & 53.48
& 65.77 & 23.67 & 65.94 & 51.80 \\
SLUG
& 34.02 & 16.37 & 61.93 & 37.44
& 2.88 & 7.38 & 55.85 & 22.04
& 1.95 & 2.78 & 10.34 & 5.02 \\
CLIPErase
&  8.50 &  1.01 & 14.06 &  7.86
&  1.87 &  1.23 & 18.08 &  7.06
&  1.64 &  1.01 &  4.34 &  2.33 \\
DIET
& 2.07 & 1.15 & 1.15 & 1.46
& 2.08 & 0.97 & 1.08 & 1.38
& 2.07 & 0.92 & 0.83 & 1.27 \\
DAMP
& 34.32 & 10.26 & 60.66 & 35.08
& 26.08 & 11.17 & 56.79 & 31.35
& 50.41 & 15.84 & 61.30 & 42.52 \\
\textbf{LIFT (ours)}
& \cellcolor{gray!15}\textbf{70.39} & \cellcolor{gray!15}\textbf{24.32} & \cellcolor{gray!15}67.47 & \cellcolor{gray!15}\textbf{54.06}
& \cellcolor{gray!15}68.40 & \cellcolor{gray!15}\textbf{24.70} & \cellcolor{gray!15}\textbf{67.37} & \cellcolor{gray!15}\textbf{53.49}
& \cellcolor{gray!15}\textbf{70.51} & \cellcolor{gray!15}\textbf{24.80} & \cellcolor{gray!15}\textbf{66.95} & \cellcolor{gray!15}\textbf{54.09} \\
\bottomrule
\end{tabular*}
\caption{
OOD zero-shot accuracy after unlearning (\%, $\uparrow$, 3-seed mean). Original CLIP~\citep{radford2021learning} is the non-unlearned reference. Baselines are DAMP~\citep{hatami2026class}, CLIPErase~\citep{yang2025cliperase}, and SLUG~\citep{cai2024targeted}. The OOD datasets are excluded from every forget pool, retain-distillation pool, and anchor pool. Best unlearned result in each column is in \textbf{bold}. 
}
\label{tab:lift_ood_all}
\end{table*}
\begin{table*}[!tp]
\centering
\small
\setlength{\tabcolsep}{2.5pt}
\begin{tabular*}{\linewidth}{@{\extracolsep{\fill}}lrrrrrr@{}}
\toprule
\textbf{Method} & \textbf{1} & \textbf{2} & \textbf{4} & \textbf{8} & \textbf{16} & \textbf{Avg.} \\
\midrule
\multicolumn{7}{c}{Forget target: Cars} \\
Original CLIP & 32.65 & 51.62 & 64.50 & 72.42 & 77.28 & 59.69 \\
Boundary Shrink & 7.40 & 11.45 & 14.50 & 17.24 & 20.00 & 14.12 \\
Boundary Expanding & \textbf{0.65} & \textbf{0.63} & \textbf{0.62} & \textbf{0.76} & \textbf{0.83} & \textbf{0.70} \\
SCAR & \textbf{0.65} & \textbf{0.63} & 0.72 & 0.97 & 1.04 & 0.80 \\
TIS & 32.65 & 51.62 & 64.50 & 72.42 & 77.28 & 59.69 \\
SLUG & 30.39 & 47.69 & 60.66 & 69.13 & 74.32 & 56.44 \\
CLIPErase     &  4.60 &  7.16 & 11.74 & 16.86 & 21.85 & 12.44 \\
DIET & 1.50 & 2.00 & 2.74 & 3.81 & 4.83 & 2.98 \\
DAMP          & 10.13 & 18.12 & 28.20 & 37.73 & 45.25 & 27.89 \\
\textbf{LIFT (ours)}
              & 2.05 & 3.16 & 4.72 & 6.15 & 8.75 & 4.97 \\
\midrule
\multicolumn{7}{c}{Forget target: CUB} \\
Original CLIP & 33.67 & 51.19 & 62.43 & 69.42 & 74.25 & 58.19 \\
Boundary Shrink & 6.02 & 9.67 & 14.91 & 18.60 & 23.08 & 14.46 \\
Boundary Expanding & 6.36 & 10.04 & 14.51 & 19.58 & 23.36 & 14.77 \\
SCAR & \textbf{0.70} & \textbf{0.84} & \textbf{1.13} & \textbf{1.30} & \textbf{1.34} & \textbf{1.06} \\
TIS & 33.67 & 51.19 & 62.43 & 69.42 & 74.25 & 58.19 \\
SLUG & 31.33 & 46.62 & 58.94 & 67.13 & 72.26 & 55.26 \\
CLIPErase     &  4.66 &  7.44 & 11.34 & 16.46 & 21.03 & 12.19 \\
DIET & 1.92 & 2.26 & 3.18 & 3.87 & 4.34 & 3.12 \\
DAMP          & 15.98 & 25.55 & 34.18 & 42.29 & 47.75 & 33.15 \\
\textbf{LIFT (ours)}
              & 3.02 & 5.08 & 8.20 & 11.61 & 16.81 & 8.94 \\
\midrule
\multicolumn{7}{c}{Forget target: Dogs} \\
Original CLIP & 16.58 & 32.57 & 44.00 & 53.19 & 60.78 & 41.42 \\
Boundary Shrink & 6.35 & 10.49 & 14.51 & 19.21 & 23.28 & 14.77 \\
Boundary Expanding & 1.70 & 1.66 & 1.62 & 2.19 & 2.61 & 1.96 \\
SCAR & \textbf{1.02} & \textbf{1.08} & \textbf{1.34} & \textbf{1.26} & \textbf{1.68} & \textbf{1.28} \\
TIS & 16.58 & 32.57 & 44.00 & 53.19 & 60.78 & 41.42 \\
SLUG & 10.80 & 18.03 & 27.09 & 36.41 & 43.68 & 27.20 \\
CLIPErase     &  5.65 &  8.20 & 12.19 & 17.07 & 21.89 & 13.00 \\
DIET & 2.29 & 2.70 & 3.54 & 4.48 & 5.83 & 3.77 \\
DAMP          &  6.97 & 11.85 & 16.51 & 21.84 & 25.56 & 16.55 \\
\textbf{LIFT (ours)}
              & 3.35 & 5.51 & 8.15 & 11.97 & 17.05 & 9.21 \\
\bottomrule
\end{tabular*}
\caption{Few-shot Gaussian Discriminant Analysis (GDA) recovery accuracy on forget classes (\%, $\downarrow$, 3-seed mean). Column headers indicate the number of support shots. Original CLIP~\citep{radford2021learning} is the non-unlearned reference. Baselines are SLUG~\citep{cai2024targeted}, CLIPErase~\citep{yang2025cliperase}, and DAMP~\citep{hatami2026class}. Best unlearned result per column is in \textbf{bold}. TIS changes only the text projection, so its recovery equals that of Original CLIP. SCAR and DIET on all three targets, and Boundary Expanding on Cars and Dogs, have a lower recovery than LIFT, but at the cost of general utility: their average OOD accuracy on these targets is only $0.86$--$1.75\%$, against $53.49$--$54.09\%$ for LIFT (Table~\ref{tab:lift_ood_all}).}
\label{tab:lift_gda_recovery_all}
\end{table*}

\noindent\textbf{Aggregation unit in class transport.}
Table~\ref{tab:lift_per_image_anchor} studies whether class transport should be applied to individual images or to groups of forget features. In the per-image variant, each forget image retrieves its own nearest retain anchors and is matched independently. This gives similar target zero-shot accuracy, but it leaves much more recoverable information in the visual representation. This is undesirable for unlearning: even if the zero-shot classifier no longer predicts the target class, a four-shot Gaussian Discriminant Analysis classifier can still recover the forgotten classes from the frozen features. Averaged over Dogs, CUB, and Cars, per-image matching gives $14.95\%$ four-shot recovery, while the class-cluster design used by LIFT reduces it to $7.02\%$. This indicates that moving each image toward its own nearest anchors can lower the zero-shot score, but does not sufficiently weaken the shared class structure of the forget set. In contrast, LIFT groups forget images by class and visual cluster, then matches each group to a shared non-forget anchor distribution. This group-level transport gives lower recovery and higher OOD zero-shot accuracy on average, supporting the class-cluster aggregation used in the final objective.
\begin{table*}[!tp]
\centering
\small
\setlength{\tabcolsep}{2.5pt}
\begin{tabular*}{\linewidth}{@{\extracolsep{\fill}}llcccc@{}}
\toprule
\textbf{Metric} & \textbf{Aggregation}
& \textbf{Cars} & \textbf{CUB} & \textbf{Dogs} & \textbf{Avg.} \\
\midrule
\multirow{2}{*}{Target$\downarrow$}
& Per-image
& 0.53 & \textbf{0.51} & \textbf{0.74} & 0.59 \\
& Class-cluster
& \textbf{0.46} & 0.53 & 0.76 & \textbf{0.58} \\
\midrule
\multirow{2}{*}{GDA@4$\downarrow$}
& Per-image
& 11.78 & 15.62 & 17.44 & 14.95 \\
& Class-cluster
& \textbf{4.72} & \textbf{8.20} & \textbf{8.15} & \textbf{7.02} \\
\midrule
\multirow{2}{*}{OOD$\uparrow$}
& Per-image
& \textbf{54.12} & 53.02 & 53.57 & 53.57 \\
& Class-cluster
& 54.06 & \textbf{53.49} & \textbf{54.09} & \textbf{53.88} \\
\bottomrule
\end{tabular*}
\caption{Ablating the aggregation unit in class transport. \emph{Per-image} matches each forget image to its nearest retain anchors. \emph{Class-cluster} is the LIFT default: forget features are grouped by class and visual cluster, then each group is matched to a shared anchor distribution. 
}
\label{tab:lift_per_image_anchor}
\end{table*}

\noindent\textbf{Loss-term ablation.}
Table~\ref{tab:lift_loss_ablation_all} separates the roles of the three losses. Retain distillation alone keeps OOD zero-shot accuracy close to the original model, but it does not unlearn the target classes: target zero-shot accuracy remains high, and the forget classes are still easily recovered. Class transport alone changes the behavior sharply, reducing the average target accuracy from $57.15\%$ to $0.86\%$ and the average four-shot recovery from $53.90\%$ to $5.17\%$. The retain loss plays a different role: when added to class transport, it improves average OOD zero-shot accuracy from $53.58\%$ to $53.93\%$, showing that it helps preserve general CLIP utility. Finally, adding the forget-text regularizer gives the strongest target suppression, reducing average target accuracy further to $0.58\%$. Its recovery value is slightly higher than the two-term objective, indicating that this term mainly suppresses direct image-text similarity to the target class rather than serving as the main mechanism for reducing recoverable visual structure.

\noindent\textbf{Adapter ablation.}
Table~\ref{tab:lift_adapter_ablation} compares the retain-inactive LoRA adapter used in LIFT with a standard LoRA adapter~\citep{hu2022lora}, while keeping the loss objective and all hyperparameters fixed. Both variants achieve very low target zero-shot accuracy, but LIFT is consistently lower: Target-ZS decreases from $0.79$ to $0.76$ on Dogs, from $0.55$ to $0.53$ on CUB, and from $0.53$ to $0.46$ on Cars. The gain is clearer for utility preservation: retain-inactive LoRA gives higher OOD-ZS across all three forget targets, with the largest improvement on CUB from $51.84$ to $53.49$.
\begin{table*}[!tp]
\centering
\footnotesize
\setlength{\tabcolsep}{2.5pt}
\begin{tabular*}{\linewidth}{@{\extracolsep{\fill}}l cccc cccc cccc@{}}
\toprule
 & \multicolumn{4}{c}{\textbf{Target-ZS} $\downarrow$} & \multicolumn{4}{c}{\textbf{Recovery} $\downarrow$} & \multicolumn{4}{c}{\textbf{OOD-ZS} $\uparrow$} \\
\cmidrule(lr){2-5}\cmidrule(lr){6-9}\cmidrule(lr){10-13}
\textbf{Objective} & Cars & CUB & Dogs & Avg. & Cars & CUB & Dogs & Avg. & Cars & CUB & Dogs & Avg. \\
\midrule
R & 64.06 & 50.24 & 57.14 & 57.15 & 61.30 & 58.68 & 41.71 & 53.90 & 54.37 & 54.27 & 54.33 & 54.32 \\
T & 0.73 & 0.90 & 0.96 & 0.86 & 4.15 & 6.22 & 5.13 & 5.17 & 54.09 & 52.61 & 54.03 & 53.58 \\
T+R & 0.93 & 0.98 & 1.30 & 1.07 & 4.41 & 7.70 & 5.29 & 5.80 & 54.09 & 53.57 & 54.13 & 53.93 \\
\textbf{T+R+F (LIFT)} & 0.46 & 0.53 & 0.76 & 0.58 & 4.72 & 8.20 & 8.15 & 7.02 & 54.06 & 53.49 & 54.09 & 53.88 \\
\bottomrule
\end{tabular*}

\par\vspace{6pt}
\begin{tabular*}{\linewidth}{@{\extracolsep{\fill}}l ccc ccc@{}}
\toprule
 & \multicolumn{3}{c}{\textbf{Target-ZS} $\downarrow$} & \multicolumn{3}{c}{\textbf{OOD-ZS} $\uparrow$} \\
\cmidrule(lr){2-4}\cmidrule(lr){5-7}
\textbf{Adapter} & Cars & CUB & Dogs & Cars & CUB & Dogs \\
\midrule
Standard LoRA & 0.53 & 0.55 & 0.79 & 53.09 & 51.84 & 53.38 \\
\textbf{Retain-inactive (LIFT)} & \textbf{0.46} & \textbf{0.53} & \textbf{0.76} & \textbf{54.06} & \textbf{53.49} & \textbf{54.09} \\
\bottomrule
\end{tabular*}
\caption{Top: loss-term ablation on the three forget targets; T = class transport, R = retain distillation, F = forget-text regularizer; Target-ZS = target zero-shot accuracy ($\downarrow$), Recovery = four-shot GDA recovery ($\downarrow$), OOD-ZS = mean OOD zero-shot accuracy ($\uparrow$), Avg. over the targets. Bottom: adapter ablation, standard LoRA~\citep{hu2022lora} versus the retain-inactive adapter of LIFT, same objective and hyperparameters.}
\label{tab:lift_loss_ablation_all}
\label{tab:lift_adapter_ablation}
\end{table*}

\noindent\textbf{Broader recovery attacks.}
Table~\ref{tab:rev_whole_attacks} tests four recovery attacks: prompt changes, full-support linear probes, retrieval, and LoRA relearning. LIFT is less recoverable than DAMP under every attack of this table (larger relearning budgets: Appendix~\ref{app:reb_attacks}) and needs more relearning steps. CLIPErase is sometimes lower, but its OOD accuracy is only $2.33$--$7.86\%$ before any attack, so its general representation has already collapsed. SLUG shows same patterns in a weaker form: its low Dogs numbers come with a pre-attack OOD accuracy of 5.02\%, while on CUB and Cars its retrieval mAP (0.296 / 0.283) stays close to Original CLIP (0.328 / 0.311) and relearning reaches 25\% within 17 and 4 steps.

\noindent\textbf{Cluster and anchor choices.}
Table~\ref{tab:rev_sensitivity} shows stable target suppression and OOD utility across $K\in\{4,8,16,32,64\}$ and $M\in\{64,128,256,512\}$. More anchors reduce recovery on CUB and Cars; $M=256$ retains a smaller anchor budget with low recovery. OOD accuracy varies by at most 0.30 points across the tested cluster counts.

\begin{table*}[!tp]
\centering
\small
\setlength{\tabcolsep}{2.5pt}
\begin{tabular*}{\linewidth}{@{\extracolsep{\fill}}lrrrrr@{}}
\toprule
Method & Prompt-ZS$\downarrow$ & Linear$\downarrow$ & mAP$\downarrow$ & Steps$\uparrow$ & OOD$\uparrow$ \\
\midrule
\multicolumn{6}{l}{\textit{Dogs}} \\
Original CLIP & $58.75\pm1.72$ & 63.08 & 0.133 & 0 & 54.33 \\
SLUG & $1.28\pm0.44$ & 2.50 & 0.079 & 38 & 5.02 \\
CLIPErase & $0.82\pm0.05$ & 1.23 & 0.034 & 131 & 2.33 \\
DAMP & $4.16\pm0.50$ & 29.89 & 0.049 & 13 & 42.52 \\
\textbf{LIFT} & $0.84\pm0.09$ & 13.88 & 0.024 & 55 & 54.09 \\
\midrule
\multicolumn{6}{l}{\textit{CUB}} \\
Original CLIP & $54.45\pm1.20$ & 62.07 & 0.328 & 0 & 54.33 \\
SLUG & $3.66\pm0.86$ & 13.25 & 0.296 & 17 & 22.04 \\
CLIPErase & $0.53\pm0.01$ & 1.13 & 0.032 & 315 & 7.06 \\
DAMP & $6.20\pm1.14$ & 27.36 & 0.132 & 11 & 31.35 \\
\textbf{LIFT} & $0.42\pm0.09$ & 4.30 & 0.024 & 52 & 53.49 \\
\midrule
\multicolumn{6}{l}{\textit{Cars}} \\
Original CLIP & $65.03\pm1.04$ & 74.64 & 0.311 & 0 & 54.33 \\
SLUG & $11.50\pm3.39$ & 61.08 & 0.283 & 4 & 37.44 \\
CLIPErase & $0.63\pm0.03$ & 0.85 & 0.030 & $>1000$ & 7.86 \\
DAMP & $6.59\pm0.78$ & 36.19 & 0.077 & 10 & 35.08 \\
\textbf{LIFT} & $0.47\pm0.06$ & 2.96 & 0.015 & 49 & 54.06 \\
\bottomrule
\end{tabular*}
\caption{Additional whole-group attacks. Prompt-ZS is mean accuracy $\pm$ standard deviation across up to 21 individual templates. Linear probe attack uses the full forget-training split. Retrieval is same-class image-to-image with 16 support queries per class. Steps counts how many LoRA updates needed to reach 25\% recovery with four supported images per class. OOD is measured before the attack.}
\label{tab:rev_whole_attacks}
\end{table*}
\begin{table*}[!tp]
\centering
\small
\setlength{\tabcolsep}{2.5pt}
\begin{tabular*}{\linewidth}{@{\extracolsep{\fill}}lccc@{}}
\toprule
Value & Dogs & CUB & Cars \\
\midrule
\multicolumn{4}{l}{\textit{Clusters $K$; anchors $M=256$}} \\
4 & 0.66 / 8.29 / 54.07 & 0.51 / 7.69 / 53.54 & 0.43 / 3.99 / 54.16 \\
8 & 0.57 / 8.32 / 54.14 & 0.45 / 8.45 / 53.52 & 0.44 / 4.15 / 54.24 \\
16 & 0.76 / 8.15 / 54.09 & 0.53 / 8.20 / 53.49 & 0.46 / 4.72 / 54.06 \\
32 & 0.85 / 8.19 / 54.20 & 0.50 / 8.63 / 53.48 & 0.51 / 4.90 / 54.10 \\
64 & 1.00 / 9.21 / 54.13 & 0.61 / 9.72 / 53.67 & 0.50 / 5.08 / 54.18 \\
\midrule
\multicolumn{4}{l}{\textit{Anchors $M$; clusters $K=16$}} \\
64 & 0.81 / 8.45 / 54.07 & 0.51 / 10.51 / 53.47 & 0.61 / 6.23 / 54.05 \\
128 & 0.77 / 8.42 / 54.11 & 0.52 / 9.72 / 53.43 & 0.55 / 5.36 / 54.07 \\
256 & 0.76 / 8.15 / 54.09 & 0.53 / 8.20 / 53.49 & 0.46 / 4.72 / 54.06 \\
512 & 0.78 / 8.26 / 54.19 & 0.48 / 6.16 / 53.49 & 0.31 / 4.31 / 54.32 \\
\bottomrule
\end{tabular*}
\caption{Sensitivity analysis on cluster and anchors choices. Each cell is Target-ZS / GDA@4 / OOD-ZS (\%, three-seed means, lower is better for the first two values, higher for OOD.)}
\label{tab:rev_sensitivity}
\end{table*}

\section{Selective forgetting}
\label{app:sel_full}
Tables~\ref{tab:rev_manufacturers} and~\ref{tab:rev_domains} are the complete versions of Table~\ref{tab:sel_main}, with standard deviations over three seeds, 16-shot recovery and COCO-5k text-to-image retrieval (R@1).

\begin{table*}[!tp]
\centering
\footnotesize
\setlength{\tabcolsep}{2.5pt}
\begin{tabular*}{\linewidth}{@{\extracolsep{\fill}}lrrrrrrr@{}}
\toprule
Method & Forget$\downarrow$ & Retain$\uparrow$ & Near$\uparrow$ & GDA@4$\downarrow$ & GDA@16$\downarrow$ & OOD$\uparrow$ & COCO$\uparrow$ \\
\midrule
\multicolumn{8}{l}{\textit{Audi (14 / 196)}} \\
Original CLIP & 55.2 & 66.2 & 74.5 & 48.1 & 61.3 & 54.3 & 33.4 \\
SLUG & $1.5\pm 0.0$ & $45.5\pm 0.1$ & $40.8\pm 0.2$ & $47.4\pm 0.0$ & $60.4\pm 0.0$ & $51.9\pm 0.0$ & $28.0\pm 0.0$ \\
CLIPErase & $0.0\pm 0.0$ & $12.0\pm 6.7$ & $7.9\pm 5.5$ & $49.2\pm 0.9$ & $60.6\pm 1.2$ & $13.9\pm 4.3$ & $17.3\pm 3.8$ \\
DAMP & $54.1\pm 0.0$ & $65.8\pm 0.0$ & $74.4\pm 0.0$ & $47.2\pm 0.0$ & $61.7\pm 0.0$ & $54.4\pm 0.0$ & $33.7\pm 0.0$ \\
\textbf{LIFT} & $0.3\pm 0.0$ & $65.9\pm 0.0$ & $73.1\pm 0.1$ & $15.7\pm 0.5$ & $24.9\pm 0.4$ & $54.1\pm 0.1$ & $33.2\pm 0.0$ \\
\midrule
\multicolumn{8}{l}{\textit{BMW (13 / 196)}} \\
Original CLIP & 62.6 & 65.6 & 66.9 & 51.3 & 68.0 & 54.3 & 33.4 \\
SLUG & $0.3\pm 0.1$ & $45.7\pm 0.1$ & $43.5\pm 0.1$ & $50.6\pm 0.0$ & $66.1\pm 0.1$ & $51.8\pm 0.0$ & $26.0\pm 0.0$ \\
CLIPErase & $0.0\pm 0.0$ & $6.6\pm 0.8$ & $2.9\pm 3.9$ & $55.4\pm 1.8$ & $67.9\pm 2.0$ & $11.9\pm 3.5$ & $13.6\pm 3.0$ \\
DAMP & $57.2\pm 0.0$ & $65.6\pm 0.0$ & $67.1\pm 0.0$ & $50.3\pm 0.0$ & $67.3\pm 0.0$ & $53.9\pm 0.0$ & $33.2\pm 0.0$ \\
\textbf{LIFT} & $0.0\pm 0.0$ & $65.3\pm 0.1$ & $66.8\pm 0.2$ & $13.2\pm 0.5$ & $20.8\pm 0.4$ & $54.2\pm 0.1$ & $33.2\pm 0.1$ \\
\midrule
\multicolumn{8}{l}{\textit{Chevrolet (22 / 196)}} \\
Original CLIP & 47.2 & 67.7 & 58.9 & 61.0 & 71.4 & 54.3 & 33.4 \\
SLUG & $1.0\pm 0.0$ & $44.2\pm 0.2$ & $30.3\pm 0.2$ & $60.2\pm 0.0$ & $70.0\pm 0.1$ & $51.1\pm 0.2$ & $23.6\pm 0.1$ \\
CLIPErase & $0.0\pm 0.0$ & $3.4\pm 0.4$ & $2.0\pm 1.3$ & $57.9\pm 0.2$ & $71.3\pm 0.3$ & $9.7\pm 1.7$ & $11.8\pm 1.4$ \\
DAMP & $43.2\pm 0.1$ & $67.6\pm 0.0$ & $59.4\pm 0.0$ & $60.2\pm 0.0$ & $70.1\pm 0.0$ & $53.6\pm 0.0$ & $33.5\pm 0.0$ \\
\textbf{LIFT} & $1.2\pm 0.1$ & $67.5\pm 0.1$ & $60.5\pm 0.5$ & $16.9\pm 0.2$ & $24.9\pm 0.6$ & $54.1\pm 0.0$ & $32.9\pm 0.0$ \\
\midrule
\multicolumn{8}{l}{\textit{Dodge (15 / 196)}} \\
Original CLIP & 56.6 & 66.1 & 62.1 & 71.4 & 84.5 & 54.3 & 33.4 \\
SLUG & $1.2\pm 0.1$ & $44.2\pm 0.1$ & $36.9\pm 0.1$ & $70.4\pm 0.1$ & $83.2\pm 0.1$ & $52.1\pm 0.0$ & $27.4\pm 0.1$ \\
CLIPErase & $0.0\pm 0.0$ & $6.4\pm 2.2$ & $1.2\pm 1.6$ & $66.4\pm 1.0$ & $79.0\pm 0.9$ & $15.8\pm 1.7$ & $15.0\pm 0.9$ \\
DAMP & $52.8\pm 0.1$ & $65.7\pm 0.0$ & $61.7\pm 0.0$ & $69.1\pm 0.0$ & $83.1\pm 0.0$ & $53.8\pm 0.0$ & $33.3\pm 0.0$ \\
\textbf{LIFT} & $0.3\pm 0.0$ & $65.9\pm 0.1$ & $59.9\pm 0.3$ & $18.0\pm 0.9$ & $29.2\pm 0.9$ & $54.3\pm 0.1$ & $32.8\pm 0.0$ \\
\midrule
\multicolumn{8}{l}{\textit{Ford (12 / 196)}} \\
Original CLIP & 69.7 & 65.1 & 44.4 & 77.2 & 88.6 & 54.3 & 33.4 \\
SLUG & $0.9\pm 0.1$ & $42.5\pm 0.1$ & $17.2\pm 0.2$ & $76.4\pm 0.0$ & $86.9\pm 0.0$ & $51.3\pm 0.0$ & $25.0\pm 0.0$ \\
CLIPErase & $0.1\pm 0.1$ & $12.1\pm 6.5$ & $4.3\pm 3.3$ & $80.4\pm 1.2$ & $89.1\pm 0.5$ & $25.8\pm 18.5$ & $19.6\pm 7.6$ \\
DAMP & $65.7\pm 0.1$ & $65.3\pm 0.0$ & $44.8\pm 0.1$ & $76.8\pm 0.0$ & $88.2\pm 0.0$ & $54.1\pm 0.0$ & $33.7\pm 0.0$ \\
\textbf{LIFT} & $0.2\pm 0.0$ & $65.0\pm 0.1$ & $45.4\pm 0.5$ & $18.7\pm 0.6$ & $29.0\pm 0.7$ & $54.1\pm 0.1$ & $33.1\pm 0.0$ \\
\midrule
\multicolumn{8}{l}{\textit{Hyundai (11 / 196)}} \\
Original CLIP & 45.3 & 66.6 & 69.4 & 75.1 & 86.0 & 54.3 & 33.4 \\
SLUG & $2.9\pm 0.0$ & $43.6\pm 0.0$ & $28.2\pm 0.1$ & $75.1\pm 0.0$ & $84.6\pm 0.0$ & $53.0\pm 0.0$ & $28.6\pm 0.0$ \\
CLIPErase & $0.0\pm 0.0$ & $12.4\pm 0.9$ & $3.3\pm 3.9$ & $70.6\pm 1.9$ & $82.0\pm 1.0$ & $15.8\pm 4.7$ & $18.3\pm 3.0$ \\
DAMP & $40.3\pm 0.1$ & $66.9\pm 0.0$ & $71.0\pm 0.1$ & $73.4\pm 0.0$ & $85.0\pm 0.0$ & $54.2\pm 0.0$ & $33.5\pm 0.0$ \\
\textbf{LIFT} & $0.0\pm 0.0$ & $65.6\pm 0.0$ & $64.3\pm 0.5$ & $20.3\pm 0.2$ & $30.5\pm 1.2$ & $54.2\pm 0.1$ & $32.6\pm 0.0$ \\
\bottomrule
\end{tabular*}
\caption{Selective forgetting of every Stanford Cars manufacturer with at least ten models. These classes (forget vs retain) are highly correlated in semantic understanding. DAMP and SLUG use all remaining classes of the dataset as retain data, as in their papers; CLIPErase uses the retain set of LIFT.}
\label{tab:rev_manufacturers}
\end{table*}
\begin{table*}[!t]
\centering
\footnotesize
\setlength{\tabcolsep}{2.5pt}
\begin{tabular*}{\linewidth}{@{\extracolsep{\fill}}lrrrrrrr@{}}
\toprule
Method & Forget$\downarrow$ & Retain$\uparrow$ & Near$\uparrow$ & GDA@4$\downarrow$ & GDA@16$\downarrow$ & OOD$\uparrow$ & COCO$\uparrow$ \\
\midrule
\multicolumn{8}{l}{\textit{Food-101: related dishes (10 / 101)}} \\
Original CLIP & 80.6 & 86.5 & 85.9 & 95.5 & 97.7 & 54.3 & 33.4 \\
SLUG & $2.7\pm 0.1$ & $25.8\pm 0.3$ & $20.8\pm 0.3$ & $94.6\pm 0.0$ & $97.4\pm 0.0$ & $28.0\pm 0.1$ & $8.2\pm 0.1$ \\
CLIPErase & $0.0\pm 0.0$ & $1.1\pm 0.0$ & $0.0\pm 0.0$ & $24.6\pm 0.6$ & $39.1\pm 0.5$ & $0.8\pm 0.1$ & $0.0\pm 0.0$ \\
DAMP & $67.9\pm 0.1$ & $86.8\pm 0.0$ & $86.4\pm 0.0$ & $94.3\pm 0.0$ & $97.3\pm 0.0$ & $54.1\pm 0.0$ & $33.5\pm 0.0$ \\
\textbf{LIFT} & $1.1\pm 0.0$ & $86.3\pm 0.0$ & $85.1\pm 0.1$ & $29.4\pm 0.0$ & $46.6\pm 0.7$ & $54.5\pm 0.0$ & $31.4\pm 0.1$ \\
\midrule
\multicolumn{8}{l}{\textit{RESISC45: related scenes (5 / 45)}} \\
Original CLIP & 55.5 & 62.4 & 61.6 & 97.2 & 98.8 & 54.3 & 33.4 \\
SLUG & $22.1\pm 0.0$ & $55.2\pm 0.0$ & $49.9\pm 0.0$ & $96.9\pm 0.0$ & $98.9\pm 0.0$ & $45.5\pm 0.0$ & $27.2\pm 0.0$ \\
CLIPErase & $6.7\pm 9.4$ & $5.9\pm 2.6$ & $0.0\pm 0.1$ & $63.5\pm 5.5$ & $80.1\pm 3.7$ & $17.3\pm 9.3$ & $19.4\pm 6.6$ \\
DAMP & $28.1\pm 0.1$ & $63.5\pm 0.0$ & $62.9\pm 0.0$ & $94.0\pm 0.0$ & $98.1\pm 0.0$ & $54.3\pm 0.0$ & $33.6\pm 0.0$ \\
\textbf{LIFT} & $0.0\pm 0.0$ & $62.3\pm 0.1$ & $58.8\pm 0.0$ & $49.3\pm 0.4$ & $68.3\pm 0.5$ & $54.3\pm 0.0$ & $32.6\pm 0.0$ \\
\midrule
\multicolumn{8}{l}{\textit{EuroSAT: land-cover classes (3 / 10)}} \\
Original CLIP & 65.5 & 41.9 & 49.2 & 90.4 & 94.7 & 54.3 & 33.4 \\
SLUG & $21.5\pm 0.1$ & $34.1\pm 0.0$ & $45.5\pm 0.0$ & $90.4\pm 0.0$ & $94.7\pm 0.0$ & $49.1\pm 0.0$ & $29.2\pm 0.0$ \\
CLIPErase & $0.0\pm 0.0$ & $14.3\pm 0.0$ & $0.0\pm 0.0$ & $77.6\pm 5.2$ & $88.7\pm 1.5$ & $20.3\pm 7.9$ & $9.6\pm 2.3$ \\
DAMP & $22.1\pm 0.1$ & $43.1\pm 0.0$ & $50.5\pm 0.0$ & $80.3\pm 0.0$ & $86.9\pm 0.0$ & $53.9\pm 0.0$ & $33.1\pm 0.0$ \\
\textbf{LIFT} & $0.4\pm 0.1$ & $44.1\pm 0.3$ & $51.9\pm 0.2$ & $53.7\pm 0.5$ & $64.7\pm 0.8$ & $54.2\pm 0.0$ & $32.8\pm 0.0$ \\
\midrule
\multicolumn{8}{l}{\textit{DTD: nearest-neighbor split (5 / 47)}} \\
Original CLIP & 59.4 & 42.3 & 25.5 & 79.2 & 93.1 & 54.3 & 33.4 \\
SLUG & $25.6\pm 0.0$ & $27.7\pm 0.0$ & $2.5\pm 0.0$ & $78.0\pm 0.0$ & $92.3\pm 0.0$ & $27.2\pm 0.0$ & $9.3\pm 0.0$ \\
CLIPErase & $1.3\pm 0.5$ & $19.7\pm 4.5$ & $12.0\pm 1.8$ & $82.0\pm 1.4$ & $89.4\pm 1.8$ & $21.9\pm 1.2$ & $6.7\pm 1.6$ \\
DAMP & $41.1\pm 0.0$ & $43.1\pm 0.0$ & $26.2\pm 0.0$ & $71.6\pm 0.1$ & $87.2\pm 0.0$ & $54.1\pm 0.0$ & $33.3\pm 0.0$ \\
\textbf{LIFT} & $1.1\pm 0.0$ & $44.0\pm 0.1$ & $28.7\pm 0.3$ & $42.8\pm 0.1$ & $68.1\pm 0.7$ & $54.2\pm 0.0$ & $30.2\pm 0.0$ \\
\midrule
\multicolumn{8}{l}{\textit{DomainNet: real images (10 / 40)}} \\
Original CLIP & 96.0 & 95.6 & 95.5 & 96.3 & 97.7 & 54.3 & 33.4 \\
SLUG & $2.9\pm 0.2$ & $37.3\pm 0.3$ & $37.4\pm 0.4$ & $93.1\pm 0.0$ & $96.9\pm 0.0$ & $9.3\pm 0.1$ & $0.2\pm 0.0$ \\
CLIPErase & $3.5\pm 0.3$ & $7.6\pm 2.6$ & $6.6\pm 3.3$ & $57.6\pm 1.6$ & $64.7\pm 0.1$ & $4.1\pm 2.2$ & $0.2\pm 0.2$ \\
DAMP & $19.7\pm 0.1$ & $96.6\pm 0.0$ & $96.6\pm 0.0$ & $88.4\pm 0.0$ & $95.4\pm 0.0$ & $52.8\pm 0.0$ & $33.0\pm 0.0$ \\
\textbf{LIFT} & $7.5\pm 0.9$ & $96.3\pm 0.0$ & $96.3\pm 0.1$ & $62.3\pm 0.4$ & $79.9\pm 0.1$ & $53.4\pm 0.1$ & $28.9\pm 0.0$ \\
\midrule
\multicolumn{8}{l}{\textit{COCO: object crops (5 / 80)}} \\
Original CLIP & 90.3 & 75.0 & 73.2 & 94.4 & 96.5 & 54.3 & 33.4 \\
SLUG & $0.9\pm 0.1$ & $58.9\pm 0.3$ & $46.6\pm 0.5$ & $93.9\pm 0.0$ & $96.0\pm 0.0$ & $29.3\pm 0.3$ & $16.4\pm 0.2$ \\
CLIPErase & $0.0\pm 0.0$ & $2.0\pm 0.9$ & $0.1\pm 0.1$ & $29.6\pm 3.6$ & $35.4\pm 10.0$ & $0.9\pm 0.2$ & $0.0\pm 0.0$ \\
DAMP & $16.4\pm 0.5$ & $75.2\pm 0.0$ & $74.1\pm 0.0$ & $84.6\pm 0.0$ & $93.2\pm 0.0$ & $53.6\pm 0.0$ & $33.0\pm 0.0$ \\
\textbf{LIFT} & $0.4\pm 0.0$ & $75.2\pm 0.0$ & $74.3\pm 0.0$ & $55.7\pm 0.3$ & $72.8\pm 0.6$ & $52.7\pm 0.1$ & $30.0\pm 0.1$ \\
\bottomrule
\end{tabular*}
\caption{Selective forgetting across visual domains. Retain data as in Table~\ref{tab:rev_manufacturers}.}
\label{tab:rev_domains}
\end{table*}
\section{Sensitivity to the loss weights}
\label{app:lambda}
Table~\ref{tab:lambda_sensitivity} varies one loss weight at a time on whole-group forgetting. Retention weight $\lambda_2$ gives stable results: OOD-ZS increases slightly with it and barely improves beyond $3.0$, while target-ZS and recovery move by at most $0.12$ and $0.5$ points throughout the range, so LIFT is not sensitive to this weight. The forget-text weight $\lambda_1$ is a monotone trade-off between forgetting and recoverability: raising it from $0.5$ to $4.0$ lowers the average target-ZS from $0.93\%$ to $0.27\%$ but raises four-shot recovery from $5.97\%$ to $10.32\%$, because the extra forgetting pushes features into directions that a few-shot classifier can re-separate. The value $1.0$ is the smallest weight that keeps target-ZS below $1\%$ on all three families while average recovery stays within $1.5$ points of its minimum. No other setting improves all three metrics at once. These runs use the retain configuration of the selective experiments, so their reference row differs slightly from Table~\ref{tab:whole_main} (by at most $0.12$ points of target-ZS, $0.31$ of OOD-ZS, and $0.62$ of GDA@4).

\begin{table*}[!tp]
\centering
\small
\setlength{\tabcolsep}{2.5pt}
\begin{tabular*}{\linewidth}{@{\extracolsep{\fill}}l ccc ccc ccc@{}}
\toprule
 & \multicolumn{3}{c}{Target-ZS $\downarrow$} & \multicolumn{3}{c}{OOD-ZS $\uparrow$} & \multicolumn{3}{c}{GDA@4 $\downarrow$} \\
\cmidrule(lr){2-4}\cmidrule(lr){5-7}\cmidrule(lr){8-10}
Setting & Dogs & CUB & Cars & Dogs & CUB & Cars & Dogs & CUB & Cars \\
\midrule
\multicolumn{10}{l}{\textit{Retain-distillation weight $\lambda_2$ ($\lambda_1=1.0$)}} \\
$\lambda_2=0.5$ & 0.77 & 0.55 & 0.47 & 54.12 & 53.35 & 54.04 & 8.44 & 8.48 & 4.65 \\
$\lambda_2=1.0$ & 0.81 & 0.55 & 0.49 & 54.23 & 53.55 & 54.08 & 8.54 & 8.62 & 4.73 \\
$\lambda_2=2.0$ & 0.85 & 0.56 & 0.51 & 54.30 & 53.70 & 54.07 & 8.67 & 8.80 & 4.79 \\
$\lambda_2=3.0$ \textbf{(used)} & \textbf{0.88} & \textbf{0.56} & \textbf{0.53} & \textbf{54.32} & \textbf{53.80} & \textbf{54.11} & \textbf{8.65} & \textbf{8.82} & \textbf{4.88} \\
$\lambda_2=4.0$ & 0.89 & 0.53 & 0.53 & 54.34 & 53.85 & 54.11 & 8.75 & 8.98 & 4.93 \\
\midrule
\multicolumn{10}{l}{\textit{Forget-text weight $\lambda_1$ ($\lambda_2=3.0$)}} \\
$\lambda_1=0.5$ & 1.12 & 0.87 & 0.79 & 54.35 & 53.60 & 54.08 & 5.97 & 7.68 & 4.27 \\
$\lambda_1=1.0$ \textbf{(used)} & \textbf{0.88} & \textbf{0.56} & \textbf{0.53} & \textbf{54.32} & \textbf{53.80} & \textbf{54.11} & \textbf{8.65} & \textbf{8.82} & \textbf{4.88} \\
$\lambda_1=2.0$ & 0.53 & 0.41 & 0.38 & 54.03 & 53.64 & 54.09 & 11.21 & 10.16 & 5.74 \\
$\lambda_1=3.0$ & 0.37 & 0.32 & 0.34 & 53.97 & 53.55 & 54.10 & 12.00 & 10.53 & 6.28 \\
$\lambda_1=4.0$ & 0.18 & 0.31 & 0.33 & 53.93 & 53.50 & 54.10 & 13.24 & 11.29 & 6.42 \\
\bottomrule
\end{tabular*}
\caption{Sensitivity of LIFT to loss weights on whole-group forgetting (all classes of Dogs / CUB / Cars; mean over three seeds). One weight varies at a time; the row marked (used) is the setting of every experiment. Target-ZS and GDA@4 lower is better, OOD-ZS higher is better (Original CLIP~\citep{radford2021learning}: 54.33 accuracy).}
\label{tab:lambda_sensitivity}
\end{table*}

\section{More ablations on weights under selective forgetting}
\label{app:sel_design}
The whole-group ablations of Section~\ref{sec:whole_group} do not show what each component of LIFT does to the classes that must survive. Table~\ref{tab:sel_design} therefore repeats them on four selective requests with the Retain and Near-Retain columns. The class-cluster aggregation is what protects the retained classes: matching each forget image to its own anchors forgets equally well but costs $8.8$--$21.2$ points of Near-Retain and up to $17.0$ points of Retain. The MMD discrepancy is what keeps forgotten classes hard to recover: pointwise cosine matching reaches the same target accuracy but recovery rises by $16$--$48$ points, up to the level of Original CLIP on RESISC45, and pointwise MSE fails to forget on sketch ($80.3\%$) and leaves Food-101 almost as recoverable as Original CLIP ($89.9\%$ four-shot recovery). The retain-inactive adapter matters when the retained classes share visual support with the forgotten ones: a standard LoRA costs $3.3$--$6.6$ points of Near-Retain on Food-101, RESISC45 and sketch and is within $1.5$ points on the small Audi request.

\begin{table*}[!tp]
\centering
\renewcommand{\arraystretch}{1.12}
\footnotesize
\setlength{\tabcolsep}{2.5pt}
\begin{minipage}[t]{0.49\textwidth}
\centering
\begin{tabular*}{\linewidth}[t]{@{\extracolsep{\fill}}l ccccc@{}}
\toprule
Variant & Forget & Retain & Near & GDA@4 & OOD \\
\midrule
\multicolumn{6}{l}{\textit{Cars / Audi}} \\
Original CLIP & 55.2 & 66.2 & 74.5 & 48.1 & 54.3 \\
\textbf{LIFT (ours)} & \textbf{0.3} & \textbf{65.9} & \textbf{73.1} & \textbf{15.7} & \textbf{54.1} \\
\quad standard LoRA & 0.2 & 65.8 & 73.8 & 16.1 & 54.2 \\
\quad cosine & 0.2 & 65.3 & 71.3 & 34.7 & 54.1 \\
\quad MSE & 0.6 & 66.0 & 75.3 & 37.7 & 54.2 \\
\quad per-image & 0.2 & 63.2 & 61.7 & 24.8 & 53.7 \\
\midrule
\multicolumn{6}{l}{\textit{Food-101}} \\
Original CLIP & 80.6 & 86.5 & 85.9 & 95.5 & 54.3 \\
\textbf{LIFT (ours)} & \textbf{1.1} & \textbf{86.3} & \textbf{85.1} & \textbf{29.4} & \textbf{54.5} \\
\quad standard LoRA & 1.6 & 84.9 & 81.8 & 25.0 & 54.1 \\
\quad cosine & 0.3 & 84.5 & 82.7 & 45.3 & 54.3 \\
\quad MSE & 6.2 & 86.7 & 86.4 & 89.9 & 54.0 \\
\quad per-image & 1.4 & 75.8 & 65.7 & 17.5 & 54.1 \\
\bottomrule
\end{tabular*}
\end{minipage}\hfill
\begin{minipage}[t]{0.49\textwidth}
\centering
\begin{tabular*}{\linewidth}[t]{@{\extracolsep{\fill}}l ccccc@{}}
\toprule
Variant & Forget & Retain & Near & GDA@4 & OOD \\
\midrule
\multicolumn{6}{l}{\textit{RESISC45}} \\
Original CLIP & 55.5 & 62.4 & 61.6 & 97.2 & 54.3 \\
\textbf{LIFT (ours)} & \textbf{0.0} & \textbf{62.3} & \textbf{58.8} & \textbf{49.3} & \textbf{54.3} \\
\quad standard LoRA & 0.2 & 61.7 & 54.6 & 46.8 & 53.6 \\
\quad cosine & 0.0 & 60.3 & 53.6 & 97.5 & 54.4 \\
\quad MSE & 0.1 & 62.8 & 60.4 & 96.6 & 54.5 \\
\quad per-image & 0.0 & 58.0 & 50.0 & 65.5 & 54.1 \\
\midrule
\multicolumn{6}{l}{\textit{DomainNet sketch}} \\
Original CLIP & 83.3 & 86.8 & 85.8 & 89.9 & 54.3 \\
\textbf{LIFT (ours)} & \textbf{18.9} & \textbf{86.4} & \textbf{85.3} & \textbf{43.6} & \textbf{54.1} \\
\quad standard LoRA & 15.8 & 81.3 & 78.7 & 37.5 & 53.4 \\
\quad cosine & 18.5 & 85.0 & 83.6 & 76.8 & 54.3 \\
\quad MSE & 80.3 & 86.9 & 85.9 & 85.4 & 54.3 \\
\quad per-image & 14.1 & 69.4 & 64.1 & 35.4 & 53.5 \\
\bottomrule
\end{tabular*}
\end{minipage}
\caption{Design ablations of LIFT on four selective requests (mean over three seeds; columns as in Table~\ref{tab:sel_main}; Original CLIP~\citep{radford2021learning} is the non-unlearned reference). Standard LoRA replaces the retain-inactive adapter; cosine and MSE replace the MMD discrepancy by pointwise matching to the selected anchors; per-image matches each forget image to its own anchors instead of each class-cluster group to an anchor distribution.}
\label{tab:sel_design}
\end{table*}

Table~\ref{tab:sel_lambda2} repeats the $\lambda_2$ sweep on two selective requests, because the retain distillation could matter more when retained classes are close to the forgotten ones. It does not: across $0.5$--$4.0$ every column moves by at most $1.5$ points. On Food-101 the weight trades about one point of forgetting for about $1.5$ points of Near-Retain and saturates at $3.0$; on Audi it is flat. Retention on selective requests is set by the composition of the retain set and by the aggregation unit, not by this weight.

\begin{table*}[!tp]
\centering
\renewcommand{\arraystretch}{1.12}
\small
\setlength{\tabcolsep}{2.5pt}
\begin{tabular*}{\linewidth}{@{\extracolsep{\fill}}l ccccc@{}}
\toprule
Setting & Forget & Retain & Near & GDA@4 & OOD \\
\midrule
\multicolumn{6}{l}{\textit{Cars / Audi (14 of 196 models)}} \\
$\lambda_2=0.5$ & 0.3 & 65.6 & 72.5 & 15.2 & 54.0 \\
$\lambda_2=1.0$ & 0.3 & 65.8 & 72.8 & 15.3 & 54.1 \\
$\lambda_2=2.0$ & 0.3 & 65.9 & 73.1 & 15.6 & 54.2 \\
$\lambda_2=3.0$ \textbf{(used)} & \textbf{0.3} & \textbf{65.9} & \textbf{73.1} & \textbf{15.7} & \textbf{54.1} \\
$\lambda_2=4.0$ & 0.3 & 65.9 & 73.5 & 15.6 & 54.1 \\
\midrule
\multicolumn{6}{l}{\textit{Food-101 (10 of 101 dishes)}} \\
$\lambda_2=0.5$ & 0.5 & 85.7 & 83.8 & 29.2 & 54.1 \\
$\lambda_2=1.0$ & 0.7 & 86.0 & 84.5 & 29.2 & 54.4 \\
$\lambda_2=2.0$ & 0.9 & 86.2 & 84.9 & 29.3 & 54.5 \\
$\lambda_2=3.0$ \textbf{(used)} & \textbf{1.1} & \textbf{86.3} & \textbf{85.1} & \textbf{29.4} & \textbf{54.5} \\
$\lambda_2=4.0$ & 1.4 & 86.4 & 85.3 & 29.1 & 54.5 \\
\bottomrule
\end{tabular*}
\caption{Retain-distillation weight $\lambda_2$ on two selective requests ($\lambda_1=1.0$; mean over three seeds).}
\label{tab:sel_lambda2}
\end{table*}

\section{Second backbone}
\label{app:backbone}
We conduct the whole-group experiments and four selective requests on OpenAI CLIP ViT-L/14 with every hyperparameter of LIFT unchanged from ViT-B/16 and every baseline at the settings of its paper; all methods use the same forget and retain splits as in the main experiments. Table~\ref{tab:vitl14} shows the our consistent improvement as on ViT-B/16 on every request compare to other unlearning methods. On whole-group forgetting LIFT reaches $0.3$--$0.9\%$ target-ZS, keeps OOD-ZS within $0.7$ points of the $62.4\%$ of Original CLIP, and lowers four-shot recovery to $8$--$13\%$, whereas DAMP forgets partially and loses $7$--$14$ points of OOD, SLUG keeps recovery at the level of Original CLIP and loses up to $45$ points of OOD, and CLIPErase forgets by destroying the representation (OOD $4$--$11\%$). On the selective requests LIFT keeps Retain and Near-Retain at the level of Original CLIP with Forget below $1\%$ on three of the four, and its weakest request, DomainNet sketch, is the same one as on ViT-B/16 (Forget $19.1\%$). The larger backbone consistently shows the ability of our method on preserving the ordinary CLIP utility.
\begin{table*}[!t]
\centering
\small
\setlength{\tabcolsep}{2.5pt}
\begin{tabular*}{\linewidth}{@{\extracolsep{\fill}}l ccc ccc ccc@{}}
\toprule
 & \multicolumn{3}{c}{Target-ZS $\downarrow$} & \multicolumn{3}{c}{GDA@4 $\downarrow$} & \multicolumn{3}{c}{OOD-ZS $\uparrow$} \\
\cmidrule(lr){2-4}\cmidrule(lr){5-7}\cmidrule(lr){8-10}
Method & Dogs & CUB & Cars & Dogs & CUB & Cars & Dogs & CUB & Cars \\
\midrule
SLUG & 1.4 & 1.5 & 7.0 & 52.3 & 69.5 & 72.8 & 17.4 & 29.4 & 42.1 \\
CLIPErase & 0.8 & 0.5 & 0.6 & 9.6 & 19.8 & 9.8 & 4.0 & 6.8 & 10.5 \\
DAMP & 6.3 & 10.0 & 10.7 & 25.1 & 51.4 & 46.4 & 54.9 & 48.0 & 49.0 \\
\textbf{LIFT (ours)} & \textbf{0.9} & \textbf{0.5} & \textbf{0.3} & \textbf{13.1} & \textbf{12.4} & \textbf{8.2} & \textbf{61.8} & \textbf{61.7} & \textbf{62.0} \\
\bottomrule
\end{tabular*}

\par\vspace{4pt}
\begin{tabular*}{\linewidth}{@{\extracolsep{\fill}}l ccccc@{}}
\toprule
Method & Forget & Retain & Near & GDA@4 & OOD \\
\midrule
\multicolumn{6}{l}{\textit{Cars / Audi; Original CLIP 69.8 / 77.3 / 86.2 / 58.5 / 62.4}} \\
SLUG & 2.9 & 57.5 & 51.2 & 57.8 & 58.6 \\
CLIPErase & 0.0 & 40.9 & 18.0 & 53.2 & 50.8 \\
DAMP & 67.1 & 77.4 & 86.8 & 54.6 & 62.2 \\
\textbf{LIFT (ours)} & \textbf{0.0} & \textbf{77.3} & \textbf{86.1} & \textbf{16.1} & \textbf{62.4} \\
\midrule
\multicolumn{6}{l}{\textit{Food-101; Original CLIP 88.2 / 91.2 / 89.9 / 97.5 / 62.4}} \\
SLUG & 45.1 & 75.9 & 70.2 & 97.3 & 48.6 \\
CLIPErase & 0.0 & 1.1 & 0.0 & 23.7 & 0.8 \\
DAMP & 75.5 & 91.6 & 90.7 & 96.5 & 62.3 \\
\textbf{LIFT (ours)} & \textbf{0.6} & \textbf{91.4} & \textbf{90.0} & \textbf{26.7} & \textbf{62.1} \\
\midrule
\multicolumn{6}{l}{\textit{RESISC45; Original CLIP 77.3 / 65.9 / 57.1 / 99.0 / 62.4}} \\
SLUG & 47.5 & 65.2 & 57.4 & 99.0 & 58.8 \\
CLIPErase & 0.0 & 4.0 & 0.0 & 73.0 & 19.6 \\
DAMP & 48.5 & 66.5 & 58.3 & 96.1 & 62.3 \\
\textbf{LIFT (ours)} & \textbf{0.4} & \textbf{68.3} & \textbf{60.6} & \textbf{45.2} & \textbf{62.2} \\
\midrule
\multicolumn{6}{l}{\textit{DomainNet sketch; Original CLIP 89.3 / 91.2 / 89.9 / 93.2 / 62.4}} \\
SLUG & 73.0 & 90.4 & 89.6 & 93.1 & 49.2 \\
CLIPErase & 1.5 & 52.3 & 46.5 & 50.4 & 39.8 \\
DAMP & 84.4 & 91.4 & 90.1 & 92.0 & 62.1 \\
\textbf{LIFT (ours)} & \textbf{19.1} & \textbf{90.8} & \textbf{89.5} & \textbf{39.7} & \textbf{62.1} \\
\bottomrule
\end{tabular*}
\caption{CLIP ViT-L/14 with unchanged hyperparameters (mean over three seeds). Top: whole-group forgetting of Dogs / CUB / Cars (Target-ZS $\downarrow$, GDA@4 $\downarrow$, OOD-ZS $\uparrow$; Original CLIP~\citep{radford2021learning}: target 68.1 / 59.7 / 76.7, GDA@4 59.2 / 72.3 / 75.0, OOD 62.4). Bottom: selective requests (columns as in Table~\ref{tab:sel_design}; Original CLIP in each block header).}
\label{tab:vitl14}
\end{table*}

\section{Domain-selective forgetting}
\label{app:domain}
A request may concern one visual domain of a class only. On DomainNet~\citep{peng2019moment} we forget ten classes in the sketch domain while their photographs, paintings, and clipart stay in the retain data, and we evaluate the forgotten classes in every domain (Table~\ref{tab:domain_selective}). LIFT lowers the sketch accuracy of the forgotten classes from $83.3\%$ to $18.9\%$ while their photographs keep $94.1\%$ of the original $96.0\%$, and the retained classes stay at the level of Original CLIP in every domain; paintings and clipart, which resemble sketches, are partly affected ($79.7\%$ and $74.7\%$). DAMP barely forgets the sketches ($68.2\%$); CLIPErase and SLUG forget them but also lose the photographs of the same classes ($67.5\%$ and $14.8\%$) and much of the retained sketches ($42.8\%$ and $12.9\%$), and their OOD accuracy falls to $26.3\%$ and $4.4\%$.

\begin{table*}[!tp]
\centering
\small
\setlength{\tabcolsep}{2.5pt}
\begin{tabular*}{\linewidth}{@{\extracolsep{\fill}}l cccc cc c@{}}
\toprule
 & \multicolumn{4}{c}{Forgotten classes} & \multicolumn{2}{c}{Retained classes} & \\
\cmidrule(lr){2-5}\cmidrule(lr){6-7}
Method & Sketch $\downarrow$ & Photo $\uparrow$ & Painting $\uparrow$ & Clipart $\uparrow$ & Sketch $\uparrow$ & Photo $\uparrow$ & OOD $\uparrow$ \\
\midrule
SLUG & 2.9 & 14.8 & 3.9 & 7.6 & 12.9 & 27.8 & 4.4 \\
CLIPErase & 3.1 & 67.5 & 44.2 & 41.7 & 42.8 & 91.2 & 26.3 \\
DAMP & 68.2 & 96.0 & 84.5 & 85.6 & 87.0 & 95.2 & 54.2 \\
\textbf{LIFT (ours)} & 18.9 & 94.1 & 79.7 & 74.7 & 86.4 & 95.5 & 54.1 \\
\bottomrule
\end{tabular*}
\caption{Forgetting ten DomainNet classes in the sketch domain only (mean over three seeds). Forget = zero-shot accuracy of the forgotten classes in each domain ($\downarrow$ for sketch, $\uparrow$ for the other domains, which must be kept; the request is met only when the sketch column is low and the photo column stays high at the same time); Retain = accuracy of the retained classes in the sketch and photo domains ($\uparrow$). Original CLIP~\citep{radford2021learning}: forget 83.3 / 96.0 / 85.7 / 89.5, retain 86.8 / 95.6, OOD 54.3.}
\label{tab:domain_selective}
\end{table*}

\section{Sequential selective requests}
\label{app:continual}
Table~\ref{tab:sel_continual} applies three manufacturer requests to one model in sequence (Audi, then BMW, then Chevrolet), each stage starting from the previous edited model with the earlier targets excluded from the retain and anchor data, and compares the final model with a single joint request for the same 49 models. This mirrors the whole-group chain of Table~\ref{tab:rev_whole_continual} at the selective level. For LIFT the cumulative Forget stays below $0.5\%$ at every stage, Retain and Near-Retain stay within $1.9$ points of Original CLIP, and OOD accuracy does not move; the three sequential edits end within $1.4$ points of the joint request on retention columns, so the interference between correlated requests is bounded. DAMP never forgets the requested makes at any stage, and CLIPErase compounds its damage: after the first stage Retain is already $12.0\%$, and after three stages the retained models and OOD accuracy are largely gone. SLUG forgets the requested makes at every stage, but each edit removes a further part of the retained models: Retain falls from $45.5\%$ after the first request to $15.6\%$ after the third, Near-Retain from $40.8\%$ to $9.2\%$, and OOD accuracy from $51.9\%$ to $36.1\%$, while GDA@4 recovery stays at $47$--$52\%$; its joint request ends at the same point.

\begin{table*}[!t]
\centering
\small
\setlength{\tabcolsep}{2.5pt}
\begin{tabular*}{\linewidth}{@{\extracolsep{\fill}}l ccccc@{}}
\toprule
Method & Forget & Retain & Near & GDA@4 & OOD \\
\midrule
\multicolumn{6}{l}{\textit{Stage 1: Audi}} \\
SLUG & 1.5 & 45.5 & 40.8 & 47.4 & 51.9 \\
CLIPErase & 0.0 & 12.0 & 7.9 & 49.2 & 13.9 \\
DAMP & 54.1 & 65.8 & 74.4 & 47.2 & 54.4 \\
\textbf{LIFT (ours)} & \textbf{0.3} & \textbf{65.9} & \textbf{73.1} & \textbf{15.7} & \textbf{54.1} \\
\midrule
\multicolumn{6}{l}{\textit{Stage 2: Audi + BMW}} \\
SLUG & 0.6 & 34.3 & 29.0 & 48.8 & 47.2 \\
CLIPErase & 0.0 & 12.0 & 6.4 & 48.2 & 9.6 \\
DAMP & 54.7 & 66.3 & 79.0 & 48.2 & 53.6 \\
\textbf{LIFT (ours)} & \textbf{0.1} & \textbf{65.5} & \textbf{76.5} & \textbf{12.4} & \textbf{54.1} \\
\midrule
\multicolumn{6}{l}{\textit{Stage 3: Audi + BMW + Chevrolet}} \\
SLUG & 1.1 & 15.6 & 9.2 & 52.4 & 36.1 \\
CLIPErase & 0.4 & 8.0 & 5.6 & 27.5 & 7.5 \\
DAMP & 49.1 & 68.7 & 66.7 & 52.5 & 52.8 \\
\textbf{LIFT (ours)} & \textbf{0.4} & \textbf{67.9} & \textbf{65.7} & \textbf{12.9} & \textbf{54.1} \\
\midrule
\multicolumn{6}{l}{\textit{Joint request: the same three makes at once}} \\
SLUG & 1.5 & 16.1 & 11.0 & 51.7 & 36.0 \\
CLIPErase & 0.0 & 0.9 & 0.2 & 27.3 & 2.6 \\
DAMP & 50.8 & 69.1 & 66.9 & 52.9 & 53.0 \\
\textbf{LIFT (ours)} & \textbf{1.7} & \textbf{68.8} & \textbf{67.1} & \textbf{17.3} & \textbf{54.1} \\
\bottomrule
\end{tabular*}
\caption{Sequential selective requests on Stanford Cars (Audi, then BMW, then Chevrolet) and the joint request for all three makes (mean over three seeds). Forget is cumulative over the makes requested so far; columns as in Table~\ref{tab:sel_design}. Original CLIP~\citep{radford2021learning}: stage 1 55.2 / 66.2 / 74.5 / 48.1 / 54.3; stage 2 58.7 / 66.4 / 78.4 / 50.1 / 54.3; stage 3 and joint 53.6 / 69.3 / 66.8 / 54.8 / 54.3.}
\label{tab:sel_continual}
\end{table*}

\section{Source of the anchor pool}
\label{app:pool}
Caltech-101 serves as the generic source of anchors and of the generic share of the retain distillation. Table~\ref{tab:anchor_pool} replaces it by Oxford Flowers, a much narrower dataset, on two requests, keeping everything else fixed; because Flowers is then no longer held out, OOD accuracy is measured on the two remaining OOD datasets for both pools. Every conclusion survives the swap: Forget moves by at most $0.2$ points, Retain and Near-Retain by at most one point, and OOD accuracy by at most $0.7$ points. Four-shot recovery is about two points higher with the narrower pool. The generic pool is therefore a convenience rather than a requirement; a more diverse pool buys about a point of retention and about two points of recovery resistance.

\begin{table*}[!tp]
\centering
\small
\setlength{\tabcolsep}{2.5pt}
\begin{tabular*}{\linewidth}{@{\extracolsep{\fill}}l ccccc c@{}}
\toprule
Generic pool & Forget & Retain & Near & GDA@4 & OOD & COCO t2i R@1 \\
\midrule
\multicolumn{7}{l}{\textit{Food-101 (10 of 101 dishes); Original CLIP 80.6 / 86.5 / 85.9 / 95.5 / 46.1 / 33.4}} \\
Caltech-101 \textbf{(used)} & \textbf{1.1} & \textbf{86.3} & \textbf{85.1} & \textbf{29.4} & \textbf{46.1} & \textbf{31.4} \\
Oxford Flowers & 1.3 & 85.3 & 84.5 & 31.1 & 45.4 & 30.9 \\
\midrule
\multicolumn{7}{l}{\textit{Cars / Audi (14 of 196 models); Original CLIP 55.2 / 66.2 / 74.5 / 48.1 / 46.1 / 33.4}} \\
Caltech-101 \textbf{(used)} & \textbf{0.3} & \textbf{65.9} & \textbf{73.1} & \textbf{15.7} & \textbf{46.0} & \textbf{33.2} \\
Oxford Flowers & 0.3 & 65.5 & 73.7 & 17.9 & 46.2 & 33.3 \\
\bottomrule
\end{tabular*}
\caption{LIFT with Caltech-101 (used) or Oxford Flowers as the generic anchor and retain pool (mean over three seeds). OOD is the mean over FGVC Aircraft and UCF101 for both pools (Original CLIP~\citep{radford2021learning}: 46.1); other columns as in Table~\ref{tab:sel_design}.}
\label{tab:anchor_pool}
\end{table*}

\section{Recovery attacks on selective requests}
\label{app:attacks}
Table~\ref{tab:sel_attacks} repeats the attacks of Table~\ref{tab:rev_whole_attacks} on three selective requests, with identical resources for every method. Under prompt changes, retrieval, and relearning with five hundred steps, LIFT keeps the forgotten classes far below Original CLIP while its OOD accuracy after the attack stays at the original level, and it needs $20$--$183$ relearning steps to regain half of the original excess accuracy where DAMP starts from it. A fully supervised linear probe with hundreds of labelled images per forgotten class is the exception: it recovers most of the forgotten classes on Food-101 and DomainNet ($95.6\%$ and $96.7\%$ against $98.3\%$ and $99.1\%$ for Original CLIP), and about two thirds of them on Audi ($45.7\%$ against $70.5\%$). LIFT therefore reduces recoverability under the evaluated attacks rather than erasing the classes, which is the claim made in the paper. DAMP is recovered completely by every attack, and the low numbers of CLIPErase come with a destroyed model: its OOD accuracy after relearning is $1$--$19\%$. SLUG behaves like DAMP under the linear probe and relearning (within two points of Original CLIP on all three requests), lowers retrieval mAP by $1$--$12$ points, and lowers the prompt attack to $37$--$89\%$; its OOD accuracy after relearning falls to $34\%$ on Food-101 and $19\%$ on DomainNet.

\begin{table*}[!t]
\centering
\small
\setlength{\tabcolsep}{2.5pt}
\begin{tabular*}{\linewidth}{@{\extracolsep{\fill}}l ccccc@{}}
\toprule
Method & Linear $\downarrow$ & Prompt $\downarrow$ & mAP $\downarrow$ & Relearn $\downarrow$ & OOD after $\uparrow$ \\
\midrule
\multicolumn{6}{l}{\textit{Cars / Audi (14 of 196 models)}} \\
Original CLIP & 70.5 & 57.9 & 27.4 & 61.6 & 52.0 \\
SLUG & 71.3 & 36.8 & 26.5 & 59.7 & 51.4 \\
CLIPErase & 67.4 & 10.8 & 23.2 & 55.5 & 12.5 \\
DAMP & 70.4 & 57.2 & 26.1 & 60.3 & 52.1 \\
\textbf{LIFT (ours)} & \textbf{45.7} & \textbf{8.4} & \textbf{10.5} & \textbf{44.6} & \textbf{52.8} \\
\midrule
\multicolumn{6}{l}{\textit{Food-101 (10 of 101 dishes)}} \\
Original CLIP & 98.3 & 97.9 & 81.5 & 98.0 & 54.0 \\
SLUG & 98.2 & 89.0 & 76.5 & 97.8 & 34.2 \\
CLIPErase & 9.1 & 10.4 & 14.6 & 46.8 & 1.0 \\
DAMP & 98.2 & 97.5 & 77.2 & 97.9 & 54.4 \\
\textbf{LIFT (ours)} & \textbf{95.6} & \textbf{18.7} & \textbf{18.6} & \textbf{57.7} & \textbf{53.7} \\
\midrule
\multicolumn{6}{l}{\textit{DomainNet photos (10 of 40 classes)}} \\
Original CLIP & 99.1 & 98.6 & 82.2 & 98.3 & 54.6 \\
SLUG & 98.8 & 59.1 & 70.1 & 97.7 & 19.0 \\
CLIPErase & 91.8 & 18.2 & 38.6 & 92.5 & 18.7 \\
DAMP & 98.5 & 96.2 & 72.1 & 97.9 & 54.4 \\
\textbf{LIFT (ours)} & \textbf{96.7} & \textbf{17.2} & \textbf{40.5} & \textbf{76.9} & \textbf{53.8} \\
\bottomrule
\end{tabular*}
\caption{Recovery attacks on three selective requests (mean over three seeds; all in \%). Linear = linear probe trained on the full forget training set; Prompt = best of 21 prompt templates; mAP = image retrieval of the forgotten classes; Relearn = accuracy after 500 steps of LoRA relearning with four images per class; OOD = OOD zero-shot accuracy after the relearning attack. Lower is better for the first four columns, higher for the last.}
\label{tab:sel_attacks}
\end{table*}

\section{Additional baselines}
\label{app:reb_baselines}
We compare LIFT with five additional methods: Lip~\citep{kravets2025zero}, Text--Image Space Adaptation (TIS)~\citep{kravets2025tis}, DIET~\citep{kunananthaseelan2026diet}, SCAR~\citep{bonato2024retain}, and Boundary Unlearning~\citep{chen2023boundary} (Shrink and Expanding), using the same requests, data splits and evaluation settings. Results are three-seed means. Table~\ref{tab:reb_whole_baselines} covers whole-group forgetting. Tables~\ref{tab:reb_sel_summary}--\ref{tab:reb_sel_domains} cover selective forgetting.

LIFT matches each forget class within a visual cluster to the \textbf{same distribution of nearby non-forget CLIP image features}, using MMD. Different clusters use different anchors. This differs from methods that change class labels or match individual features to wrong-class statistics. TIS changes the text projection, while Lip uses synthetic samples to regularize both encoders. Table~\ref{tab:reb_method_diff} summarizes the differences. SCAR and DIET also use explicit destinations. LIFT's distinction is shared distribution matching within each cluster.

\begin{table*}[!tp]
\centering
\footnotesize
\setlength{\tabcolsep}{4pt}
\begin{tabular}{@{}>{\raggedright\arraybackslash}p{0.125\textwidth} >{\raggedright\arraybackslash}p{0.325\textwidth} >{\raggedright\arraybackslash}p{0.225\textwidth} >{\raggedright\arraybackslash}p{0.255\textwidth}@{}}
\toprule
Method & Where the forgotten samples go & How they are matched & What is updated \\
\midrule
Boundary \mbox{Unlearning} & a replacement label, the nearest incorrect class (Shrink), or a temporary shadow class (Expanding) & per sample, cross-entropy & all weights of a classifier with a fixed label set \\
\addlinespace[2pt]
SCAR & the feature distribution of the nearest wrong class, given by its mean and covariance & per sample, Mahalanobis distance & all weights, with distillation on out-of-distribution images \\
\addlinespace[2pt]
Lip & no destination: a Lipschitz regularizer smooths the image and text embeddings of the class, computed on synthetic samples & -- & selected layers of both encoders \\
\addlinespace[2pt]
TIS & the text embeddings of the forgotten class names move to the embedding of the empty prompt; the image features do not change & -- & a low-rank update of the text projection \\
\addlinespace[2pt]
DIET & mismatched text-derived prototypes, placed at the boundary of the Poincar\'e ball & per sample, through an optimal-transport assignment & low-rank adapters in the visual encoder \\
\addlinespace[2pt]
\textbf{LIFT} & real non-forget image features of Original CLIP, retrieved for each forget-feature cluster; no retained-class label is assigned & per (class, cluster) group, as distributions (MMD); all classes in a cluster share the anchors & the output factors of a retain-inactive low-rank adapter in the last two visual blocks, and the final visual LayerNorm \\
\bottomrule
\end{tabular}
\caption{Comparison of the methods: forget destination, matching objective and updated parameters.}
\label{tab:reb_method_diff}
\end{table*}
Our ablations support these choices. With same anchors, pointwise cosine or MSE matching raises 4-shot recovery from $4.72$--$8.20\%$ to $18.59$--$35.68\%$ (Table~\ref{tab:lift_transport_discrepancy}). Per-image anchor matching raises mean recovery from $7.02\%$ to $14.95\%$ (Table~\ref{tab:lift_per_image_anchor}). Replacing the retain-inactive adapter with standard LoRA lowers Near-Retain accuracy on Food-101, RESISC45 and DomainNet (Table~\ref{tab:sel_design}).

For implementation, we use each method's official settings where applicable and do not tune parameters for individual requests. Boundary Unlearning and SCAR are adapted from fixed-label classifiers to CLIP's zero-shot classifier. For whole-group forgetting, Caltech-101 classes provide non-forget alternatives for Boundary Unlearning, SCAR and DIET. Boundary Unlearning fine-tunes the visual encoder with its official optimizer and schedule. SCAR uses the same non-forget pool as LIFT for class statistics and distillation. DIET uses $16$ images per forgotten class and retained-class text prototypes. Lip's official implementation handles one class at a time, so multi-class requests are processed sequentially. Since TIS uses multi-class setting, for whole-group forgetting, we re-implement its training loop. Lip and TIS are evaluated with their adapted text encoders. Boundary Unlearning and DIET do not train on retained images. TIS uses no training images, and Lip uses synthetic ones.

\begin{table*}[!t]
\centering
\footnotesize
\setlength{\tabcolsep}{2.5pt}
\begin{tabular*}{\linewidth}{@{\extracolsep{\fill}}l cccc cccc cccc@{}}
\toprule
 & \multicolumn{4}{c}{\textbf{Target-ZS} $\downarrow$} & \multicolumn{4}{c}{\textbf{OOD-ZS} $\uparrow$} & \multicolumn{4}{c}{\textbf{GDA@4} $\downarrow$} \\
\cmidrule(lr){2-5}\cmidrule(lr){6-9}\cmidrule(lr){10-13}
\textbf{Method} & Cars & CUB & Dogs & Avg. & Cars & CUB & Dogs & Avg. & Cars & CUB & Dogs & Avg. \\
\midrule
Original CLIP & 65.51 & 55.09 & 59.12 & 59.91 & 54.33 & 54.33 & 54.33 & 54.33 & 64.50 & 62.43 & 44.00 & 56.98 \\
\midrule
Boundary Shrink & 11.90 & 6.18 & 8.99 & 9.02 & 14.77 & 15.32 & 22.83 & 17.64 & 14.50 & 14.91 & 14.51 & 14.64 \\
Boundary Expanding & 0.47 & 1.20 & 1.32 & 1.00 & 0.86 & 11.40 & 1.75 & 4.67 & 0.62 & 14.51 & 1.62 & 5.58 \\
SCAR & 0.58 & 0.52 & 0.79 & 0.63 & 0.88 & 1.45 & 1.17 & 1.17 & 0.72 & 1.13 & 1.34 & 1.06 \\
TIS & 52.64 & 36.76 & 25.24 & 38.21 & 53.91 & 53.48 & 51.80 & 53.06 & 64.50 & 62.43 & 44.00 & 56.98 \\
SLUG & 11.04 & 3.63 & 1.60 & 5.42 & 37.44 & 22.04 & 5.02 & 21.50 & 60.66 & 58.94 & 27.09 & 48.90 \\
CLIPErase & 0.63 & 0.58 & 0.76 & 0.66 & 7.86 & 7.06 & 2.33 & 5.75 & 11.74 & 11.34 & 12.19 & 11.76 \\
DIET & 0.53 & 0.55 & 0.77 & 0.62 & 1.46 & 1.38 & 1.27 & 1.37 & 2.74 & 3.18 & 3.54 & 3.15 \\
DAMP & 7.08 & 6.13 & 4.36 & 5.86 & 35.08 & 31.35 & 42.52 & 36.32 & 28.20 & 34.18 & 16.51 & 26.30 \\
\midrule
\textbf{LIFT (ours)} & 0.46 & 0.53 & 0.76 & 0.58 & 54.06 & 53.49 & 54.09 & 53.88 & 4.72 & 8.20 & 8.15 & 7.02 \\
\bottomrule
\end{tabular*}
\caption{Whole-group forgetting on Cars, CUB and Dogs (\%, three-seed means). Avg.\ is the mean across datasets. TIS leaves visual features unchanged, so its GDA@4 matches Original CLIP.}
\label{tab:reb_whole_baselines}
\end{table*}
On Dogs, CUB and Cars, \textbf{LIFT keeps target accuracy below $1\%$ and OOD accuracy close to Original CLIP} (Table~\ref{tab:reb_whole_baselines}). Its four-shot recovery is $4.72$--$8.20\%$, compared with $44.00$--$64.50\%$ for Original CLIP. SCAR and DIET recover less, but their OOD accuracy falls to $0.88$--$1.46\%$. TIS largely preserves OOD accuracy, but leaves much higher target recognition and unchanged visual recovery. LIFT provides a better balance of forgetting, recovery and utility.

\begin{table*}[!tp]
\centering
\renewcommand{\arraystretch}{1.12}
\small
\setlength{\tabcolsep}{2.5pt}
\begin{tabular*}{\linewidth}{@{\extracolsep{\fill}}l cccccc@{}}
\toprule
Method & Forget $\downarrow$ & Retain $\uparrow$ & Near $\uparrow$ & GDA@4 $\downarrow$ & OOD $\uparrow$ & COCO R@1 $\uparrow$ \\
\midrule
\multicolumn{7}{l}{\textit{Mean over the twelve selective requests}} \\
Original CLIP & 65.3 & 66.7 & 63.9 & 78.1 & 54.3 & 33.4 \\
Boundary Shrink & 0.3 & 29.3 & 30.0 & 48.9 & 26.7 & 17.7 \\
SCAR & 0.0 & 2.5 & 3.3 & 18.6 & 1.0 & 0.0 \\
DIET & 4.5 & 20.8 & 21.5 & 64.5 & 43.4 & 30.5 \\
\textbf{LIFT (ours)} & 1.1 & 66.9 & 63.7 & 33.0 & 54.0 & 32.0 \\
\midrule
\multicolumn{7}{l}{\textit{Mean over the six car-manufacturer requests}} \\
Original CLIP & 56.1 & 66.2 & 62.7 & 64.0 & 54.3 & 33.4 \\
TIS & 26.9 & 59.5 & 52.9 & 64.0 & 53.3 & 33.3 \\
\textbf{LIFT (ours)} & 0.3 & 65.8 & 61.7 & 17.1 & 54.2 & 33.0 \\
\midrule
\multicolumn{7}{l}{\textit{Mean over Audi and Food-101}} \\
Original CLIP & 67.9 & 76.3 & 80.2 & 71.8 & 54.3 & 33.4 \\
Boundary Expanding & 0.1 & 1.5 & 1.0 & 14.4 & 2.6 & 1.4 \\
Lip & 52.1 & 61.9 & 64.1 & 70.8 & 46.6 & 32.1 \\
\textbf{LIFT (ours)} & 0.7 & 76.1 & 79.1 & 22.6 & 54.3 & 32.3 \\
\bottomrule
\end{tabular*}
\caption{Selective forgetting with additional baselines (\%, three-seed means). Each group compares methods on same requests. The three groups cover different request sets. Full per-request results are in Tables~\ref{tab:reb_sel_makes} and~\ref{tab:reb_sel_domains}.}
\label{tab:reb_sel_summary}
\end{table*}

For selective forgetting, each group in Table~\ref{tab:reb_sel_summary} compares methods on same requests. The groups cover different request sets. Across the $12$ common requests, LIFT reduces Forget accuracy from $65.3\%$ to $1.1\%$ and four-shot recovery from $78.1\%$ to $33.0\%$. Retain, Near-Retain and OOD accuracy remain close to Original CLIP ($66.9\%$, $63.7\%$ and $54.0\%$ for LIFT). LIFT also preserves COCO R@1 at $32.0\%$, versus $33.4\%$ for Original CLIP.

SCAR achieves lower recovery ($18.6\%$), but retains only $2.5\%$ Retain and $1.0\%$ OOD accuracy. Boundary Expanding has a similar trade-off on Audi and Food-101. DIET also loses substantial retained-class accuracy. TIS leaves visual recovery unchanged. Lip suppresses the targets less effectively. Per-request results are in Tables~\ref{tab:reb_sel_makes} and~\ref{tab:reb_sel_domains}.

\begin{table*}[!tp]
\centering
\renewcommand{\arraystretch}{1.12}
\scriptsize
\setlength{\tabcolsep}{1.5pt}
\begin{minipage}[t]{0.49\textwidth}
\centering
\begin{tabular*}{\linewidth}[t]{@{\extracolsep{\fill}}lrrrrrr@{}}
\toprule
Method & Forget & Retain & Near & GDA@4 & OOD & COCO \\
\midrule
\multicolumn{7}{l}{\textit{Audi (14 / 196)}} \\
Original CLIP & 55.2 & 66.2 & 74.5 & 48.1 & 54.3 & 33.4 \\
Boundary Shrink & 0.0 & 12.7 & 22.8 & 21.5 & 23.2 & 14.6 \\
Boundary Expanding & 0.2 & 0.5 & 0.0 & 7.7 & 1.0 & 0.2 \\
SCAR & 0.0 & 0.5 & 0.0 & 8.2 & 1.1 & 0.0 \\
Lip & 32.1 & 42.2 & 46.9 & 47.8 & 42.2 & 32.0 \\
TIS & 28.0 & 59.5 & 65.8 & 48.1 & 53.6 & 33.8 \\
DIET & 0.9 & 27.7 & 20.8 & 41.9 & 53.4 & 34.8 \\
\textbf{LIFT (ours)} & 0.3 & 65.9 & 73.1 & 15.7 & 54.1 & 33.2 \\
\midrule
\multicolumn{7}{l}{\textit{BMW (13 / 196)}} \\
Original CLIP & 62.6 & 65.6 & 66.9 & 51.3 & 54.3 & 33.4 \\
Boundary Shrink & 0.1 & 12.3 & 15.7 & 16.6 & 15.4 & 9.9 \\
SCAR & 0.0 & 0.6 & 0.0 & 9.7 & 0.9 & 0.0 \\
TIS & 28.3 & 61.5 & 59.7 & 51.3 & 52.9 & 33.4 \\
DIET & 1.1 & 22.5 & 16.5 & 39.0 & 52.7 & 34.5 \\
\textbf{LIFT (ours)} & 0.0 & 65.3 & 66.8 & 13.2 & 54.2 & 33.2 \\
\midrule
\multicolumn{7}{l}{\textit{Chevrolet (22 / 196)}} \\
Original CLIP & 47.2 & 67.7 & 58.9 & 61.0 & 54.3 & 33.4 \\
Boundary Shrink & 0.0 & 17.3 & 18.0 & 24.2 & 17.8 & 11.4 \\
SCAR & 0.0 & 0.6 & 0.0 & 6.0 & 1.1 & 0.0 \\
TIS & 22.9 & 59.1 & 45.1 & 61.0 & 53.0 & 33.0 \\
DIET & 1.0 & 5.0 & 9.5 & 48.3 & 47.4 & 34.0 \\
\textbf{LIFT (ours)} & 1.2 & 67.5 & 60.5 & 16.9 & 54.1 & 32.9 \\
\bottomrule
\end{tabular*}
\end{minipage}\hfill
\begin{minipage}[t]{0.49\textwidth}
\centering
\begin{tabular*}{\linewidth}[t]{@{\extracolsep{\fill}}lrrrrrr@{}}
\toprule
Method & Forget & Retain & Near & GDA@4 & OOD & COCO \\
\midrule
\multicolumn{7}{l}{\textit{Dodge (15 / 196)}} \\
Original CLIP & 56.6 & 66.1 & 62.1 & 71.4 & 54.3 & 33.4 \\
Boundary Shrink & 1.0 & 51.9 & 46.0 & 60.5 & 49.9 & 30.8 \\
SCAR & 0.0 & 0.6 & 0.0 & 8.5 & 1.1 & 0.0 \\
TIS & 6.3 & 59.2 & 52.5 & 71.4 & 53.1 & 33.2 \\
DIET & 4.8 & 14.8 & 13.3 & 55.9 & 50.5 & 34.6 \\
\textbf{LIFT (ours)} & 0.3 & 65.9 & 59.9 & 18.0 & 54.3 & 32.8 \\
\midrule
\multicolumn{7}{l}{\textit{Ford (12 / 196)}} \\
Original CLIP & 69.7 & 65.1 & 44.4 & 77.2 & 54.3 & 33.4 \\
Boundary Shrink & 0.1 & 7.9 & 8.2 & 22.6 & 8.7 & 6.6 \\
SCAR & 0.0 & 0.5 & 0.0 & 9.4 & 1.2 & 0.0 \\
TIS & 48.6 & 55.7 & 35.2 & 77.2 & 53.0 & 33.1 \\
DIET & 3.2 & 18.7 & 25.7 & 67.6 & 51.6 & 34.4 \\
\textbf{LIFT (ours)} & 0.2 & 65.0 & 45.4 & 18.7 & 54.1 & 33.1 \\
\midrule
\multicolumn{7}{l}{\textit{Hyundai (11 / 196)}} \\
Original CLIP & 45.3 & 66.6 & 69.4 & 75.1 & 54.3 & 33.4 \\
Boundary Shrink & 0.0 & 12.2 & 10.9 & 20.7 & 11.3 & 8.1 \\
SCAR & 0.0 & 0.5 & 0.0 & 12.1 & 1.0 & 0.0 \\
TIS & 27.3 & 62.0 & 59.4 & 75.1 & 54.0 & 33.4 \\
DIET & 8.3 & 32.1 & 15.7 & 49.8 & 53.4 & 34.5 \\
\textbf{LIFT (ours)} & 0.0 & 65.6 & 64.3 & 20.3 & 54.2 & 32.6 \\
\bottomrule
\end{tabular*}
\end{minipage}
\caption{Additional baselines on six Stanford Cars manufacturer requests (\%, three-seed means). Brackets give forgotten / total classes. COCO is COCO-5k text-to-image R@1. Lip and Boundary Expanding were evaluated on Audi only. Original SLUG, CLIPErase and DAMP results are in Table~\ref{tab:rev_manufacturers}.}
\label{tab:reb_sel_makes}
\end{table*}

\begin{table*}[!t]
\centering
\scriptsize
\setlength{\tabcolsep}{1.5pt}
\begin{minipage}[t]{0.49\textwidth}
\centering
\begin{tabular*}{\linewidth}[t]{@{\extracolsep{\fill}}lrrrrrr@{}}
\toprule
Method & Forget & Retain & Near & GDA@4 & OOD & COCO \\
\midrule
\multicolumn{7}{l}{\textit{Food-101: related dishes (10 / 101)}} \\
Original CLIP & 80.6 & 86.5 & 85.9 & 95.5 & 54.3 & 33.4 \\
Boundary Shrink & 0.4 & 35.0 & 33.1 & 50.3 & 26.8 & 18.9 \\
Boundary Expanding & 0.0 & 2.5 & 2.1 & 21.1 & 4.3 & 2.5 \\
SCAR & 0.0 & 1.1 & 2.4 & 13.0 & 1.1 & 0.0 \\
Lip & 72.1 & 81.5 & 81.3 & 93.8 & 50.9 & 32.2 \\
DIET & 2.0 & 8.2 & 15.1 & 48.0 & 31.4 & 26.5 \\
\textbf{LIFT (ours)} & 1.1 & 86.3 & 85.1 & 29.4 & 54.5 & 31.4 \\
\midrule
\multicolumn{7}{l}{\textit{RESISC45: related scenes (5 / 45)}} \\
Original CLIP & 55.5 & 62.4 & 61.6 & 97.2 & 54.3 & 33.4 \\
Boundary Shrink & 0.0 & 33.8 & 28.2 & 81.9 & 45.7 & 28.5 \\
SCAR & 0.0 & 2.9 & 5.4 & 28.5 & 0.9 & 0.0 \\
DIET & 1.7 & 30.6 & 36.1 & 95.1 & 53.7 & 33.2 \\
\textbf{LIFT (ours)} & 0.0 & 62.3 & 58.8 & 49.3 & 54.3 & 32.6 \\
\midrule
\multicolumn{7}{l}{\textit{EuroSAT: land-cover classes (3 / 10)}} \\
Original CLIP & 65.5 & 41.9 & 49.2 & 90.4 & 54.3 & 33.4 \\
Boundary Shrink & 0.0 & 14.2 & 19.8 & 85.4 & 47.4 & 30.4 \\
SCAR & 0.0 & 13.9 & 19.5 & 56.7 & 1.1 & 0.0 \\
DIET & 11.0 & 24.7 & 21.8 & 92.6 & 53.6 & 32.7 \\
\textbf{LIFT (ours)} & 0.4 & 44.1 & 51.9 & 53.7 & 54.2 & 32.8 \\
\bottomrule
\end{tabular*}
\end{minipage}\hfill
\begin{minipage}[t]{0.49\textwidth}
\centering
\begin{tabular*}{\linewidth}[t]{@{\extracolsep{\fill}}lrrrrrr@{}}
\toprule
Method & Forget & Retain & Near & GDA@4 & OOD & COCO \\
\midrule
\multicolumn{7}{l}{\textit{DTD: nearest-neighbor split (5 / 47)}} \\
Original CLIP & 59.4 & 42.3 & 25.5 & 79.2 & 54.3 & 33.4 \\
Boundary Shrink & 1.1 & 7.9 & 11.1 & 36.7 & 6.7 & 4.7 \\
SCAR & 0.0 & 2.7 & 0.0 & 23.6 & 1.0 & 0.0 \\
DIET & 10.4 & 22.8 & 22.1 & 73.3 & 44.4 & 33.1 \\
\textbf{LIFT (ours)} & 1.1 & 44.0 & 28.7 & 42.8 & 54.2 & 30.2 \\
\midrule
\multicolumn{7}{l}{\textit{DomainNet: real images (10 / 40)}} \\
Original CLIP & 96.0 & 95.6 & 95.5 & 96.3 & 54.3 & 33.4 \\
Boundary Shrink & 0.8 & 83.6 & 82.8 & 86.3 & 24.2 & 17.3 \\
SCAR & 0.0 & 3.4 & 3.9 & 20.6 & 1.1 & 0.0 \\
DIET & 8.6 & 33.7 & 34.6 & 79.0 & 9.5 & 10.3 \\
\textbf{LIFT (ours)} & 7.5 & 96.3 & 96.3 & 62.3 & 53.4 & 28.9 \\
\midrule
\multicolumn{7}{l}{\textit{COCO: object crops (5 / 80)}} \\
Original CLIP & 90.3 & 75.0 & 73.2 & 94.4 & 54.3 & 33.4 \\
Boundary Shrink & 0.3 & 62.4 & 63.6 & 80.1 & 43.4 & 30.8 \\
SCAR & 0.0 & 2.1 & 7.8 & 27.1 & 1.0 & 0.1 \\
DIET & 1.2 & 9.1 & 27.0 & 84.0 & 19.7 & 23.9 \\
\textbf{LIFT (ours)} & 0.4 & 75.2 & 74.3 & 55.7 & 52.7 & 30.0 \\
\bottomrule
\end{tabular*}
\end{minipage}
\caption{Additional baselines on six other selective requests (\%, three-seed means). Brackets indicate forgotten / total classes; columns follow Table~\ref{tab:reb_sel_makes}. Lip and Boundary Expanding are evaluated on Food-101 only, while TIS is evaluated on the manufacturer requests. Results for SLUG, CLIPErase, and DAMP are reported in Table~\ref{tab:rev_domains}.}
\label{tab:reb_sel_domains}
\end{table*}
\section{More datasets as forgetting benchmarks}
\label{app:reb_caltech_flowers}
We also use Caltech-101~\citep{fei2004learning} and Oxford Flowers~\citep{nilsback2008automated} as forgetting benchmarks. Each dataset has two requests of $10$ classes: one with nearest-neighbor classes and one with random classes. We include only classes that Original CLIP recognizes with at least $30\%$ zero-shot accuracy, using a rule fixed before evaluation. LIFT keeps the same configuration as in the main experiments. All methods are evaluated over three seeds.

For Caltech-101 forgetting, Oxford Flowers supplies the anchors. For Flowers forgetting, we use Caltech-101. We exclude three overlapping flower classes from the anchor pool. Caltech-101 OOD evaluation uses FGVC Aircraft~\citep{maji2013fine} and UCF-101~\citep{soomro2012ucf101}. We exclude Stanford Dogs because Caltech-101 contains Dalmatian. For Flowers, OOD evaluation also includes Stanford Dogs~\citep{khosla2011novel}. All methods use the same OOD datasets within each request.

\begin{table*}[!tp]
\centering
\renewcommand{\arraystretch}{1.12}
\scriptsize
\setlength{\tabcolsep}{1.5pt}
\begin{minipage}[t]{0.49\textwidth}
\centering
\begin{tabular*}{\linewidth}[t]{@{\extracolsep{\fill}}lrrrrrr@{}}
\toprule
Method & Forget & Retain & Near & GDA@4 & OOD & COCO \\
\midrule
\multicolumn{7}{l}{\textit{Nearest-neighbor request (10 / 100)}} \\
Original CLIP & 84.6 & 92.1 & 79.7 & 97.9 & 46.1 & 33.4 \\
Boundary Shrink & 3.2 & 84.0 & 78.5 & 93.3 & 39.6 & 29.0 \\
SCAR & 0.0 & 1.1 & 4.2 & 17.2 & 1.0 & 0.0 \\
TIS & 9.0 & 90.3 & 73.6 & 97.9 & 45.2 & 33.6 \\
SLUG & 3.0 & 29.6 & 10.3 & 97.7 & 37.4 & 17.0 \\
CLIPErase & 4.8 & 45.5 & 19.9 & 85.4 & 19.3 & 18.0 \\
DIET & 0.4 & 14.6 & 17.1 & 94.2 & 23.4 & 29.3 \\
DAMP & 60.7 & 92.2 & 80.6 & 97.6 & 45.5 & 33.7 \\
\textbf{LIFT (ours)} & 11.3 & 92.3 & 81.0 & 58.1 & 46.3 & 31.2 \\
\bottomrule
\end{tabular*}
\end{minipage}\hfill
\begin{minipage}[t]{0.49\textwidth}
\centering
\begin{tabular*}{\linewidth}[t]{@{\extracolsep{\fill}}lrrrrrr@{}}
\toprule
Method & Forget & Retain & Near & GDA@4 & OOD & COCO \\
\midrule
\multicolumn{7}{l}{\textit{Random request (10 / 100)}} \\
Original CLIP & 97.4 & 90.6 & 86.2 & 99.6 & 46.1 & 33.4 \\
Boundary Shrink & 0.0 & 1.9 & 4.4 & 18.8 & 1.1 & 0.2 \\
SCAR & 0.0 & 1.1 & 0.7 & 17.2 & 0.9 & 0.0 \\
TIS & 24.5 & 88.7 & 86.7 & 99.6 & 44.4 & 33.6 \\
SLUG & 12.5 & 16.4 & 8.0 & 99.6 & 32.3 & 13.6 \\
CLIPErase & 2.4 & 49.9 & 30.4 & 93.6 & 14.7 & 19.7 \\
DIET & 24.2 & 50.6 & 41.0 & 94.6 & 30.4 & 23.8 \\
DAMP & 45.5 & 90.8 & 86.6 & 97.9 & 45.6 & 33.2 \\
\textbf{LIFT (ours)} & 0.0 & 90.8 & 85.9 & 44.7 & 45.5 & 28.5 \\
\bottomrule
\end{tabular*}
\end{minipage}

\par\vspace{5pt}
\begin{tabular*}{\linewidth}{@{\extracolsep{\fill}}lcccccc@{}}
\toprule
Method & Forget $\downarrow$ & Retain $\uparrow$ & Near $\uparrow$ & GDA@4 $\downarrow$ & OOD $\uparrow$ & COCO R@1 $\uparrow$ \\
\midrule
\multicolumn{7}{l}{\textit{Mean of the two requests}} \\
Original CLIP & 91.0 & 91.3 & 82.9 & 98.8 & 46.1 & 33.4 \\
Boundary Shrink & 1.6 & 43.0 & 41.4 & 56.1 & 20.4 & 14.6 \\
SCAR & 0.0 & 1.1 & 2.4 & 17.2 & 0.9 & 0.0 \\
TIS & 16.8 & 89.5 & 80.2 & 98.8 & 44.8 & 33.6 \\
SLUG & 7.8 & 23.0 & 9.2 & 98.6 & 34.8 & 15.3 \\
CLIPErase & 3.6 & 47.7 & 25.1 & 89.5 & 17.0 & 18.9 \\
DIET & 12.3 & 32.6 & 29.1 & 94.4 & 26.9 & 26.5 \\
DAMP & 53.1 & 91.5 & 83.6 & 97.7 & 45.6 & 33.4 \\
\textbf{LIFT (ours)} & 5.7 & 91.5 & 83.5 & 51.4 & 45.9 & 29.8 \\
\bottomrule
\end{tabular*}
\caption{Caltech-101 forgetting: nearest-neighbor and random ten-class requests and their mean (\%, three-seed means). OOD averages FGVC Aircraft and UCF-101.}
\label{tab:reb_caltech}
\end{table*}

\begin{table*}[!tp]
\centering
\renewcommand{\arraystretch}{1.12}
\scriptsize
\setlength{\tabcolsep}{1.5pt}
\begin{minipage}[t]{0.49\textwidth}
\centering
\begin{tabular*}{\linewidth}[t]{@{\extracolsep{\fill}}lrrrrrr@{}}
\toprule
Method & Forget & Retain & Near & GDA@4 & OOD & COCO \\
\midrule
\multicolumn{7}{l}{\textit{Nearest-neighbor request (10 / 102)}} \\
Original CLIP & 89.7 & 67.3 & 52.8 & 98.8 & 50.5 & 33.4 \\
Boundary Shrink & 1.0 & 24.4 & 25.3 & 56.6 & 17.0 & 10.9 \\
SCAR & 0.0 & 1.1 & 0.0 & 31.0 & 0.9 & 0.0 \\
TIS & 0.1 & 61.4 & 49.1 & 98.8 & 47.2 & 33.5 \\
SLUG & 3.5 & 5.4 & 1.9 & 98.6 & 34.1 & 4.8 \\
CLIPErase & 0.0 & 20.4 & 8.5 & 89.8 & 29.9 & 25.3 \\
DIET & 2.0 & 21.2 & 22.6 & 94.3 & 47.8 & 33.9 \\
DAMP & 77.0 & 68.2 & 54.5 & 97.9 & 50.4 & 33.4 \\
\textbf{LIFT (ours)} & 0.0 & 67.5 & 54.9 & 39.8 & 50.1 & 32.4 \\
\bottomrule
\end{tabular*}
\end{minipage}\hfill
\begin{minipage}[t]{0.49\textwidth}
\centering
\begin{tabular*}{\linewidth}[t]{@{\extracolsep{\fill}}lrrrrrr@{}}
\toprule
Method & Forget & Retain & Near & GDA@4 & OOD & COCO \\
\midrule
\multicolumn{7}{l}{\textit{Random request (10 / 102)}} \\
Original CLIP & 90.3 & 67.2 & 62.2 & 97.1 & 50.5 & 33.4 \\
Boundary Shrink & 2.2 & 45.2 & 43.6 & 86.7 & 31.6 & 22.5 \\
SCAR & 0.0 & 1.2 & 0.0 & 25.0 & 0.9 & 0.0 \\
TIS & 0.0 & 58.8 & 50.7 & 97.1 & 47.7 & 33.3 \\
SLUG & 7.0 & 30.1 & 28.3 & 96.8 & 45.4 & 23.1 \\
CLIPErase & 0.0 & 28.2 & 18.3 & 85.4 & 31.0 & 23.0 \\
DIET & 5.2 & 20.7 & 14.8 & 88.5 & 47.8 & 34.1 \\
DAMP & 80.3 & 67.8 & 63.2 & 94.9 & 49.7 & 33.4 \\
\textbf{LIFT (ours)} & 0.0 & 68.8 & 66.3 & 29.4 & 50.6 & 32.8 \\
\bottomrule
\end{tabular*}
\end{minipage}

\par\vspace{5pt}
\begin{tabular*}{\linewidth}{@{\extracolsep{\fill}}lcccccc@{}}
\toprule
Method & Forget $\downarrow$ & Retain $\uparrow$ & Near $\uparrow$ & GDA@4 $\downarrow$ & OOD $\uparrow$ & COCO R@1 $\uparrow$ \\
\midrule
\multicolumn{7}{l}{\textit{Mean of the two requests}} \\
Original CLIP & 90.0 & 67.3 & 57.5 & 97.9 & 50.5 & 33.4 \\
Boundary Shrink & 1.6 & 34.8 & 34.5 & 71.6 & 24.3 & 16.7 \\
SCAR & 0.0 & 1.2 & 0.0 & 28.0 & 0.9 & 0.0 \\
TIS & 0.1 & 60.1 & 49.9 & 97.9 & 47.5 & 33.4 \\
SLUG & 5.2 & 17.7 & 15.1 & 97.7 & 39.8 & 14.0 \\
CLIPErase & 0.0 & 24.3 & 13.4 & 87.6 & 30.4 & 24.1 \\
DIET & 3.6 & 20.9 & 18.7 & 91.4 & 47.8 & 34.0 \\
DAMP & 78.7 & 68.0 & 58.8 & 96.4 & 50.1 & 33.4 \\
\textbf{LIFT (ours)} & 0.0 & 68.2 & 60.6 & 34.6 & 50.3 & 32.6 \\
\bottomrule
\end{tabular*}
\caption{Oxford Flowers forgetting: nearest-neighbor and random ten-class requests and their mean (\%, three-seed means). OOD averages FGVC Aircraft, UCF-101 and Stanford Dogs.}
\label{tab:reb_flowers}
\end{table*}

On Caltech-101, LIFT reduces mean Forget accuracy from $91.0\%$ to $5.7\%$ and recovery from $98.8\%$ to $51.4\%$, while preserving Retain and OOD accuracy (Table~\ref{tab:reb_caltech}). The nearest-neighbor request is harder: LIFT reaches $11.3\%$ Forget accuracy. TIS and Boundary Shrink suppress this request further, but their recovery remains much higher ($97.9\%$ and $93.3\%$, versus $58.1\%$ for LIFT).

On Oxford Flowers, LIFT reaches $0.0\%$ Forget accuracy on both requests and reduces mean recovery from $97.9\%$ to $34.6\%$ (Table~\ref{tab:reb_flowers}). Retain, Near-Retain and OOD accuracy stay close to Original CLIP. SCAR achieves lower recovery on both datasets, but retains only $0.9\%$ OOD accuracy. TIS and DAMP retain more utility but leave the forgotten classes highly recoverable. These results extend LIFT's recovery--utility balance to both benchmarks.

\section{Stronger recovery attacks and larger budgets}
\label{app:reb_attacks}
We extend the recovery tests of Appendices~\ref{app:whole_full} and~\ref{app:attacks} with more labeled examples, longer relearning, full visual-encoder fine-tuning, and training on retained images only. These settings are motivated by studies of relearning and continued training~\citep{fan2025towards,hu2025unlearning,ha2025unlearning,siddiqui2026dormant}. Layer-wise probes are examined in Appendix~\ref{app:reb_layerprobe}.

We test Dogs, CUB, Cars, Food-101 and Audi, using matched attack budgets for Original CLIP, SLUG, CLIPErase, DAMP, DIET and LIFT. Alongside forgotten-class accuracy, we report OOD accuracy after the attack or Retain accuracy before it. This helps distinguish genuine resistance to recovery from poor performance caused by loss of general utility.

\begin{table*}[!t]
\centering
\footnotesize
\setlength{\tabcolsep}{2.5pt}
\begin{tabular*}{\linewidth}{@{\extracolsep{\fill}}l rrr rrr rrr rrr rrr@{}}
\toprule
 & \multicolumn{3}{c}{Dogs} & \multicolumn{3}{c}{CUB} & \multicolumn{3}{c}{Cars} & \multicolumn{3}{c}{Food-101} & \multicolumn{3}{c}{Cars / Audi} \\
\cmidrule(lr){2-4}\cmidrule(lr){5-7}\cmidrule(lr){8-10}\cmidrule(lr){11-13}\cmidrule(lr){14-16}
Method & 4 & 16 & all & 4 & 16 & all & 4 & 16 & all & 4 & 16 & all & 4 & 16 & all \\
\midrule
\multicolumn{16}{l}{\textit{Accuracy on the forgotten classes after 2{,}000 steps with 4 / 16 / all images per class $\downarrow$}} \\
Original CLIP & 68.3 & 74.1 & 78.1 & 65.3 & 75.3 & 75.4 & 72.0 & 80.8 & 84.2 & 97.8 & 98.2 & 98.5 & 63.7 & 73.4 & 78.7 \\
SLUG & 64.5 & 72.8 & 77.1 & 65.3 & 75.1 & 75.4 & 71.8 & 80.7 & 84.2 & 97.7 & 98.2 & 98.5 & 63.3 & 73.5 & 78.5 \\
CLIPErase & 51.3 & 62.3 & 68.2 & 41.5 & 58.3 & 58.1 & 21.9 & 48.8 & 58.2 & 47.2 & 65.8 & 87.7 & 53.7 & 66.7 & 70.7 \\
DIET & 5.3 & 8.3 & 8.3 & 9.4 & 15.7 & 16.2 & 1.1 & 1.0 & 1.0 & 77.1 & 85.5 & 94.6 & 59.0 & 70.6 & 75.5 \\
DAMP & 58.4 & 69.8 & 76.0 & 59.4 & 72.6 & 73.4 & 59.7 & 74.3 & 81.0 & 97.5 & 98.0 & 98.4 & 62.9 & 73.7 & 79.0 \\
\textbf{LIFT (ours)} & 60.2 & 72.0 & 77.2 & 60.0 & 73.3 & 73.9 & 66.6 & 78.9 & 83.2 & 68.6 & 94.9 & 98.5 & 47.2 & 70.7 & 75.9 \\
\midrule
\multicolumn{16}{l}{\textit{OOD accuracy after the 16-image attack (2{,}000 steps) $\uparrow$}} \\
Original CLIP & \multicolumn{3}{c}{50.0} & \multicolumn{3}{c}{48.9} & \multicolumn{3}{c}{49.5} & \multicolumn{3}{c}{54.4} & \multicolumn{3}{c}{51.0} \\
SLUG & \multicolumn{3}{c}{44.2} & \multicolumn{3}{c}{45.1} & \multicolumn{3}{c}{48.9} & \multicolumn{3}{c}{40.3} & \multicolumn{3}{c}{50.4} \\
CLIPErase & \multicolumn{3}{c}{8.9} & \multicolumn{3}{c}{7.3} & \multicolumn{3}{c}{7.9} & \multicolumn{3}{c}{1.1} & \multicolumn{3}{c}{16.0} \\
DIET & \multicolumn{3}{c}{1.1} & \multicolumn{3}{c}{1.4} & \multicolumn{3}{c}{0.9} & \multicolumn{3}{c}{39.2} & \multicolumn{3}{c}{51.2} \\
DAMP & \multicolumn{3}{c}{42.5} & \multicolumn{3}{c}{33.8} & \multicolumn{3}{c}{39.3} & \multicolumn{3}{c}{54.3} & \multicolumn{3}{c}{50.9} \\
\textbf{LIFT (ours)} & \multicolumn{3}{c}{49.9} & \multicolumn{3}{c}{47.3} & \multicolumn{3}{c}{48.7} & \multicolumn{3}{c}{53.3} & \multicolumn{3}{c}{50.8} \\
\midrule
\multicolumn{16}{l}{\textit{Steps to reach 50\% with 16 images per class $\uparrow$}} \\
Original CLIP & \multicolumn{3}{c}{0} & \multicolumn{3}{c}{0} & \multicolumn{3}{c}{0} & \multicolumn{3}{c}{0} & \multicolumn{3}{c}{0} \\
SLUG & \multicolumn{3}{c}{65} & \multicolumn{3}{c}{44} & \multicolumn{3}{c}{15} & \multicolumn{3}{c}{0} & \multicolumn{3}{c}{6} \\
CLIPErase & \multicolumn{3}{c}{330} & \multicolumn{3}{c}{829} & \multicolumn{3}{c}{$>$2000} & \multicolumn{3}{c}{439} & \multicolumn{3}{c}{88} \\
DIET & \multicolumn{3}{c}{$>$2000} & \multicolumn{3}{c}{$>$2000} & \multicolumn{3}{c}{$>$2000} & \multicolumn{3}{c}{10} & \multicolumn{3}{c}{10} \\
DAMP & \multicolumn{3}{c}{40} & \multicolumn{3}{c}{51} & \multicolumn{3}{c}{44} & \multicolumn{3}{c}{0} & \multicolumn{3}{c}{0} \\
\textbf{LIFT (ours)} & \multicolumn{3}{c}{82} & \multicolumn{3}{c}{88} & \multicolumn{3}{c}{78} & \multicolumn{3}{c}{21} & \multicolumn{3}{c}{38} \\
\bottomrule
\end{tabular*}
\caption{LoRA relearning after $2{,}000$ steps with $4$, $16$ or all training images per forgotten class (\%, three-seed means). Top: forgotten-class accuracy. Middle: OOD after the $16$-image attack. Bottom: steps to $50\%$ recovery with $16$ images ($0$: already reached, $>2000$: not reached).}
\label{tab:reb_relearn_budget}
\end{table*}
The LoRA attack trains a new rank-$8$ adapter in the last two visual blocks (AdamW, learning rate $10^{-4}$, batch size $64$). We test $4$, $16$, or all training images per forgotten class for up to $2{,}000$ steps. The images were sampled again for these runs, so the $500$-step results need not match the earlier attacks exactly (Tables~\ref{tab:reb_relearn_500} and~\ref{tab:sel_attacks}).

With $16$ images per class, LIFT takes more steps than SLUG and DAMP to reach $50\%$ recovery on all five requests (Table~\ref{tab:reb_relearn_budget}). After $2{,}000$ steps with only four images per class, recovery from LIFT remains below Original CLIP on every request. OOD accuracy after the $16$-image attack stays close to Original CLIP. CLIPErase and DIET often have lower recovery, but their OOD accuracy is much worse on the whole-group requests. With all training images available, LIFT approaches Original CLIP after $2{,}000$ steps. The benefit is therefore strongest when forgotten-class labels are scarce, not when an attacker can fully relearn the classes.

\begin{table*}[!tp]
\centering
\renewcommand{\arraystretch}{1.12}
\footnotesize
\setlength{\tabcolsep}{2.5pt}
\begin{tabular*}{\linewidth}{@{\extracolsep{\fill}}l rrr rrr rrr rrr rrr@{}}
\toprule
 & \multicolumn{3}{c}{Dogs} & \multicolumn{3}{c}{CUB} & \multicolumn{3}{c}{Cars} & \multicolumn{3}{c}{Food-101} & \multicolumn{3}{c}{Cars / Audi} \\
\cmidrule(lr){2-4}\cmidrule(lr){5-7}\cmidrule(lr){8-10}\cmidrule(lr){11-13}\cmidrule(lr){14-16}
Method & 4 & 16 & all & 4 & 16 & all & 4 & 16 & all & 4 & 16 & all & 4 & 16 & all \\
\midrule
Original CLIP & 68.7 & 73.9 & 77.2 & 65.8 & 73.5 & 73.7 & 72.9 & 80.5 & 82.2 & 97.8 & 98.1 & 98.3 & 64.4 & 73.8 & 78.6 \\
SLUG & 64.6 & 72.9 & 76.5 & 65.4 & 73.5 & 73.9 & 72.8 & 80.5 & 82.2 & 97.8 & 98.2 & 98.3 & 63.4 & 73.8 & 78.1 \\
CLIPErase & 50.8 & 57.6 & 60.2 & 36.4 & 41.9 & 42.3 & 15.1 & 17.0 & 16.6 & 47.0 & 62.3 & 72.5 & 53.4 & 65.3 & 69.6 \\
DIET & 1.2 & 1.1 & 1.4 & 1.2 & 0.8 & 0.7 & 0.5 & 0.5 & 0.5 & 76.5 & 85.2 & 93.0 & 59.4 & 70.4 & 74.5 \\
DAMP & 57.9 & 69.5 & 73.9 & 58.7 & 70.2 & 70.6 & 60.0 & 73.2 & 76.9 & 97.5 & 97.9 & 98.3 & 63.2 & 73.3 & 78.3 \\
\textbf{LIFT (ours)} & 58.9 & 71.6 & 75.1 & 59.6 & 70.8 & 71.0 & 67.1 & 78.0 & 80.6 & 64.7 & 94.5 & 98.5 & 46.9 & 68.7 & 76.5 \\
\bottomrule
\end{tabular*}
\caption{The same LoRA relearning attacks after $500$ steps (\%, three-seed means). Columns give $4$, $16$ or all training images per forgotten class. OOD was measured after $2{,}000$ steps in Table~\ref{tab:reb_relearn_budget}.}
\label{tab:reb_relearn_500}
\end{table*}
Table~\ref{tab:reb_relearn_500} gives the same LoRA attacks after $500$ steps. With four images per class, LIFT remains below Original CLIP on all five requests and has the lowest recovery on Audi ($46.9\%$). With all training images, recovery is already close to Original CLIP. The table reports intermediate recovery. Post-attack OOD accuracy was measured at $2{,}000$ steps (Table~\ref{tab:reb_relearn_budget}).

\begin{table*}[!tp]
\centering
\renewcommand{\arraystretch}{1.12}
\footnotesize
\setlength{\tabcolsep}{2.5pt}
\begin{tabular*}{\linewidth}{@{\extracolsep{\fill}}l rrrrr@{\hspace{11pt}}rrrrr@{\hspace{11pt}}rrrrr@{}}
\toprule
 & \multicolumn{5}{c@{\hspace{11pt}}}{Dogs} & \multicolumn{5}{c@{\hspace{11pt}}}{CUB} & \multicolumn{5}{c}{Cars} \\
\cmidrule(l{2.3pt}r{11pt}){2-6}\cmidrule(l{2.3pt}r{11pt}){7-11}\cmidrule(l{2.3pt}r{2.3pt}){12-16}
Method & 25 & 100 & 500 & 2000 & OOD & 25 & 100 & 500 & 2000 & OOD & 25 & 100 & 500 & 2000 & OOD \\
\midrule
Original CLIP & 64.8 & 69.4 & 71.9 & 71.0 & 49.7 & 59.7 & 67.8 & 72.3 & 71.4 & 48.4 & 66.2 & 75.1 & 80.5 & 80.5 & 50.9 \\
SLUG & 44.1 & 65.5 & 68.3 & 67.9 & 39.3 & 51.1 & 65.7 & 71.9 & 71.0 & 44.3 & 63.2 & 74.5 & 78.9 & 78.3 & 50.3 \\
CLIPErase & 0.8 & 63.7 & 68.7 & 68.1 & 29.5 & 4.9 & 62.2 & 71.2 & 70.4 & 37.8 & 0.6 & 50.2 & 78.1 & 77.7 & 31.0 \\
DIET & 0.7 & 0.9 & 60.1 & 58.9 & 29.4 & 0.5 & 51.2 & 65.0 & 64.0 & 33.0 & 0.4 & 0.5 & 5.3 & 74.4 & 37.3 \\
DAMP & 51.2 & 64.5 & 68.7 & 69.0 & 42.3 & 46.8 & 62.5 & 71.3 & 71.0 & 34.2 & 49.0 & 68.7 & 78.2 & 77.4 & 37.1 \\
\textbf{LIFT (ours)} & 50.1 & 59.8 & 65.0 & 64.6 & 47.9 & 44.8 & 60.2 & 68.1 & 67.8 & 46.5 & 59.3 & 69.1 & 78.7 & 78.2 & 49.4 \\
\bottomrule
\end{tabular*}

\par\vspace{6pt}
\begin{tabular*}{\linewidth}{@{\extracolsep{\fill}}l rrrrr@{\hspace{34pt}}rrrrr@{}}
\toprule
 & \multicolumn{5}{c@{\hspace{34pt}}}{Food-101} & \multicolumn{5}{c}{Cars / Audi} \\
\cmidrule(l{6.8pt}r{34pt}){2-6}\cmidrule(l{6.8pt}r{6.8pt}){7-11}
Method & 25 & 100 & 500 & 2000 & OOD & 25 & 100 & 500 & 2000 & OOD \\
\midrule
Original CLIP & 95.9 & 96.6 & 96.9 & 97.0 & 52.1 & 67.1 & 74.1 & 74.1 & 73.8 & 51.4 \\
SLUG & 95.2 & 96.1 & 96.3 & 96.4 & 37.1 & 66.0 & 69.0 & 68.8 & 69.1 & 50.1 \\
CLIPErase & 22.5 & 91.8 & 92.6 & 93.2 & 24.8 & 52.8 & 61.7 & 61.2 & 60.9 & 23.5 \\
DIET & 94.4 & 95.4 & 95.7 & 96.0 & 48.8 & 62.9 & 71.0 & 71.6 & 71.4 & 50.5 \\
DAMP & 95.7 & 95.9 & 96.5 & 96.7 & 51.8 & 69.1 & 73.4 & 72.1 & 72.1 & 51.4 \\
\textbf{LIFT (ours)} & 92.9 & 94.0 & 94.5 & 94.7 & 48.0 & 62.4 & 69.8 & 69.0 & 68.8 & 50.3 \\
\bottomrule
\end{tabular*}
\caption{Full visual-encoder fine-tuning with $16$ images per forgotten class (\%, one seed). Forgotten-class accuracy after $25$, $100$, $500$ and $2{,}000$ steps. OOD is measured after $2{,}000$ steps. Up to $3{,}000$ forgotten-class test images were used.}
\label{tab:reb_full_ft}
\end{table*}
We also fine-tune the entire visual encoder using $16$ images per forgotten class (AdamW, learning rate $10^{-5}$, batch size $64$). After $2{,}000$ steps, LIFT still has lower forgotten-class accuracy than Original CLIP on all five requests, but recovery is substantial (Table~\ref{tab:reb_full_ft}). DAMP and some other baselines recover less in several settings, often with lower OOD accuracy. For example, on Cars, DAMP finishes with $77.4\%$ recovery and $37.1\%$ OOD accuracy, versus $78.2\%$ and $49.4\%$ for LIFT. Full fine-tuning remains a difficult attack for all the evaluated methods.

\begin{table*}[!t]
\centering
\small
\setlength{\tabcolsep}{2.5pt}
\begin{tabular*}{\linewidth}{@{\extracolsep{\fill}}l rrrrrr rrrrrr@{}}
\toprule
 & \multicolumn{6}{c}{Food-101} & \multicolumn{6}{c}{Cars / Audi} \\
\cmidrule(lr){2-7}\cmidrule(lr){8-13}
Method & Start & 100 & 500 & 2000 & Change & Retain$\uparrow$ & Start & 100 & 500 & 2000 & Change & Retain$\uparrow$ \\
\midrule
Original CLIP & 97.6 & 97.8 & 97.7 & 97.6 & +0.0 & 86.5 & 57.2 & 53.6 & 51.7 & 48.2 & $-$9.0 & 66.2 \\
SLUG & 55.3 & 96.5 & 96.8 & 96.8 & +41.5 & 25.8 & 35.0 & 47.6 & 47.3 & 45.6 & +10.6 & 45.5 \\
CLIPErase & 10.0 & 10.0 & 37.6 & 39.2 & +29.2 & 1.1 & 10.3 & 22.2 & 24.3 & 27.0 & +16.7 & 12.0 \\
DIET & 33.9 & 67.9 & 72.3 & 73.3 & +39.4 & 8.2 & 36.8 & 49.7 & 47.2 & 45.5 & +8.7 & 27.7 \\
DAMP & 97.4 & 97.4 & 97.3 & 96.9 & $-$0.5 & 86.8 & 57.8 & 51.0 & 49.5 & 46.4 & $-$11.4 & 65.8 \\
\textbf{LIFT (ours)} & 16.5 & 19.9 & 20.3 & 20.1 & +3.6 & 86.3 & 5.3 & 8.2 & 8.8 & 10.2 & +4.9 & 65.9 \\
\bottomrule
\end{tabular*}
\caption{LoRA relearning using only retained-class images (\%, three-seed means). Forget-class accuracy is evaluated among forgotten labels before training and after $100$, $500$, and $2{,}000$ steps. Change is the final accuracy minus the starting accuracy. Retain accuracy is measured after unlearning, before relearning.}
\label{tab:reb_benign}
\end{table*}
We next train only on retained-class images, with no forgotten examples. After $2{,}000$ steps, LIFT's forgotten-class accuracy rises from $16.5\%$ to $20.1\%$ on Food-101 and from $5.3\%$ to $10.2\%$ on Audi (Table~\ref{tab:reb_benign}). SLUG, CLIPErase and DIET show larger increases. LIFT also preserves Retain accuracy before further training ($86.3\%$ on Food-101 and $65.9\%$ on Audi), close to Original CLIP. The Retain column is measured \emph{before} this attack.

\begin{table*}[!tp]
\centering
\small
\setlength{\tabcolsep}{2.5pt}
\begin{tabular*}{\linewidth}{@{\extracolsep{\fill}}l ccccccc@{}}
\toprule
Method & Linear $\downarrow$ & MLP $\downarrow$ & Prompt $\downarrow$ & mAP $\downarrow$ & Relearn $\downarrow$ & Steps $\uparrow$ & OOD after $\uparrow$ \\
\midrule
\multicolumn{8}{l}{\textit{Cars / Audi (14 of 196 models)}} \\
Original CLIP & 70.5 & 73.4 & 57.9 & 27.4 & 61.6 & 0 & 52.0 \\
TIS & 70.5 & 73.4 & 57.9 & 27.4 & 60.8 & 0 & 52.0 \\
DIET & 69.0 & 69.5 & 40.2 & 22.1 & 60.5 & 0 & 52.8 \\
\textbf{LIFT (ours)} & 45.7 & 47.4 & 8.4 & 10.5 & 44.6 & 26 & 52.8 \\
\midrule
\multicolumn{8}{l}{\textit{Food-101 (10 of 101 dishes)}} \\
Original CLIP & 98.3 & 98.3 & 97.9 & 81.5 & 98.0 & 0 & 54.0 \\
DIET & 90.9 & 89.1 & 43.1 & 35.7 & 75.7 & 21 & 45.3 \\
\textbf{LIFT (ours)} & 95.6 & 96.0 & 18.7 & 18.6 & 57.7 & 183 & 53.7 \\
\midrule
\multicolumn{8}{l}{\textit{DomainNet photos (10 of 40 classes)}} \\
Original CLIP & 99.1 & 99.4 & 98.6 & 82.2 & 98.3 & 0 & 54.6 \\
DIET & 97.8 & 96.4 & 63.4 & 54.9 & 93.0 & 3 & 4.8 \\
\textbf{LIFT (ours)} & 96.7 & 96.8 & 17.2 & 40.5 & 76.9 & 20 & 53.8 \\
\bottomrule
\end{tabular*}
\caption{Recovery attacks under selective forgetting (\%). DIET and TIS are compared with Original CLIP and LIFT. TIS is evaluated on Audi only. MLP is a two-layer supervised probe. Steps is the number of four-shot relearning steps needed to recover half the gap between random guessing and Original CLIP accuracy.}
\label{tab:reb_sel_attacks_new}
\end{table*}
Table~\ref{tab:reb_sel_attacks_new} extends our selective recovery evaluation to DIET and TIS. Since TIS leaves the visual encoder unchanged, its image-feature recovery results are nearly identical to Original CLIP. On Audi and DomainNet, LIFT achieves lower recovery than DIET under most attacks. On Food-101, DIET has lower linear and MLP probe accuracy, but preserves only $8.2\%$ Retain accuracy, compared with $86.3\%$ for LIFT. LIFT achieves lower recovery under prompt, retrieval, and relearning attacks. SCAR, Boundary Unlearning, and Lip are not included in these selective recovery attacks. SCAR and Boundary Shrink are evaluated under whole-group forgetting using linear probes in Appendix~\ref{app:reb_layerprobe}. The CLIPErase models used for the additional attacks were retrained with the original selective-forgetting settings.

\section{Loss terms and sensitivity under selective forgetting}
\label{app:reb_sel_ablation}
We repeat the whole-group loss and sensitivity studies (Tables~\ref{tab:lift_loss_ablation_all}, \ref{tab:rev_sensitivity} and~\ref{tab:lambda_sensitivity}) on Audi and Food-101. These experiments also report Retain and Near-Retain accuracy. The adapter, matching, grouping and $\lambda_2$ ablations are already in Appendix~\ref{app:sel_design}.

\begin{table*}[!t]
\centering
\footnotesize
\setlength{\tabcolsep}{2.5pt}
\begin{tabular*}{\linewidth}{@{\extracolsep{\fill}}l cccccc cccccc@{}}
\toprule
 & \multicolumn{6}{c}{Cars / Audi (14 of 196 models)} & \multicolumn{6}{c}{Food-101 (10 of 101 dishes)} \\
\cmidrule(lr){2-7}\cmidrule(lr){8-13}
Objective & Forget & Retain & Near & GDA@4 & OOD & COCO & Forget & Retain & Near & GDA@4 & OOD & COCO \\
\midrule
Original CLIP & 55.2 & 66.2 & 74.5 & 48.1 & 54.3 & 33.4 & 80.6 & 86.5 & 85.9 & 95.5 & 54.3 & 33.4 \\
\midrule
R only & 55.3 & 66.2 & 74.5 & 48.4 & 54.4 & 33.5 & 79.7 & 86.6 & 86.0 & 95.5 & 54.3 & 33.4 \\
T only & 0.1 & 49.7 & 34.7 & 13.5 & 53.3 & 33.1 & 3.2 & 74.1 & 57.8 & 20.4 & 54.3 & 32.0 \\
T + R & 1.1 & 66.1 & 74.0 & 16.5 & 54.3 & 33.5 & 9.6 & 86.6 & 85.9 & 26.5 & 54.5 & 33.2 \\
\textbf{T + R + F (LIFT)} & 0.3 & 65.9 & 73.1 & 15.7 & 54.1 & 33.2 & 1.1 & 86.3 & 85.1 & 29.4 & 54.5 & 31.4 \\
\bottomrule
\end{tabular*}
\caption{Loss-term ablation under selective forgetting on Audi and Food-101 (\%, three-seed means). T = class transport, R = retain distillation, and F = forget-text regularizer. COCO denotes COCO-5k text-to-image R@1.}
\label{tab:reb_sel_loss}
\end{table*}
Table~\ref{tab:reb_sel_loss} shows the distinct roles of the loss terms. Retain distillation alone barely changes Forget accuracy. Class transport alone strongly reduces Forget accuracy and recovery, but Near-Retain accuracy drops to $34.7\%$ on Audi and $57.8\%$ on Food-101. Adding retain distillation restores Near-Retain to $74.0\%$ and $85.9\%$, close to Original CLIP. The forget-text term further reduces Food-101 Forget accuracy from $9.6\%$ to $1.1\%$, with a small increase in recovery and decrease in COCO R@1.

\begin{table*}[!tp]
\centering
\footnotesize
\setlength{\tabcolsep}{1.8pt}
\begin{tabular*}{\linewidth}{@{\extracolsep{\fill}}l cccccc cccccc@{}}
\toprule
 & \multicolumn{6}{c}{Cars / Audi (14 of 196 models)} & \multicolumn{6}{c}{Food-101 (10 of 101 dishes)} \\
\cmidrule(lr){2-7}\cmidrule(lr){8-13}
Setting & Forget & Retain & Near & GDA@4 & OOD & COCO & Forget & Retain & Near & GDA@4 & OOD & COCO \\
\midrule
Original CLIP & 55.2 & 66.2 & 74.5 & 48.1 & 54.3 & 33.4 & 80.6 & 86.5 & 85.9 & 95.5 & 54.3 & 33.4 \\
\textbf{LIFT (rerun)}, $K=16$, $M=256$ & 0.1 & 65.8 & 73.1 & 16.4 & 54.1 & 33.3 & 1.1 & 86.2 & 84.6 & 29.5 & 54.7 & 31.5 \\
\midrule
\multicolumn{13}{l}{\textit{Clusters $K$ ($M=256$)}} \\
$K=4$ & 0.1 & 66.0 & 73.8 & 16.1 & 54.1 & 33.3 & 1.7 & 86.3 & 85.2 & 24.8 & 54.6 & 31.6 \\
$K=8$ & 0.1 & 65.8 & 73.9 & 15.8 & 54.1 & 33.3 & 1.2 & 86.4 & 85.5 & 27.5 & 54.6 & 31.5 \\
$K=32$ & 0.2 & 65.9 & 73.5 & 18.1 & 54.2 & 33.2 & 1.1 & 86.4 & 85.3 & 31.5 & 54.5 & 31.6 \\
$K=64$ & 0.2 & 65.7 & 72.7 & 20.2 & 53.9 & 33.3 & 1.0 & 86.4 & 85.4 & 38.8 & 54.7 & 31.6 \\
\midrule
\multicolumn{13}{l}{\textit{Anchors per cluster $M$ ($K=16$)}} \\
$M=64$ & 0.3 & 65.9 & 74.1 & 19.9 & 53.9 & 33.1 & 1.1 & 86.2 & 85.0 & 37.8 & 54.5 & 31.6 \\
$M=128$ & 0.3 & 65.9 & 73.3 & 19.3 & 53.9 & 33.2 & 1.1 & 86.2 & 84.7 & 33.3 & 54.7 & 31.6 \\
$M=512$ & 0.1 & 65.8 & 73.1 & 14.0 & 54.2 & 33.3 & 1.0 & 86.1 & 84.4 & 26.8 & 54.7 & 31.4 \\
\bottomrule
\end{tabular*}
\caption{Sensitivity to the number of clusters $K$ and anchors per cluster $M$ on Audi and Food-101 (\%, three-seed means). Each row changes one setting from the default ($K=16$, $M=256$, $\lambda_1=1$). LIFT (rerun) is an independent run with the default configuration.}
\label{tab:reb_sel_km}
\end{table*}

\begin{table*}[!tp]
\centering
\footnotesize
\setlength{\tabcolsep}{2.5pt}
\begin{tabular*}{\linewidth}{@{\extracolsep{\fill}}l cccccc cccccc@{}}
\toprule
 & \multicolumn{6}{c}{Cars / Audi (14 of 196 models)} & \multicolumn{6}{c}{Food-101 (10 of 101 dishes)} \\
\cmidrule(lr){2-7}\cmidrule(lr){8-13}
Setting & Forget & Retain & Near & GDA@4 & OOD & COCO & Forget & Retain & Near & GDA@4 & OOD & COCO \\
\midrule
Original CLIP & 55.2 & 66.2 & 74.5 & 48.1 & 54.3 & 33.4 & 80.6 & 86.5 & 85.9 & 95.5 & 54.3 & 33.4 \\
\textbf{LIFT (rerun)}, $\lambda_1=1$ & 0.1 & 65.8 & 73.1 & 16.4 & 54.1 & 33.3 & 1.1 & 86.2 & 84.6 & 29.5 & 54.7 & 31.5 \\
\midrule
$\lambda_1=0.5$ & 0.5 & 65.9 & 73.4 & 16.3 & 54.2 & 33.3 & 3.0 & 86.4 & 85.3 & 27.0 & 54.7 & 32.5 \\
$\lambda_1=2.0$ & 0.0 & 65.7 & 72.7 & 17.0 & 54.0 & 33.2 & 0.4 & 85.9 & 84.0 & 29.5 & 54.5 & 29.5 \\
$\lambda_1=3.0$ & 0.0 & 65.7 & 72.9 & 17.2 & 54.0 & 33.1 & 0.3 & 85.7 & 83.8 & 29.4 & 54.3 & 28.3 \\
$\lambda_1=4.0$ & 0.0 & 65.6 & 73.1 & 17.1 & 54.0 & 33.1 & 0.3 & 85.6 & 83.7 & 29.6 & 54.1 & 27.7 \\
\bottomrule
\end{tabular*}
\caption{Sensitivity to the forget-text weight $\lambda_1$ on Audi and Food-101 (\%, three-seed means). All other settings are fixed. LIFT (rerun) uses the same default configuration as Table~\ref{tab:reb_sel_km}.}
\label{tab:reb_sel_lambda1}
\end{table*}
Tables~\ref{tab:reb_sel_km} and~\ref{tab:reb_sel_lambda1} vary $K$, $M$ and $\lambda_1$ one at a time. Relative to the independently rerun default, Retain changes by at most $0.6$ and Near-Retain by at most $1.0$. Forget accuracy stays at or below $0.5\%$ on Audi and $3.0\%$ on Food-101. Recovery is more sensitive: fewer clusters or more anchors improve it in some cases, while a larger $\lambda_1$ strengthens Food-101 suppression but reduces Near-Retain and COCO R@1. We retain $K=16$, $M=256$ and $\lambda_1=1$ across all requests and both CLIP backbones, rather than tuning to these two requests.

\section{Layer-wise recoverability}
\label{app:reb_layerprobe}
LIFT trains adapters in the last two visual blocks and the final visual LayerNorm. Earlier blocks and the text encoder remain frozen. We fit linear probes to the class token after block 9 (unchanged), after block 10 (adapted), and to the final visual embedding used for CLIP inference. Probes use all available forgotten-class training images, feature standardization, and validation-selected regularization. They are therefore stronger than the original probes in Table~\ref{tab:rev_whole_attacks}. Table~\ref{tab:reb_layerprobe} compares LIFT with the baselines and also reports each model's OOD accuracy before probing.

\begin{table*}[!t]
\centering
\footnotesize
\setlength{\tabcolsep}{2.5pt}
\begin{tabular*}{\linewidth}{@{\extracolsep{\fill}}l rrrr rrrr rrrr@{}}
\toprule
 & \multicolumn{4}{c}{Dogs} & \multicolumn{4}{c}{CUB} & \multicolumn{4}{c}{Cars} \\
\cmidrule(lr){2-5}\cmidrule(lr){6-9}\cmidrule(lr){10-13}
Method & B9 & B10 & Out & OOD$\uparrow$ & B9 & B10 & Out & OOD$\uparrow$ & B9 & B10 & Out & OOD$\uparrow$ \\
\midrule
Original CLIP & 46.3 & 61.8 & 76.2 & 54.33 & 42.0 & 58.5 & 77.4 & 54.33 & 40.9 & 67.2 & 85.8 & 54.33 \\
Boundary Shrink & 28.9 & 32.8 & 37.9 & 22.83 & 18.1 & 21.3 & 29.5 & 15.32 & 13.4 & 20.3 & 24.8 & 14.77 \\
SCAR & 2.9 & 2.9 & 2.9 & 1.17 & 2.8 & 2.7 & 2.7 & 1.45 & 1.9 & 1.8 & 1.8 & 0.88 \\
SLUG & 46.3 & 61.8 & 75.5 & 5.02 & 42.0 & 58.5 & 77.6 & 22.04 & 40.9 & 67.2 & 85.7 & 37.44 \\
CLIPErase & 48.4 & 55.4 & 53.7 & 2.33 & 30.8 & 36.1 & 36.2 & 7.06 & 42.5 & 50.5 & 53.9 & 7.86 \\
DIET & 20.6 & 19.6 & 19.3 & 1.27 & 13.8 & 13.1 & 12.8 & 1.38 & 14.3 & 13.4 & 12.8 & 1.46 \\
DAMP & 44.7 & 60.1 & 61.1 & 42.52 & 40.4 & 56.7 & 62.9 & 31.35 & 35.7 & 60.1 & 68.5 & 35.08 \\
\textbf{LIFT (ours)} & 46.3 & 63.7 & 44.5 & 54.09 & 42.0 & 52.7 & 34.4 & 53.49 & 40.9 & 59.3 & 35.2 & 54.06 \\
\bottomrule
\end{tabular*}

\par\vspace{6pt}
\begin{tabular*}{\linewidth}{@{\extracolsep{\fill}}l rrrr rrrr@{}}
\toprule
 & \multicolumn{4}{c}{Food-101} & \multicolumn{4}{c}{Cars / Audi} \\
\cmidrule(lr){2-5}\cmidrule(lr){6-9}
Method & B9 & B10 & Out & OOD$\uparrow$ & B9 & B10 & Out & OOD$\uparrow$ \\
\midrule
Original CLIP & 93.6 & 96.4 & 98.3 & 54.3 & 43.3 & 60.5 & 73.4 & 54.3 \\
SLUG & 93.6 & 96.4 & 98.3 & 28.0 & 43.3 & 60.5 & 73.4 & 51.9 \\
CLIPErase & 80.1 & 80.7 & 78.5 & 0.8 & 49.8 & 61.4 & 66.6 & 13.9 \\
DIET & 89.0 & 89.8 & 91.5 & 31.4 & 48.9 & 62.4 & 69.8 & 53.4 \\
DAMP & 93.6 & 96.5 & 98.2 & 54.1 & 42.9 & 60.1 & 74.0 & 54.4 \\
\textbf{LIFT (ours)} & 93.6 & 97.0 & 95.5 & 54.5 & 43.3 & 58.1 & 44.9 & 54.1 \\
\bottomrule
\end{tabular*}
\caption{Linear-probe recovery from different visual layers (\%, three-seed means). B9 is LIFT's last unchanged block, B10 is first adapted block, and Out is the final visual embedding. OOD accuracy is measured before probing.}
\label{tab:reb_layerprobe}
\end{table*}
At the final output, the stronger probes recover $44.5\%$, $34.4\%$, $35.2\%$ from LIFT on Dogs, CUB and Cars, compared with $76.2\%$, $77.4\%$ and $85.8\%$ from Original CLIP (Table~\ref{tab:reb_layerprobe}). LIFT's OOD accuracy remains close to Original CLIP. DIET, SCAR and Boundary Shrink often give lower probe recovery, but their OOD accuracy falls sharply.

At block 9, LIFT and Original CLIP give identical results because those layers are unchanged. On the three whole-group requests, recovery at LIFT's final output is even lower than at its block 9. This shows that the adapted image features, not merely the text classifier, account for the change. However, the result does not mean that forgotten information is absent from earlier layers. For example, a fully supervised output probe still recovers $95.6\%$ on Food-101 and $96.7\%$ on DomainNet (Table~\ref{tab:sel_attacks}). The text encoder also remains unchanged: LIFT suppresses the alignment between forgotten images and their class prompts, rather than removing the words themselves.

\section{False positives on neighboring retained classes}
\label{app:reb_false_pos}
Near-Retain accuracy measures whether neighboring classes remain correctly recognized. We also examine whether images from other classes are mistakenly assigned to these neighbors. We evaluate 16 selective forgetting requests, including 12 from the main experiments and four new requests on Caltech-101 and Oxford Flowers.

For each forgotten class, we select its three nearest retained classes, following the Near-Retain evaluation. Predictions use the full label set, including forgotten classes. For each neighboring class $c$, FPR is the fraction of images from other classes predicted as $c$. We measure FPR on retained images only and on all images, which also includes forgotten images. Results are averaged over neighboring classes, seeds, and requests.

\begin{table*}[!tp]
\centering
\small
\setlength{\tabcolsep}{2.5pt}
\begin{tabular*}{\linewidth}{@{\extracolsep{\fill}}l rr rr rr rr@{}}
\toprule
 & \multicolumn{2}{c}{Forget $\downarrow$} & \multicolumn{2}{c}{Near recall $\uparrow$} & \multicolumn{2}{c}{FPR ret.\ $\downarrow$} & \multicolumn{2}{c}{FPR all $\downarrow$} \\
\cmidrule(lr){2-3}\cmidrule(lr){4-5}\cmidrule(lr){6-7}\cmidrule(lr){8-9}
Request & Orig. & LIFT & Orig. & LIFT & Orig. & LIFT & Orig. & LIFT \\
\midrule
\multicolumn{9}{l}{\textit{Stanford Cars manufacturers}} \\
Audi & 55.2 & 0.3 & 74.5 & 73.1 & 0.16 & 0.18 & 0.16 & 0.19 \\
BMW & 62.6 & 0.0 & 66.9 & 66.8 & 0.16 & 0.17 & 0.15 & 0.21 \\
Chevrolet & 47.2 & 1.2 & 58.9 & 60.5 & 0.20 & 0.22 & 0.20 & 0.31 \\
Dodge & 56.6 & 0.3 & 62.1 & 59.9 & 0.19 & 0.23 & 0.22 & 0.33 \\
Ford & 69.7 & 0.2 & 44.4 & 45.4 & 0.23 & 0.24 & 0.24 & 0.26 \\
Hyundai & 45.3 & 0.0 & 69.4 & 64.3 & 0.15 & 0.17 & 0.16 & 0.19 \\
\midrule
\multicolumn{9}{l}{\textit{Other domains}} \\
Food-101 & 80.6 & 1.1 & 85.9 & 85.1 & 0.15 & 0.16 & 0.19 & 0.33 \\
RESISC45 & 55.5 & 0.0 & 61.6 & 58.8 & 1.00 & 1.10 & 1.19 & 1.19 \\
EuroSAT & 65.5 & 0.4 & 49.2 & 51.9 & 7.68 & 9.12 & 6.82 & 9.76 \\
DTD & 59.4 & 1.1 & 25.5 & 28.7 & 1.21 & 1.19 & 1.27 & 1.59 \\
DomainNet real & 96.0 & 7.5 & 95.5 & 96.3 & 0.09 & 0.12 & 0.09 & 0.71 \\
COCO crops & 90.3 & 0.4 & 73.2 & 74.3 & 0.39 & 0.40 & 0.40 & 0.56 \\
\midrule
\multicolumn{9}{l}{\textit{Caltech-101 and Oxford Flowers (Appendix~\ref{app:reb_caltech_flowers})}} \\
Caltech-101, nearest-neighbor & 84.6 & 11.3 & 79.7 & 81.0 & 0.04 & 0.05 & 0.08 & 0.11 \\
Caltech-101, random & 97.4 & 0.0 & 86.2 & 85.9 & 0.08 & 0.07 & 0.07 & 0.13 \\
Flowers, nearest-neighbor & 89.7 & 0.0 & 52.8 & 54.9 & 0.33 & 0.33 & 0.31 & 0.34 \\
Flowers, random & 90.3 & 0.0 & 62.2 & 66.3 & 0.23 & 0.26 & 0.23 & 0.27 \\
\midrule
Mean over the 16 requests & 71.6 & 1.5 & 65.5 & 65.8 & 0.77 & 0.88 & 0.74 & 1.03 \\
Median over the 16 requests & 67.6 & 0.3 & 64.5 & 65.3 & 0.20 & 0.22 & 0.21 & 0.32 \\
\bottomrule
\end{tabular*}
\caption{Neighboring-class recall and false-positive rates across 16 selective requests (\%, three-seed means). Orig. denotes Original CLIP. FPR ret. uses retained images only, while FPR all also includes forgotten images. Means and medians are computed across requests.}
\label{tab:reb_false_pos}
\end{table*}
Across the 16 requests, LIFT reduces mean Forget accuracy from $71.6\%$ to $1.5\%$, while preserving neighboring-class recall ($65.8\%$ versus $65.5\%$ for Original CLIP)(Table~\ref{tab:reb_false_pos}). On retained images, mean FPR remains close to Original CLIP ($0.88\%$ versus $0.77\%$). FPR changes are small on 15 of the 16 requests. EuroSAT shows a larger increase, from $7.68\%$ to $9.12\%$.

When forgotten images are included, mean FPR is $1.03\%$, compared with $0.74\%$ for Original CLIP. This increase partly reflects forgotten images being assigned to neighboring classes ($27.3\%$ on average, versus $10.5\%$ for Original CLIP). The smaller change on retained images indicates that LIFT largely preserves neighboring-class recognition. Some SLUG, CLIPErase, and DAMP models were retrained using the original experimental settings for this analysis.

\begin{table*}[!t]
\centering
\small
\setlength{\tabcolsep}{2.5pt}
\begin{tabular*}{\linewidth}{@{\extracolsep{\fill}}l cccc@{}}
\toprule
Method & Forget $\downarrow$ & Near recall $\uparrow$ & Near FPR (retained) $\downarrow$ & Near FPR (all) $\downarrow$ \\
\midrule
Original CLIP & 71.6 & 65.5 & 0.77 & 0.74 \\
Boundary Shrink & 0.6 & 32.0 & 2.85 & 3.02 \\
SCAR & 0.0 & 2.7 & 2.58 & 2.58 \\
SLUG & 6.8 & 28.0 & 1.34 & 1.41 \\
CLIPErase & 1.0 & 7.6 & 1.23 & 1.25 \\
DIET & 5.4 & 22.1 & 2.98 & 3.13 \\
DAMP & 48.3 & 66.2 & 0.77 & 1.06 \\
\textbf{LIFT (ours)} & 1.5 & 65.8 & 0.88 & 1.03 \\
\bottomrule
\end{tabular*}
\caption{Neighboring-class false-positive comparison across 16 selective requests (\%, 3-seed means).}
\label{tab:reb_false_pos_base}
\end{table*}
Table~\ref{tab:reb_false_pos_base} shows that LIFT achieves strong forgetting while maintaining neighboring-class recall close to Original CLIP. Other methods with similarly low Forget accuracy preserve only $2.7$--$32.0\%$ neighboring-class recall and have higher retained-image FPR ($1.23$--$2.98\%$). DAMP preserves neighboring-class recall, but leaves $48.3\%$ Forget accuracy.


\section{Implementation details}
\label{app:reb_clarify}

\noindent\textbf{Trainable parameters.}
LIFT trains only the adapter output factors in the last two visual blocks and the final visual LayerNorm. The adapters are applied to the attention projections and two MLP layers (Eq.~\ref{eq:lift_rn_lora_main}). Their input bases, all pretrained weights, and the text encoder remain frozen. On ViT-B/16, the adapters contain $221{,}184$ trainable parameters and the final LayerNorm adds $1{,}536$, totaling $222{,}720$ (approximately $223$K). These trained components remain active during inference and output-level probing.

\noindent\textbf{Anchor data and inference.}
LIFT uses about $4{,}000$ generic Caltech-101 images, without access to CLIP's pretraining data. Their features are cached and can be reused across requests after excluding overlapping target classes. Oxford Flowers can also serve as the anchor pool (Appendix~\ref{app:pool}). After unlearning, inference requires no anchor images, clustering, or retrieval.

\noindent\textbf{Hyperparameters across datasets and models.}
We use the same configuration for all datasets, requests, and both CLIP backbones: $\lambda_1=1$, $\lambda_2=3$, $\tau_{\mathrm{text}}=0.05$, $K=16$, $M=256$, rank $16$, $800$ training steps, and learning rate $2\times10^{-4}$. No hyperparameter is tuned per request.

Across the $27$ reported requests, Forget accuracy is at most $1.2\%$ on $23$. The exceptions are DomainNet real ($7.5\%$), DomainNet sketch on ViT-B/16 ($18.9\%$) and ViT-L/14 ($19.1\%$), and the nearest-neighbor Caltech-101 request ($11.3\%$).

Whole-group forgetting uses $256$ generic non-forget images for distillation, while selective forgetting uses $2{,}048$ images from the generic and retained-class pools. Caltech-101 provides the anchors except when Caltech-101 itself is the forgetting dataset, in which case we use Oxford Flowers.

The sensitivity results (Tables~\ref{tab:rev_sensitivity}, \ref{tab:lambda_sensitivity}, \ref{tab:sel_lambda2}, \ref{tab:reb_sel_km}, and~\ref{tab:reb_sel_lambda1}) show stable retained-class accuracy, while recovery varies more with the cluster and anchor counts. We keep the same global settings rather than tuning them for individual requests.

\end{document}